\pdfoutput=1
\documentclass[10pt,twocolumn,letterpaper]{article}

\usepackage[pagenumbers]{paper}
\usepackage{cuted}
\makeatletter
\@ifundefined{@setmarks}{\let\@setmarks\relax}{}
\makeatother
\usepackage{currfile}
\usepackage{caption}
\usepackage{microtype}

\usepackage{tikz}
\usetikzlibrary{positioning}
\usepackage{multirow}
\usepackage{array}
\usepackage{algorithm}
\usepackage[noend]{algpseudocode}

\definecolor{linkblue}{rgb}{0.21,0.49,0.74}
\usepackage[breaklinks,colorlinks,allcolors=linkblue]{hyperref}

\usepackage{pifont}

\newcommand{\shortname}{\mbox{SSPARC}\xspace}

\newcommand{\cmark}{\ding{51}}
\newcommand{\xmark}{\ding{55}}
\newcommand{\pmark}{$\circ$}

\newcommand{\X}{\mathbf{X}}

\newcommand{\z}{\mathbf{z}}
\newcommand{\Z}{\mathbf{Z}}
\newcommand{\Tl}{\mathcal{T}}
\newcommand{\Parts}{\mathcal{P}}

\title{SSPARC: Stable Streaming Parallel Text-to-Motion Humanoid Robot Controller}

\author{
Jinyi Sun$^{1}$\quad
Zuxing Lu$^{1}$\quad
Yangsong Zhang$^{1}$\quad
Han Zhou$^{1}$\\
Kangjie Ye$^{2}$\quad
Ivan Laptev$^{1}$\quad
Xingxing Zuo$^{1,*}$\\[5pt]
{\normalsize $^{1}$Mohamed bin Zayed University of Artificial Intelligence}\\
{\normalsize $^{2}$Zhejiang Chenjing Intelligent Technology Co., Ltd.}\\[2pt]
{\small $^{*}$Corresponding author}
}

\begin{document}
\maketitle
\begin{strip}
\vspace{-6pt}
\centering
\includegraphics[width=\linewidth]{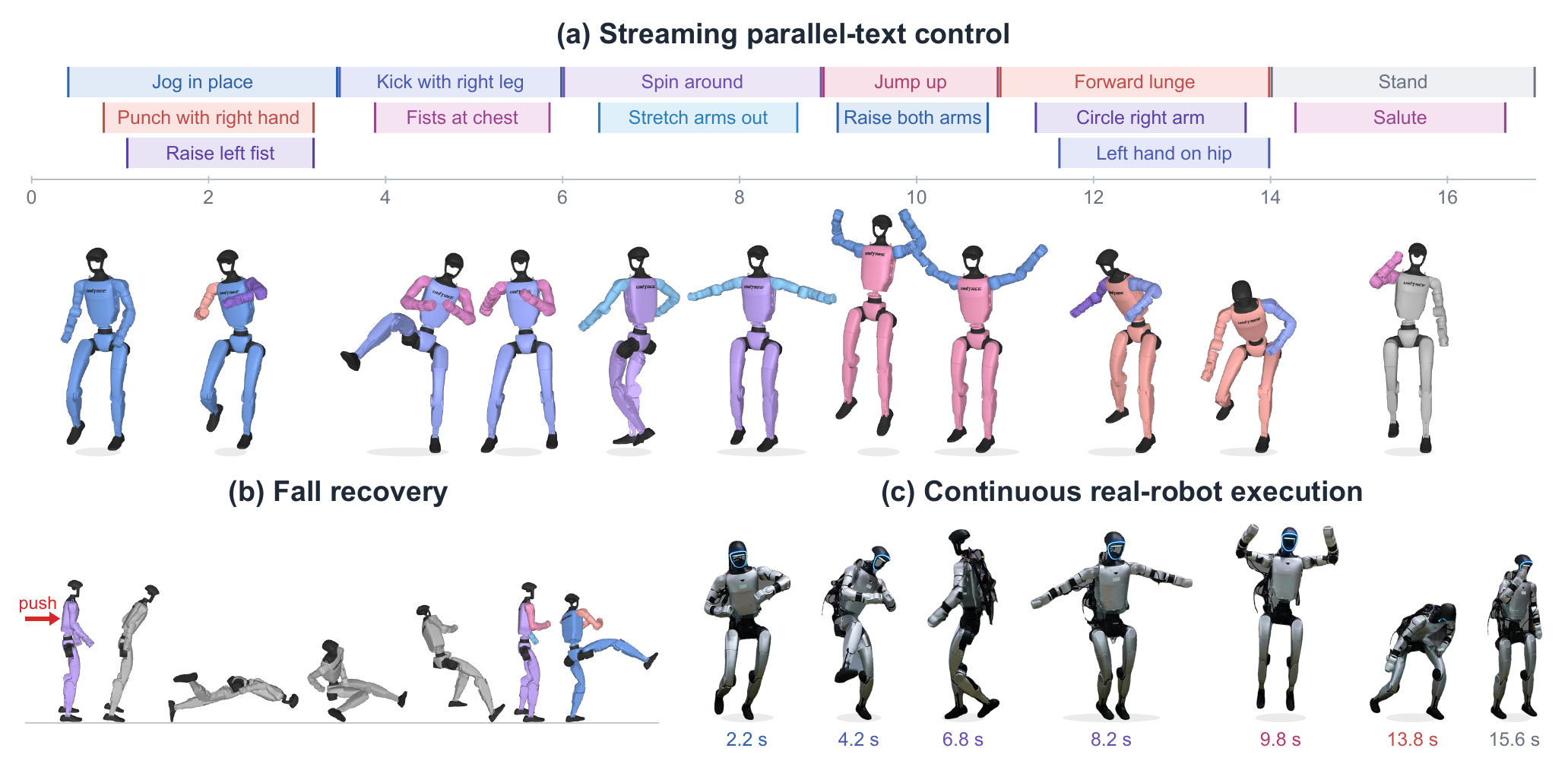}
\captionsetup{hypcap=false}
\captionof{figure}{
\textbf{Streaming multi-track humanoid control and autonomous fall recovery with \shortname.}
(a)~Online language instructions overlap across body parts and time; body colors indicate active per-part commands along the timeline (in seconds).
(b)~After being pushed to the ground, the same unified policy autonomously gets up from proprioception alone and seamlessly rejoins the commanded motion.
(c)~Zero-shot continuous execution of the multi-track timeline in (a) on a physical Unitree G1 humanoid.
}
\captionsetup{hypcap=true}
\label{fig:teaser}
\end{strip}

\begin{abstract}
Natural language offers an intuitive interface for controlling humanoid robots, yet real-world interaction demands far more than executing isolated prompts: a robot must incorporate newly arriving instructions on the fly while concurrently coordinating independent actions across body parts---for example, waving its right hand while walking, then transitioning smoothly into jogging without interrupting the wave.
However, existing generator--tracker approaches still face two key limitations: kinematic motion generators struggle to jointly support streaming and multi-track composition directly in robot space without retargeting artifacts, while whole-body controllers often degrade on unfamiliar generated compositions and lack autonomous recovery from falls.
We present \textbf{\underline{S}}table \textbf{\underline{S}}treaming \textbf{\underline{PA}}rallel Text-to-Motion Humanoid \textbf{\underline{R}}obot \textbf{\underline{C}}ontroller (\shortname), a unified framework that translates online multi-track language timelines directly into physically executable whole-body humanoid motion.
Our generator operates natively in humanoid motion space via a part-aware causal autoencoder and an interval-aware rectified-flow denoiser, refined with root-smoothness fine-tuning to suppress token-boundary discontinuities.
To close the distribution gap between generated references and physical control, we augment the controller's motion library with streams from the frozen generator and train a single unified whole-body policy through a differentiable world model, integrating hidden-reference fall recovery with a fall-state curriculum that balances get-up reliability against low-pose fidelity.
On HumanML3D-G1, our generator approaches ground-truth text alignment (R@3 of 0.866 vs.\ 0.876) and reduces FID by over $40\times$ relative to the strongest robot-native baseline (0.015 vs.\ 0.621).
In physics simulation, \shortname achieves 97.1\% and 95.2\% execution success on HumanML3D-G1 and BABEL-G1 with the lowest root-relative MPJPE (16.8 and 18.0\,mm), and transfers zero-shot to a physical Unitree G1 for live streaming multi-track control, autonomous fall recovery, and motion resumption.
Project page: \href{https://rcl-robotics.github.io/ssparc-project/}{https://rcl-robotics.github.io/ssparc-project/}
\end{abstract}

\section{Introduction}
\label{sec:intro}

Language-guided humanoid control aims to let users direct whole-body robot behavior naturally during live execution~\cite{shao2025langwbc,xie2026textop,li2026fromw1}.
In realistic interaction, instructions often arrive while the robot is already in motion.
As illustrated in \cref{fig:teaser}, a user may ask a walking humanoid to wave with its right hand and then transition into jogging while continuing to wave.
Fulfilling such commands requires both \emph{temporal continuity}---smoothly incorporating newly arriving instructions mid-motion~\cite{athanasiou2022teach}---and \emph{spatial concurrency}---coordinating distinct actions across different body parts simultaneously~\cite{athanasiou2023sinc}.
We formulate this setting as an online \emph{multi-track timeline}~\cite{petrovich2024stmc}, in which each instruction specifies a body-part-scoped action over a potentially overlapping time interval and is revealed only at its start time.

Recent text-to-motion models have made strong progress on compositional generation~\cite{athanasiou2023sinc,petrovich2024stmc} and online streaming synthesis~\cite{zhao2025dart,xiao2025motionstreamer,zhang2026timelinecontrol}.
To execute generated motions on physical humanoids, existing systems commonly pair a kinematic motion generator with a pretrained whole-body tracker~\cite{xie2026textop,mao2024uh1,jiang2025uniact,rempe2026kimodo}.
Prior work has largely addressed physical feasibility on the \emph{generator} side---through post-hoc candidate selection~\cite{memmesheimer2026s3,cao2026texedo}, physics-guided sampling~\cite{yuan2023physdiff,cho2026safeflow}, or generator fine-tuning with execution feedback~\cite{li2025morph,zhang2026physmodpo}.
However, improving reference kinematics alone does not guarantee robust execution when streaming, multi-track generation meets a fixed pretrained tracker~\cite{wu2026stablemimic,ling2026gentrack}.

This challenge is especially pronounced in multi-track humanoid control for several coupled reasons.
First, generating in human SMPL space and retargeting online can introduce frame-to-frame inverse-kinematics noise and robot-incompatible postures.
Second, instructions targeting individual body parts impose whole-body physical coupling~\cite{chen2025gmt,ze2025twist}: raising or circling an arm while walking shifts the robot's center of mass and angular momentum, requiring coordinated compensation from the legs and torso.
Third, fine-grained parallel composition produces novel cross-part style combinations and frequent mid-motion transitions that may be absent from standard motion-capture datasets~\cite{li2026frankenmotion,zhang2026timelinecontrol}, placing streamed references outside the training distribution of conventional trackers~\cite{liao2025beyondmimic,luo2026sonic}.
Beyond accurate tracking, sustained real-world interaction also requires resilience to external disturbances, so that the robot can recover autonomously from falls and resume the commanded timeline~\cite{wu2026stablemimic}.

We present \shortname, a unified framework for streaming multi-track motion generation and robust whole-body execution on humanoid robots (\cref{tab:feature_comparison}).
Building on TimelineControl~\cite{zhang2026timelinecontrol}, we construct a robot-native generator with a part-aware causal autoencoder and an interval-aware rectified-flow denoiser that operates directly in humanoid motion space without online retargeting, paired with root-smoothness fine-tuning to reduce discontinuities across latent token boundaries.
To bridge the distribution gap between generated streams and physical control, we freeze the trained generator and augment the controller's training library with its streamed multi-track outputs alongside retargeted motion-capture data.
Using a learned differentiable world model~\cite{liao2026supermimic}, we train a single unified whole-body policy that integrates motion tracking with hidden-reference fall recovery, stabilized by a fall-state curriculum that preserves fidelity on low poses such as crawling and lying down.
Our main contributions are summarized as follows:
\begin{itemize}
    \item We develop a robot-native streaming multi-track motion generator with part-aware latent representations and root-smoothness fine-tuning, enabling direct generation of humanoid reference motions without retargeting.
    \item We improve whole-body tracking of generated motions by augmenting the controller's training library with streamed references while integrating fall recovery into the same policy.
    \item In simulation, our generator reduces FID from 0.621 to 0.015 over the strongest baseline, and our system reaches 97.1\% execution success on the HumanML3D-G1 test set, surpassing the baselines by 1.7 to 14.4 points. We further demonstrate streaming multi-track control and fall recovery on a physical Unitree G1. Code will be open-sourced to benefit the research community.
\end{itemize}

\begin{table}[t]
\centering
\footnotesize
\newcommand{\thdr}[2]{\begin{tabular}[c]{@{}c@{}}#1\\[-1pt]#2\end{tabular}}
\setlength{\tabcolsep}{2.8pt}
\renewcommand{\arraystretch}{1.12}
\resizebox{\linewidth}{!}{%
\begin{tabular}{@{}lcccccc@{}}
\toprule
Method &
\thdr{Temporal}{Overlap} &
\thdr{Body-Part}{Control} &
\thdr{Online}{Streaming} &
\thdr{Robot}{Native} &
\thdr{Physical}{Execution} &
\thdr{Real}{Robot} \\
\midrule
STMC~\cite{petrovich2024stmc}                    & \cmark & \cmark & \xmark & \xmark & \xmark & \xmark \\
FrankenMotion~\cite{li2026frankenmotion}         & \cmark & \cmark & \xmark & \xmark & \xmark & \xmark \\
TimelineControl~\cite{zhang2026timelinecontrol}  & \cmark & \cmark & \cmark & \xmark & \xmark & \pmark \\
PhysMoDPO~\cite{zhang2026physmodpo}              & \xmark & \xmark & \xmark & \xmark & \cmark & \cmark \\
Kimodo-G1~\cite{rempe2026kimodo}                 & \pmark & \pmark & \xmark & \cmark & \xmark & \pmark \\
TextOp~\cite{xie2026textop}                      & \xmark & \xmark & \cmark & \cmark & \cmark & \cmark \\
SENTINEL~\cite{wang2026sentinel}                 & \xmark & \xmark & \pmark & \cmark & \cmark & \pmark \\
\midrule
\textbf{Ours (\shortname)}                       & \cmark & \cmark & \cmark & \cmark & \cmark & \cmark \\
\bottomrule
\end{tabular}%
}
\caption{\textbf{Comparison with existing text-to-motion and humanoid control methods} (\cmark: full support; \pmark: partial support; \xmark: not supported).}
\label{tab:feature_comparison}
\end{table}

\section{Related Work}
\label{sec:related}

\noindent\textbf{Text-driven human motion generation.}
Text-to-motion models synthesize kinematic human motion from natural language via diffusion~\cite{tevet2023mdm,lin2025simgenhoi, meng2025mardm} or discrete motion tokenization~\cite{zhang2023t2mgpt,guo2024momask}.
They are typically trained on text-annotated motion-capture corpora such as HumanML3D~\cite{guo2022humanml3d} (built upon AMASS~\cite{mahmood2019amass}) and evaluated via learned text--motion retrieval metrics such as TMR~\cite{petrovich2023tmr}.
To compose multiple instructions over time, prior methods synthesize transitions between sequential prompts~\cite{athanasiou2022teach,barquero2024flowmdm} or generate autoregressively so that new commands take effect online~\cite{zhao2025dart,xiao2025motionstreamer}.
For spatial concurrency across body parts, SINC~\cite{athanasiou2023sinc} trains on synthetic part combinations, FrankenMotion~\cite{li2026frankenmotion} learns part-level control from hierarchical annotations, and EnergyMoGen~\cite{zhang2025energymogen} composes motion concepts via latent energy functions.
Multi-track timelines~\cite{petrovich2024stmc} unify temporal and spatial composition by associating each instruction with a time interval and a body-part scope, and TimelineControl~\cite{zhang2026timelinecontrol} extends this formulation to online streaming via interval-aware conditioning and causal part-structured latents.
However, these approaches generate kinematic human motion without explicitly accounting for humanoid morphology or physical dynamics, so references that perform well under kinematic metrics may still prove physically infeasible to track on a robot.

\noindent\textbf{Physics-aware motion generation.}
To execute language-generated motions on physical humanoids, many systems adopt a two-stage pipeline pairing a kinematic generator with a pretrained whole-body tracker~\cite{mao2024uh1,jiang2024harmon,li2026fromw1,jiang2025uniact,xie2026textop,rempe2026kimodo}.
Alternative paradigms map language directly to joint actions via end-to-end policies~\cite{shao2025langwbc,wang2026sentinel,liu2025humanoidlla,wu2026adapt}, or control simulated physics characters without physical robot actuation and sensing constraints~\cite{tessler2024maskedmimic,tevet2025closd,wu2025uniphys,xu2025intermimic}.
Within the two-stage paradigm, prior work seeks physical feasibility primarily by constraining or refining the \emph{generator}: S$^3$~\cite{memmesheimer2026s3} and TEXEDO~\cite{cao2026texedo} filter generated candidates post hoc via simulated rollouts or learned feasibility verifiers; \mbox{PhysDiff}~\cite{yuan2023physdiff} and SafeFlow~\cite{cho2026safeflow} inject physics projections or safety guidance during sampling; and Morph~\cite{li2025morph}, RLPF~\cite{yue2025rlpf}, and PhysMoDPO~\cite{zhang2026physmodpo} fine-tune the generator using controller feedback or preferences.
These methods improve physical feasibility primarily by filtering samples or refining the generator with physical feedback.
In contrast, our approach generates directly in robot space with lightweight root-smoothness regularization and adapts the \emph{tracker} itself by augmenting its motion library with references streamed from the frozen generator.

\noindent\textbf{Whole-body humanoid tracking.}
Following DeepMimic's demonstration of RL-based motion imitation on simulated characters~\cite{peng2018deepmimic}, recent whole-body controllers have brought agile, general-purpose tracking to real humanoids~\cite{ze2025twist, chen2025gmt, liao2025beyondmimic, lu2026m3imic, luo2026sonic, liao2026supermimic}.
TWIST~\cite{ze2025twist} and GMT~\cite{chen2025gmt} train unified policies across diverse motion repertoires, while BeyondMimic~\cite{liao2025beyondmimic} tracks highly dynamic skills and composes them with guided diffusion.
Further advances improve human-to-robot retargeting~\cite{araujo2025gmr,cao2026umr, lu2026emr}, scale policy capacity and training corpora in SONIC~\cite{luo2026sonic}, accelerate policy optimization via a learned differentiable world model in SuperMimic~\cite{liao2026supermimic}, unify tracking and recovery experts through a mixture-of-experts architecture in StableMimic~\cite{wu2026stablemimic}, and leverage forward--backward representations~\cite{touati2021fb,tirinzoni2025metamotivo} for multi-task prompting in BFM-Zero~\cite{li2026bfmzero}.
Nevertheless, robust execution of out-of-domain generated compositions remains challenging~\cite{wu2026stablemimic,ling2026gentrack}, and separating tracking from recovery adds architectural complexity.
As summarized in \cref{tab:feature_comparison}, \shortname combines robot-native streaming multi-track generation with a unified world-model-trained controller supporting accurate tracking, fall recovery, and real-robot execution.

\section{Method}
\label{sec:method}

\begin{figure*}[t]
\centering
\includegraphics[width=\linewidth]{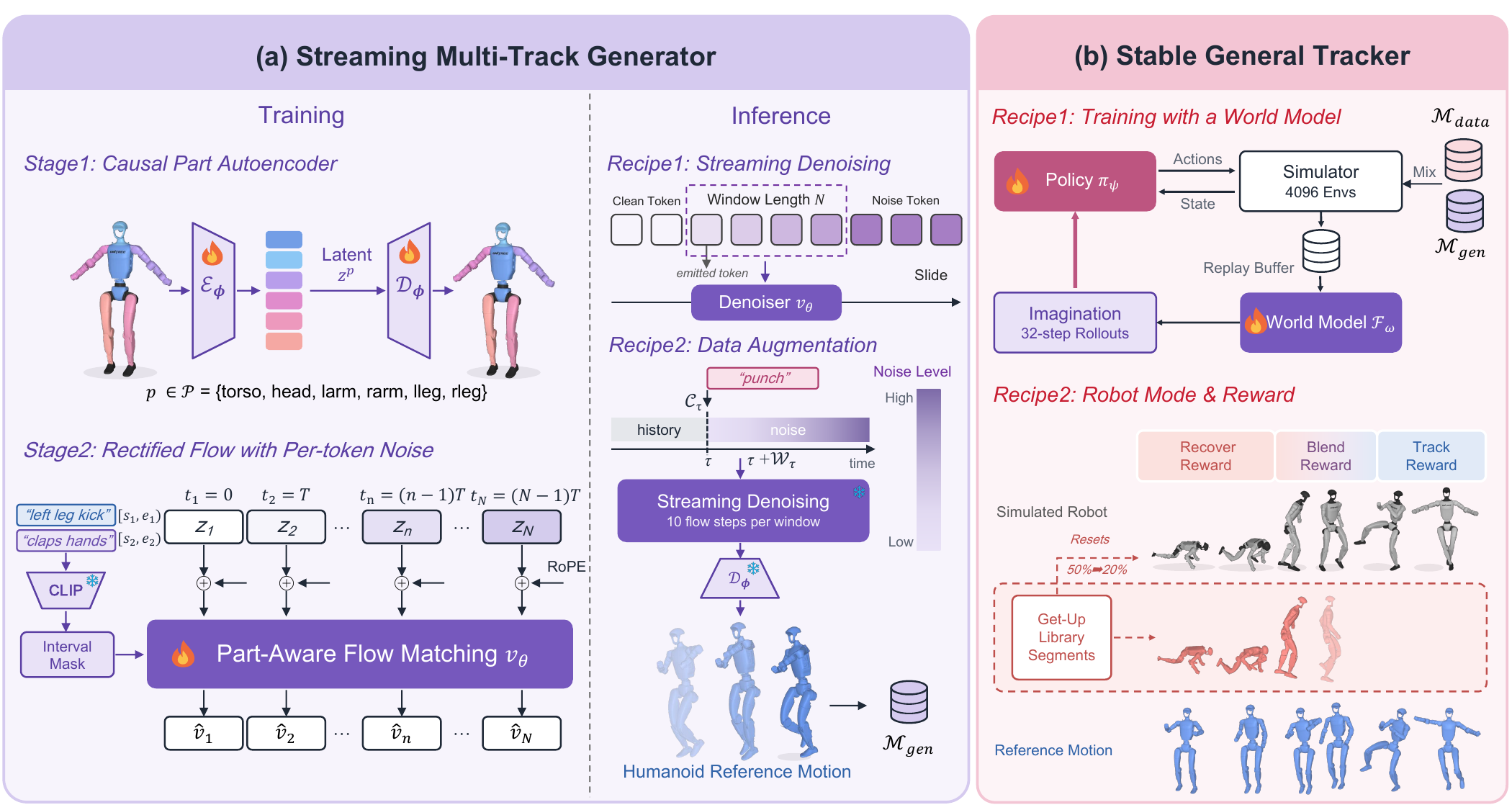}
\caption{\textbf{Overview of \shortname.}
\textbf{(a)}~In Stage~1, the causal part autoencoder $(\mathcal{E}_\phi,\mathcal{D}_\phi)$ encodes each body part $p\in\Parts$ into part latents $\z^{p}_n$, which concatenate with explicit root features $\z^{\mathrm{root}}_n$ and action-plan latents $\mathbf{u}_n$ to form full tokens $Z_n=[\z_n;\mathbf{u}_n]$ ($\Z=[Z_1,\dots,Z_N]^{\top}$). In Stage~2, the part-aware flow-matching denoiser $\mathbf{v}_\theta$ predicts per-token velocities $\hat{\mathbf{v}}_1,\dots,\hat{\mathbf{v}}_N$ under per-token flow times $t_n$ (scheduled as $t_n=(n-1)T$ across the $N$-token window during streaming inference, with $T=1/(N-1)$), so newly arriving instructions $\mathcal{C}_\tau$ at time $\tau$ update only unemitted tokens; streamed rollouts form $\mathcal{M}_{\mathrm{gen}}$.
\textbf{(b)}~A single unified policy $\pi_\psi$ is trained on offline retargeted motion-capture data $\mathcal{M}_{\mathrm{data}}$ and $\mathcal{M}_{\mathrm{gen}}$ via $L=32$-step imagined rollouts of a differentiable world model $\mathcal{F}_\omega$, switching across modes $\chi\in\{\mathrm{track},\mathrm{rec},\mathrm{blend}\}$ while annealing fall-reset probability $p_{\mathrm{rec}}$ ($50\%\to20\%$) to track references, recover from falls, and resume tracking.
}
\label{fig:overview}
\end{figure*}

As illustrated in \cref{fig:overview}, \shortname couples a robot-native streaming multi-track generator (\cref{sec:generator}) with a unified whole-body controller (\cref{sec:controller}).
After training and freezing the generator, we augment the controller's training library with streams produced by the generator alongside retargeted motion capture.
At deployment, the generator streams 30\,fps robot references asynchronously with a 1.3\,s lookahead buffer ahead of the 50\,Hz controller (\cref{sec:supp_algorithm}), enabling a single policy to execute overlapping language commands online and recover autonomously from falls.

\noindent\textbf{Problem setup.}
A multi-track timeline of $K$ instructions is denoted by $\Tl=\{(l_k,[s_k,e_k))\}_{k=1}^{K}$, where each instruction $k\in\{1,\dots,K\}$ is specified by a natural-language prompt $l_k$ and an active time interval $[s_k,e_k)$ with start time $s_k$ and end time $e_k$.
Intervals may overlap arbitrarily across tracks, and each instruction is revealed online only at its onset $s_k$.
Given the revealed instructions, the generator synthesizes a streaming humanoid reference motion $\X_{\mathrm{ref}}=\{\mathbf{x}_1,\dots,\mathbf{x}_F\}$ of $F$ frames directly in robot motion space, where $\mathbf{x}_f\in\mathbb{R}^{D}$ ($D=378$ at 30\,fps) denotes the full-body reference frame at frame index $f\in\{1,\dots,F\}$.
The controller tracks $\X_{\mathrm{ref}}$ at 50\,Hz to produce the executed robot trajectory $\X_{\mathrm{exe}}$.
Our objective is for $\X_{\mathrm{exe}}$ to realize every prompt $l_k$ within $[s_k,e_k)$ on its targeted body parts while preserving whole-body balance and enabling autonomous recovery and motion resumption if a fall occurs.

\subsection{Streaming multi-track generator}
\label{sec:generator}

\noindent\textbf{Streaming formulation.}
Unlike TimelineControl~\cite{zhang2026timelinecontrol}, which performs rectified-flow generation~\cite{liu2023rectifiedflow} in human SMPL space and requires online human-to-robot retargeting, \shortname generates directly in humanoid robot space, eliminating retargeting latency and inverse-kinematics distortions.
At each streaming time $\tau$, the generator maintains a temporal sliding window $\mathcal{W}_\tau$ of $N$ latent tokens.
As shown in \cref{fig:overview}(a), $\mathcal{W}_\tau$ spans clean previously generated history tokens, followed by the next \emph{emitted token} and progressively noisier future continuation tokens.
At each inference step, the emitted token is fully denoised, decoded into robot motion frames, and appended to the history as the window advances.

\noindent\textbf{Stage 1: Robot-native part latents and token construction.}
To avoid online retargeting, we design the generator to synthesize motions directly in Unitree G1 motion space at 30\,fps.
Each frame $\mathbf{x}_f=[\mathbf{x}^{\mathrm{root}}_f;\mathbf{x}^{\mathrm{body}}_f]\in\mathbb{R}^{378}$ comprises explicit root features $\mathbf{x}^{\mathrm{root}}_f\in\mathbb{R}^{5}$ (pelvis position and heading) and body features $\mathbf{x}^{\mathrm{body}}_f\in\mathbb{R}^{373}$ (link positions, 6D rotations, linear velocities, and four sole-contact indicators; \cref{sec:supp_features}).
To support body-part-specific control, we partition $\mathbf{x}^{\mathrm{body}}_f$ along the robot's kinematic tree into six disjoint body parts $p\in\Parts=\{\mathrm{torso},\mathrm{head},\mathrm{larm},\mathrm{rarm},\mathrm{lleg},\mathrm{rleg}\}$ with part features $\mathbf{x}^{p}_f\in\mathbb{R}^{d_p}$ ($\sum_{p\in\Parts}d_p=373$), and group every four consecutive frames $[n]=\{4n-3,\dots,4n\}$ into one 7.5\,Hz chunk indexed by $n$.
Root features $\mathbf{x}^{\mathrm{root}}_{[n]}\in\mathbb{R}^{20}$ are retained explicitly, while each part chunk $\mathbf{x}^{p}_{[n]}\in\mathbb{R}^{4\times d_p}$ is compressed into an 8-D latent $\z^{p}_n\in\mathbb{R}^{8}$ by a causal encoder $\mathcal{E}_\phi$ and reconstructed as $\hat{\mathbf{x}}^{p}_{[n]}$ by a causal decoder $\mathcal{D}_\phi$ (with parameters $\phi$):
\begin{equation}
\begin{aligned}
\z^{\mathrm{root}}_n &= \mathbf{x}^{\mathrm{root}}_{[n]},\\
\z^p_n &= \mathcal{E}_\phi(\mathbf{x}^p_{[n]}),\\
\hat{\mathbf{x}}^p_{[n]} &= \mathcal{D}_\phi(\z^p_n).
\end{aligned}
\label{eq:latent}
\end{equation}
Within $(\mathcal{E}_\phi,\mathcal{D}_\phi)$, message passing over the kinematic part graph and root-conditioned decoding keep part reconstructions coherent with global motion; we train $(\mathcal{E}_\phi,\mathcal{D}_\phi)$ following MotionStreamer~\cite{xiao2025motionstreamer} with auxiliary per-part reconstruction losses (\cref{sec:supp_ae}) and freeze it thereafter.
To connect the part latents $\z^{p}_n$ to the window tokens $Z_1,\dots,Z_N$ in \cref{fig:overview}(a), we first concatenate the 20-D root slice with all six 8-D part latents into the whole-body motion latent $\z_n=[\z^{\mathrm{root}}_n;\z^{\mathrm{torso}}_n;\dots;\z^{\mathrm{rleg}}_n]\in\mathbb{R}^{68}$.
Appending a 16-D action-plan latent $\mathbf{u}_n\in\mathbb{R}^{16}$ encoding active frame-level semantics~\cite{nazarenus2026actionplan} forms the $n$-th full token $Z_n=[\z_n;\mathbf{u}_n]\in\mathbb{R}^{84}$, and stacking all $N$ tokens in $\mathcal{W}_\tau$ yields the window sequence $\Z=[Z_1,\dots,Z_N]^{\top}\in\mathbb{R}^{N\times84}$.

\noindent\textbf{Stage 2: Part-aware rectified flow and whole-body coordination.}
Following diffusion forcing~\cite{chen2024diffusionforcing}, each token $Z_n$ ($n\in\{1,\dots,N\}$) in $\mathcal{W}_\tau$ receives an independent flow time $t_n\in[0,1]$, where $t_n=0$ indicates a clean token and $t_n=1$ indicates pure Gaussian noise (during streaming inference, $t_n=(n-1)T$ ramps linearly across active tokens with step $T=1/(N-1)$, as shown in \cref{fig:overview}(a)).
Let $\mathbf{t}=(t_1,\dots,t_N)^{\top}\in[0,1]^{N}$ collect the per-token flow times, and let $\odot$ denote the element-wise product, with $\mathbf{t}$ broadcast along the channel dimension so that $t_n$ scales all 84 channels of token $Z_n$.
Drawing noise $\boldsymbol{\epsilon}\sim\mathcal{N}(\mathbf{0},\mathbf{I})$ in $\mathbb{R}^{N\times84}$, we form the noisy window $\tilde{\Z}$ and train the velocity predictor $\mathbf{v}_\theta$ (parameters $\theta$, outputting per-token velocities $[\hat{\mathbf{v}}_1,\dots,\hat{\mathbf{v}}_N]^{\top}\in\mathbb{R}^{N\times84}$) with
\begin{equation}
\begin{aligned}
\tilde{\Z}&=(1-\mathbf{t})\odot\Z+\mathbf{t}\odot\boldsymbol{\epsilon},\quad \boldsymbol{\epsilon}\sim\mathcal{N}(\mathbf{0},\mathbf{I}),\\
\mathcal{L}_{\mathrm{flow}}&=\mathbb{E}\big\|\mathbf{v}_\theta(\tilde{\Z},\mathbf{t},\mathcal{C}_\tau)-(\boldsymbol{\epsilon}-\Z)\big\|_2^2,
\end{aligned}
\label{eq:rf}
\end{equation}
where $\mathbb{E}[\cdot]$ takes the expectation over training windows, $\mathbf{t}$, and $\boldsymbol{\epsilon}$, and $\mathcal{C}_\tau$ collects all instructions revealed up to $\tau$ whose intervals overlap the window duration $[\tau,\tau+\mathcal{W}_\tau)$:
\begin{equation}
\mathcal{C}_\tau
=
\left\{
l_k \;\middle|\;
s_k\le\tau,\;
[s_k,e_k)\cap[\tau,\tau+\mathcal{W}_\tau)\neq\emptyset
\right\}.
\label{eq:cond_set}
\end{equation}
When a new prompt arrives, $\mathcal{C}_\tau$ updates so only unemitted tokens are regenerated conditioned on clean history.
Prompts in $\mathcal{C}_\tau$ are encoded via frozen CLIP~\cite{radford2021clip} with rotary positional embeddings (RoPE)~\cite{su2021roformer} and non-competitive interval-masked sigmoid attention.
Crucially, body parts are \emph{not} denoised independently without mutual awareness: inside each stage of $\mathbf{v}_\theta$, each noisy token is projected into seven parallel part streams $\mathbf{h}^{p}_n$ for $p\in\Parts^{+}=\{\mathrm{root}\}\cup\Parts$ alongside a shared whole-body stream $\mathbf{g}_n$.
Each part stream $\mathbf{h}^{p}_n$ attends preferentially to prompts involving part $p$, after which gated cross-attention fuses all seven synchronous part features back into the whole-body representation:
\begin{equation}
\mathbf{g}_n \leftarrow \mathbf{g}_n + \alpha_n\,\mathrm{Attn}\big(\mathbf{g}_n,\{\mathbf{h}^{p}_n\}_{p\in\Parts^{+}}\big),
\label{eq:coord}
\end{equation}
where $\mathrm{Attn}$ queries all parts from $\mathbf{g}_n$ and $\alpha_n\in(0,1)$ is a learned context- and $t_n$-dependent scalar gate, followed by whole-body Transformer blocks that jointly predict all part velocities in $\hat{\mathbf{v}}_n$ (\cref{sec:supp_flow}).
Generating any individual part's motion is thus continuously conditioned on all other parts, enabling coordinated whole-body posture and balance adjustments.

\noindent\textbf{Root-smoothness fine-tuning.}
Because a bipedal humanoid tracks references through discrete ground contacts, high-frequency root discontinuities destabilize execution.
We first pretrain the denoiser with
\begin{equation}
\mathcal{L}_{\mathrm{gen}}
=\mathcal{L}_{\mathrm{flow}}
+\lambda_{\mathrm{part}}\mathcal{L}_{\mathrm{part}}
+\lambda_{\mathrm{cls}}\mathcal{L}_{\mathrm{cls}}
+\lambda_{\mathrm{root}}\mathcal{L}_{\mathrm{root}},
\label{eq:gen}
\end{equation}
combining the whole-body flow loss $\mathcal{L}_{\mathrm{flow}}$ (\cref{eq:rf}) with an auxiliary part-stream flow loss $\mathcal{L}_{\mathrm{part}}$, a binary cross-entropy text-to-part classification loss $\mathcal{L}_{\mathrm{cls}}$, and a frame-to-frame root-velocity loss $\mathcal{L}_{\mathrm{root}}$, weighted by $\lambda_{\mathrm{part}},\lambda_{\mathrm{cls}},\lambda_{\mathrm{root}}$.
Pretraining alone leaves brief pelvis stalls across 4-frame token boundaries ($28\times$ higher horizontal root jerk than captured data), so we fine-tune under
\begin{equation}
\mathcal{L}_{\mathrm{total}}
=\mathcal{L}_{\mathrm{gen}}
+\lambda_{\mathrm{rs}}\mathcal{L}_{\mathrm{rs}},
\label{eq:total}
\end{equation}
where $\lambda_{\mathrm{rs}}$ is a global scalar weight and $\mathcal{L}_{\mathrm{rs}}$ penalizes first- and second-order finite-difference errors of the predicted root trajectory across token seams, weighted per token by $(1-t_n)^2$ to emphasize nearly clean tokens ($t_n\approx0$).
From \cref{eq:latent,eq:rf}, the one-step clean estimate $\hat{\Z}=\tilde{\Z}-\mathbf{t}\odot\mathbf{v}_\theta(\tilde{\Z},\mathbf{t},\mathcal{C}_\tau)$ stores root kinematics $\z^{\mathrm{root}}_n=\mathbf{x}^{\mathrm{root}}_{[n]}$ explicitly, yielding the predicted root trajectory directly without invoking $\mathcal{D}_\phi$ (details in \cref{sec:supp_flow}).

\subsection{Stable general tracker}
\label{sec:controller}

\noindent\textbf{Generator-augmented learning with a world model.}
A tracker trained exclusively on motion-capture data struggles with the novel cross-part compositions and mid-motion transitions produced during live streaming.
We therefore freeze the trained generator and collect a diverse corpus of streamed multi-track timelines and scripted transitions, $\mathcal{M}_{\mathrm{gen}}$, which we combine with offline retargeted motion-capture datasets $\mathcal{M}_{\mathrm{data}}=\mathcal{M}_{\mathrm{HumanML3D}}\cup\mathcal{M}_{\mathrm{LAFAN1}}$ (from HumanML3D~\cite{guo2022humanml3d} and LAFAN1~\cite{harvey2020lafan1}; see \cref{fig:overview}(b)) to form the controller's training library $\mathcal{M}_{\mathrm{tracker}}=\mathcal{M}_{\mathrm{data}}\cup\mathcal{M}_{\mathrm{gen}}$ (\cref{sec:supp_ctrl}).
Following SuperMimic~\cite{liao2026supermimic}, we train the whole-body policy $\pi_\psi$ (parameters $\psi$) efficiently via a learned differentiable world model $\mathcal{F}_\omega$ (parameters $\omega$).
At each 50\,Hz control step $i$, $\pi_\psi$ observes a lookahead window $\bar{\mathbf{S}}_i$ of future reference frames and a history $\mathbf{O}_i$ of noisy proprioceptive observations, and outputs joint actions $\mathbf{a}_i\in\mathbb{R}^{29}$:
\begin{equation}
\mathbf{a}_i=\pi_\psi(\bar{\mathbf{S}}_i,\mathbf{O}_i),
\label{eq:policy}
\end{equation}
which specify residual PD joint-position setpoints around the nominal standing pose.
During parallel simulation rollouts, state transitions $(\mathbf{s}_i,\mathbf{a}_i,\mathbf{s}_{i+1},\boldsymbol{\xi})$---mapping the simulator robot state $\mathbf{s}_i$ to the next state $\mathbf{s}_{i+1}$ under privileged domain-randomization parameters $\boldsymbol{\xi}$---are logged into a replay buffer.
Starting from a logged state $\hat{\mathbf{s}}_0=\mathbf{s}_i$, the deterministic world model $\mathcal{F}_\omega$ predicts the next state $\hat{\mathbf{s}}_{i+1}$ from the current state $\hat{\mathbf{s}}_i$, action $\mathbf{a}_i$, and $\boldsymbol{\xi}$:
\begin{equation}
\hat{\mathbf{s}}_{i+1}=\mathcal{F}_\omega(\hat{\mathbf{s}}_i,\mathbf{a}_i,\boldsymbol{\xi}),
\label{eq:wm_step}
\end{equation}
and is trained by rolling out autoregressively over $L_{\mathrm{fit}}$-step replay windows ($j\in\{1,\dots,L_{\mathrm{fit}}\}$) to minimize multi-step $\ell_2$ prediction error $\mathcal{L}_{\mathrm{WM}}(\omega)=\mathbb{E}\big[\sum_{j=1}^{L_{\mathrm{fit}}}\|\hat{\mathbf{s}}_j-\mathbf{s}_j\|_2^2\big]$.
With $\mathcal{F}_\omega$ frozen, we then optimize $\pi_\psi$ via analytic backpropagation through $L$-step imagined rollouts:
\begin{equation}
\hat{J}(\psi)=\mathbb{E}\Big[\sum_{i=0}^{L-1}\gamma^{i}\,\hat{\eta}_i\,\hat{r}_{i+1}+\gamma^{L}\hat{\eta}_L\,V_\nu(\hat{\mathbf{s}}_L,\bar{\mathbf{S}}_L,\boldsymbol{\xi})\Big],
\label{eq:wm}
\end{equation}
where $\hat{r}_{i+1}$ is the step reward computed analytically from predicted kinematics $\hat{\mathbf{s}}_{i+1}$, $\gamma\in(0,1)$ is the discount factor, $V_\nu$ (parameters $\nu$) is the privileged value critic bootstrapping terminal return at horizon $L$, and the survival weight $\hat{\eta}_i\in[0,1]$ evolves via $\hat{\eta}_0=1$, $\hat{\eta}_{i+1}=\hat{\eta}_i(1-\hat{d}_{i+1})$ using a differentiable sigmoid termination probability $\hat{d}_{i+1}\in(0,1)$ based on root-height and tilt criteria~\cite{liao2025beyondmimic,liao2026supermimic}.
Each iteration alternates between simulation rollouts, world-model fitting, and policy optimization through imagination (\cref{fig:overview}(b)).

\noindent\textbf{Unified recovery with a hidden reference.}
Unlike StableMimic~\cite{wu2026stablemimic}, which pairs separate tracking and recovery experts through a learned gating network, we unify both behaviors inside a \emph{single} policy using an asymmetric hidden-reference design.
Each training environment operates in one of three modes, $\chi\in\{\mathrm{track},\mathrm{rec},\mathrm{blend}\}$.
Recovery episodes initialize from fallen configurations and supervise the reward and critic using a hidden get-up reference sequence $\mathbf{S}^{\mathrm{up}}$ that is never observed by the actor $\pi_\psi$.
Consequently, the policy learns to recognize falls and execute get-up maneuvers purely from onboard proprioception, requiring neither a mode classifier nor an external state estimator at deployment.
Once $\mathbf{S}^{\mathrm{up}}$ completes, the episode enters a blending phase that smoothly interpolates the per-step reward from recovery to reference tracking:
\begin{equation}
\begin{alignedat}{2}
&r_{\mathrm{track}}
&&{}= \mathcal{R}(\mathbf{s},\mathbf{s}^{\mathrm{ref}}),\\
&r_{\mathrm{rec}}
&&{}= \lambda_{\mathrm{up}}\,
   \mathcal{R}_{\mathrm{up}}(\mathbf{s},\mathbf{s}^{\mathrm{up}}),\\
&r_{\mathrm{blend}}
&&{}= (1-\kappa)\,r_{\mathrm{rec}}
   + \kappa\,r_{\mathrm{track}},
\end{alignedat}
\label{eq:mode}
\end{equation}
where $\mathbf{s}$, $\mathbf{s}^{\mathrm{ref}}$, and $\mathbf{s}^{\mathrm{up}}\in\mathbf{S}^{\mathrm{up}}$ denote the instantaneous robot, tracking-reference, and get-up-reference states at the current control step, $\mathcal{R}$ is the whole-body tracking reward, $\mathcal{R}_{\mathrm{up}}$ is its heading-invariant recovery counterpart scaled by $\lambda_{\mathrm{up}}>0$, and $\kappa\in[0,1]$ ramps linearly from 0 to 1 over the blend duration until full tracking resumes.

\noindent\textbf{Fall-state curriculum.}
Let $p_{\mathrm{rec}}\in[0,1]$ denote the probability of initializing a training episode in recovery mode ($\chi=\mathrm{rec}$).
Setting $p_{\mathrm{rec}}=0.5$ early in training establishes reliable fall recovery, but holding it fixed throughout training induces a systematic failure mode: the policy over-associates low pelvis heights with accidental falls and erroneously stands up whenever a target reference intentionally stays close to the ground (e.g., crawling, kneeling, or lying down).
To resolve this tension, we apply a two-stage fall-state curriculum that anneals $p_{\mathrm{rec}}$ from 0.5 down to 0.2 in the later stage of training, preserving rapid get-up capability while substantially sharpening fidelity on floor-level motions (\cref{sec:exp_ablation}).

\section{Experiments}
\label{sec:exp}

Our experiments are designed to answer four core questions:
(1)~Does our robot-native streaming generator faithfully follow language instructions while closely matching real humanoid kinematics?
(2)~Does pairing this generator with a generator-augmented whole-body controller yield higher physical executability and tracking accuracy than existing pipelines (\cref{sec:exp_main})?
(3)~How does each design choice---root-smoothness fine-tuning, a unified single-network policy, and the fall-state curriculum---contribute to smoothness, tracking precision, and recovery reliability (\cref{sec:exp_ablation})?
(4)~Does the complete framework transfer zero-shot to a physical Unitree G1 for live multi-track text control and autonomous fall recovery (\cref{sec:exp_real})?

\subsection{Experimental setup}
\label{sec:exp_setup}

\noindent\textbf{Datasets and evaluation splits.}
All experiments are conducted on the 29-DoF Unitree G1 humanoid.
We retarget HumanML3D~\cite{guo2022humanml3d} and LAFAN1~\cite{harvey2020lafan1} to the G1 using UMR~\cite{cao2026umr}.
The generator is trained solely on the HumanML3D-G1 training split and evaluated on all 3,711 HumanML3D-G1 test prompts for motion generation quality.
The whole-body controller is trained in MuJoCo Warp on $\mathcal{M}_{\mathrm{tracker}}$, which combines HumanML3D-G1, LAFAN1-G1, and streams produced by the frozen generator ($\mathcal{M}_{\mathrm{gen}}$), with all evaluation clips, validation/test prompts, and demonstration timelines strictly held out.
For physical executability, we evaluate zero-shot sim-to-sim transfer in a separate CPU MuJoCo simulator on two shared test suites: 173 HumanML3D-G1 test prompts (\textbf{T1}) and 331 BABEL-G1 validation chunks of at most 4\,s (\textbf{T2})~\cite{punnakkal2021babel}, following the TextOp protocol~\cite{xie2026textop} (full protocol details in \cref{sec:supp_exec}).

\noindent\textbf{Metrics.}
To assess generation quality in robot space, we train a G1-TMR evaluator~\cite{petrovich2023tmr} on the training splits of HumanML3D-G1 and BABEL-G1 (never used to train any method) and report Fr\'echet Inception Distance (FID), text-to-motion retrieval accuracy among 32 candidates (R@$k$ for $k\in\{1,2,3\}$), multimodal distance (MM-Dist), and kinematic jerk (m/s$^3$) over link positions at 30\,fps.
For physical execution, a rollout is counted as a failure if the mean global body-position error exceeds 0.5\,m~\cite{luo2023phc}.
We report the execution success rate (Succ) and, over successful rollouts, the root-relative mean per-joint position error ($E_{\mathrm{mpjpe}}$, mm) along with first- and second-order tracking errors in velocity ($E_{\mathrm{vel}}$, mm/frame) and acceleration ($E_{\mathrm{acc}}$, mm/frame$^2$).

\noindent\textbf{Baselines.}
We compare \shortname against both robot-native and human-space pipelines.
Among Unitree G1 methods, we evaluate TextOp~\cite{xie2026textop} paired with its released tracker, Kimodo-G1~\cite{rempe2026kimodo} and ARDY-G1~\cite{zhao2026ardy} executed through our controller to isolate generator quality, and ADAPT~\cite{wu2026adapt}, a closed-loop text-conditioned policy evaluated directly from its MuJoCo rollouts in \cref{tab:gen}.
Among human-space generators, we evaluate TimelineControl~\cite{zhang2026timelinecontrol}, ActionPlan~\cite{nazarenus2026actionplan}, MotionStreamer~\cite{xiao2025motionstreamer}, and DartControl~\cite{zhao2025dart}, executing their SMPL outputs either directly via the SMPL interface of SONIC~\cite{luo2026sonic} or via online GMR retargeting~\cite{araujo2025gmr} followed by our controller.
To assess tracking independently of generation, we also compare our controller against SONIC and the TextOp tracker on identical held-out Unitree G1 and SMPL ground-truth motion-capture references.

\begin{table}[!ht]
\centering
\footnotesize
\setlength{\tabcolsep}{3.0pt}
\resizebox{\linewidth}{!}{%
\begin{tabular}{@{}lcccccc@{}}
\toprule
Method & FID$\downarrow$ & R@1$\uparrow$ & R@2$\uparrow$ & R@3$\uparrow$ & MM-Dist$\downarrow$ & Jerk \\
\midrule

Ground truth                          & 0.000 & 0.641 & 0.809 & 0.876 & 0.718 & 28.7 \\
TextOp~\cite{xie2026textop}           & 0.738 & 0.202 & 0.300 & 0.362 & 1.318 & 156.4 \\
ADAPT~\cite{wu2026adapt}              & 0.676 & 0.055 & 0.104 & 0.148 & 1.361 & 73.7 \\
Kimodo-G1~\cite{rempe2026kimodo}      & 0.621 & 0.346 & 0.486 & 0.564 & 1.218 & 52.7 \\
Ours                                  & \textbf{0.015} & \textbf{0.638} & \textbf{0.799} & \textbf{0.866} & \textbf{0.708} & 193.8 \\

\bottomrule
\end{tabular}%
}
\caption{\textbf{Robot-native generator comparison.}
Evaluation on 3,711 HumanML3D-G1 test prompts using a shared G1-TMR evaluator. Results are averaged over three seeds, except Kimodo-G1 (one seed). Jerk is reported in m/s$^3$; bold denotes the best semantic and distributional score among generated methods.}
\label{tab:gen}
\end{table}

\begin{table*}[t]
\providecommand{\std}[1]{\,{\scriptsize$\pm$#1}}
\centering
\footnotesize
\setlength{\tabcolsep}{4.0pt}
\resizebox{\linewidth}{!}{%
\begin{tabular}{@{}llcccccccc@{}}
\toprule
 & & \multicolumn{4}{c}{T1: HumanML3D-G1 test} & \multicolumn{4}{c}{T2: BABEL-G1 val} \\
\cmidrule(lr){3-6}\cmidrule(l){7-10}
Generator & Controller & Succ & $E_{\mathrm{mpjpe}}$ & $E_{\mathrm{vel}}$ & $E_{\mathrm{acc}}$ & Succ & $E_{\mathrm{mpjpe}}$ & $E_{\mathrm{vel}}$ & $E_{\mathrm{acc}}$ \\
 & & (\%)\,$\uparrow$ & (mm)\,$\downarrow$ & (mm/frame)\,$\downarrow$ & (mm/frame$^2$)\,$\downarrow$ & (\%)\,$\uparrow$ & (mm)\,$\downarrow$ & (mm/frame)\,$\downarrow$ & (mm/frame$^2$)\,$\downarrow$ \\
\midrule
\multicolumn{10}{@{}l}{\emph{Unitree G1 generators, end to end}} \\
Ours & Ours & \textbf{97.1}\std{1.3} & \textbf{16.8}\std{5.4} & 3.11\std{1.88} & \textbf{1.30}\std{0.95} & 95.2\std{1.2} & \textbf{18.0}\std{6.7} & 4.21\std{3.23} & 2.03\std{1.88} \\
Kimodo-G1~\cite{rempe2026kimodo} & Ours & 95.4\std{1.6} & 19.1\std{6.5} & 3.70\std{2.43} & 1.84\std{1.53} & 96.7\std{1.0} & 19.8\std{9.2} & 3.94\std{2.64} & 2.13\std{1.82} \\
ARDY-G1~\cite{zhao2026ardy} & Ours & 93.1\std{1.9} & 18.0\std{5.8} & 3.15\std{2.30} & 1.73\std{1.41} & 97.6\std{0.8} & 18.8\std{10.9} & \textbf{3.19}\std{2.58} & \textbf{1.82}\std{1.86} \\
TextOp~\cite{xie2026textop} & TextOp tracker & 89.6\std{2.3} & 23.5\std{6.0} & 5.28\std{4.00} & 3.49\std{2.48} & 88.2\std{1.8} & 26.9\std{11.4} & 7.01\std{5.05} & 4.46\std{3.33} \\
\midrule
\multicolumn{10}{@{}l}{\emph{Human-space generators, online GMR retargeting}} \\
TimelineControl~\cite{zhang2026timelinecontrol} & Ours & 93.1\std{1.9} & 21.2\std{6.4} & 4.81\std{2.71} & 4.63\std{2.32} & 89.7\std{1.7} & 24.6\std{10.5} & 8.00\std{5.46} & 8.24\std{6.40} \\
ActionPlan~\cite{nazarenus2026actionplan} & Ours & 93.1\std{1.9} & 21.7\std{6.0} & 5.42\std{2.84} & 4.67\std{2.36} & 91.8\std{1.5} & 23.3\std{7.2} & 6.24\std{3.58} & 5.45\std{3.29} \\
MotionStreamer~\cite{xiao2025motionstreamer} & Ours & 93.6\std{1.9} & 21.8\std{7.6} & 4.73\std{2.52} & 3.84\std{1.94} & \textbf{98.2}\std{0.7} & 23.3\std{10.4} & 5.17\std{3.04} & 4.31\std{2.77} \\
DartControl~\cite{zhao2025dart} & Ours & 94.8\std{1.7} & 18.7\std{4.7} & \textbf{3.10}\std{2.39} & 1.81\std{1.28} & 94.6\std{1.2} & 21.6\std{7.4} & 4.58\std{3.10} & 2.70\std{1.78} \\
\midrule
\multicolumn{10}{@{}l}{\emph{Human-space generators, SMPL input}} \\
TimelineControl~\cite{zhang2026timelinecontrol} & SONIC & 85.5\std{2.7} & 41.6\std{12.5} & 5.87\std{3.50} & 4.74\std{2.48} & 70.1\std{2.5} & 44.5\std{11.9} & 7.80\std{4.79} & 6.67\std{4.65} \\
ActionPlan~\cite{nazarenus2026actionplan} & SONIC & 86.7\std{2.6} & 42.4\std{13.4} & 6.33\std{3.02} & 4.88\std{2.24} & 79.2\std{2.2} & 41.0\std{11.0} & 7.06\std{3.81} & 5.63\std{3.50} \\
MotionStreamer~\cite{xiao2025motionstreamer} & SONIC & 85.5\std{2.7} & 41.8\std{14.9} & 5.74\std{3.02} & 4.07\std{2.02} & 91.8\std{1.5} & 44.3\std{15.7} & 6.09\std{3.26} & 4.40\std{2.32} \\
DartControl~\cite{zhao2025dart} & SONIC & 82.7\std{2.9} & 39.8\std{7.8} & 3.89\std{2.91} & 2.00\std{1.29} & 90.3\std{1.6} & 43.8\std{12.4} & 5.35\std{3.70} & 2.80\std{1.86} \\
\midrule
\multicolumn{10}{@{}l}{\emph{Ground truth through each controller}} \\
GT (Unitree G1) & Ours & 96.5\std{1.4} & 18.0\std{6.8} & 3.50\std{2.60} & 1.51\std{1.45} & 89.1\std{1.7} & 23.7\std{11.6} & 4.53\std{3.71} & 2.21\std{2.07} \\
GT (Unitree G1) & SONIC & 88.4\std{2.4} & 23.2\std{7.5} & 4.39\std{3.06} & 1.90\std{1.63} & 84.0\std{2.0} & 25.9\std{11.3} & 4.92\std{3.05} & 2.42\std{1.59} \\
GT (Unitree G1) & TextOp tracker & 93.1\std{1.9} & 24.6\std{7.2} & 5.21\std{3.36} & 2.07\std{1.68} & 82.5\std{2.1} & 28.1\std{11.4} & 5.52\std{3.66} & 2.41\std{1.84} \\
GT (SMPL) & GMR + Ours & 95.4\std{1.6} & 22.4\std{7.6} & 4.56\std{3.40} & 2.37\std{2.43} & -- & -- & -- & -- \\
GT (SMPL) & SONIC & 80.9\std{3.0} & 42.1\std{10.8} & 5.52\std{3.80} & 2.65\std{2.68} & -- & -- & -- & -- \\
\bottomrule
\end{tabular}%
}
\caption{\textbf{Physical executability in CPU MuJoCo.}
References generated from 173 HumanML3D-G1 test prompts (T1) and 331 BABEL-G1 validation chunks of at most 4\,s (T2) are executed under nominal dynamics; ground-truth rows track the motion-capture clips corresponding to the same texts. Values report mean $\pm$ std across rollouts; bold denotes the best result among generator pipelines.}
\label{tab:exec}
\end{table*}

\subsection{Comparison with baselines}
\label{sec:exp_main}

\noindent\textbf{Semantic fidelity and distributional realism.}
\Cref{tab:gen} compares robot-native motion generation on the 3,711 HumanML3D-G1 test prompts.
Our generator achieves the strongest text alignment and distributional fidelity among the compared G1 methods, approaching ground-truth retrieval performance: it reaches an R@1 of 0.638 (vs.\ 0.641 for ground truth), an R@3 of 0.866 (vs.\ 0.876), and an MM-Dist of 0.708 (vs.\ 0.718).
Compared with Kimodo-G1, our generator improves R@3 by 30.2 percentage points (0.866 vs.\ 0.564) and reduces FID from 0.621 to 0.015, while also outperforming TextOp (0.362 R@3, 0.738 FID) and ADAPT (0.148 R@3, 0.676 FID).
On raw kinematic smoothness, our streaming references exhibit higher jerk (193.8\,m/s$^3$) than offline Kimodo-G1 (52.7\,m/s$^3$), physics-filtered ADAPT rollouts (73.7\,m/s$^3$), and ground truth (28.7\,m/s$^3$), remaining comparable to streaming TextOp (156.4\,m/s$^3$).
Crucially, however, this high-frequency kinematic jitter is naturally damped by physical dynamics during closed-loop execution: once executed by our controller on T1, the jerk of our motion drops to 32.7\,m/s$^3$---smoother than the executed ground truth (37.8\,m/s$^3$)---while preserving semantic fidelity (executed R@3 of 0.868 on T1).

\noindent\textbf{End-to-end physical executability.}
\Cref{tab:exec} evaluates complete generator--controller pipelines in CPU MuJoCo.
\shortname achieves 97.1\% execution success on T1---exceeding even executed ground-truth motion capture (96.5\%)---and 95.2\% on T2, outperforming the full TextOp pipeline by 7.5 and 7.0 percentage points while reducing $E_{\mathrm{mpjpe}}$ by 28.5\% on T1 (16.8 vs.\ 23.5\,mm) and 33.1\% on T2 (18.0 vs.\ 26.9\,mm).
Across all generator pipelines, \shortname attains the lowest $E_{\mathrm{mpjpe}}$ on both benchmarks (16.8 and 18.0\,mm) and the lowest $E_{\mathrm{acc}}$ on T1 (1.30\,mm/frame$^2$).
Even when Kimodo-G1 and ARDY-G1 share our controller, \shortname maintains lower pose error on both splits and higher completion on T1 (97.1\% vs.\ 95.4\% and 93.1\%), indicating strong compatibility between our generated references and the generator-augmented tracker; on the shorter T2 chunks, MotionStreamer (98.2\%) and ARDY-G1 (97.6\%, with $E_{\mathrm{vel}}=3.19$ and $E_{\mathrm{acc}}=1.82$) reach slightly higher completion or lower derivative errors under our controller, whereas \shortname tracks its generated poses most accurately ($E_{\mathrm{mpjpe}}=18.0$\,mm).
Comparing \shortname directly against its human-space counterpart TimelineControl (paired with online GMR retargeting and our controller) further isolates the benefit of robot-native generation, improving completion from 93.1\% to 97.1\% on T1 and from 89.7\% to 95.2\% on T2 while reducing $E_{\mathrm{acc}}$ by more than $3.5\times$ (4.63 vs.\ 1.30\,mm/frame$^2$) and $4\times$ (8.24 vs.\ 2.03\,mm/frame$^2$) by avoiding frame-by-frame inverse-kinematics retargeting noise.
Moreover, across all four human-space generators, executing through GMR and our controller consistently outperforms SONIC's SMPL mode, raising success from 82.7--86.7\% to 93.1--94.8\% on T1 and nearly halving $E_{\mathrm{mpjpe}}$ from 39.8--44.5\,mm to 18.7--24.6\,mm.

\noindent\textbf{Controller comparison on fixed ground-truth references.}
To verify that our controller's gains do not stem solely from overfitting to our own generator, the bottom block of \cref{tab:exec} evaluates all controllers on identical held-out motion-capture references.
On Unitree G1 ground truth, our controller outperforms SONIC and the TextOp tracker across every metric on both datasets: on T1, it reaches 96.5\% success (vs.\ 88.4\% for SONIC and 93.1\% for TextOp) with 18.0\,mm $E_{\mathrm{mpjpe}}$ (vs.\ 23.2 and 24.6\,mm); on T2, it achieves 89.1\% success (vs.\ 84.0\% and 82.5\%) with 23.7\,mm $E_{\mathrm{mpjpe}}$ (vs.\ 25.9 and 28.1\,mm).
Even on raw SMPL ground truth, GMR combined with our controller attains 95.4\% success and 22.4\,mm $E_{\mathrm{mpjpe}}$, surpassing SONIC by 14.5 percentage points (80.9\%) while nearly halving tracking error (42.1\,mm).
Thus, augmenting the motion library with generated streams strengthens general-purpose whole-body tracking on real captured motions as well.

\noindent\textbf{Multi-track timelines and severe push recovery in simulation.}
Beyond single-prompt benchmarks, we stress-test \shortname on 25 multi-track 20\,s timelines spanning martial arts, dance, daily errands, and workout routines, where two to three whole-body and arm instructions overlap concurrently (\cref{sec:supp_sim}).
Under nominal dynamics, our system executes all 25 candidate timelines without a single fall, achieving 28.8--38.2\,mm heading-invariant MPJPE across the showcase sequences.
When subjected to 300 severe 0.2\,s torso impulses of 600--1000\,N---every one of which knocks the humanoid completely to the floor---our single unified policy autonomously stands back up within 4\,s and rejoins the ongoing timeline in 77\% of knockdowns (reaching 86\% at 1000\,N with a median stand-up time of 1.8\,s; \cref{sec:supp_video_push}).

\subsection{Ablations}
\label{sec:exp_ablation}

\begin{table}[t]
\centering
\footnotesize
\setlength{\tabcolsep}{3.0pt}
\resizebox{\linewidth}{!}{%
\begin{tabular}{@{}llccccccc@{}}
\toprule
Set & Model & FID$\downarrow$ & R@1$\uparrow$ & R@3$\uparrow$ & MM-Dist$\downarrow$ & Jerk$\downarrow$ & Root jerk$\downarrow$ & Seam ratio$\downarrow$ \\
\midrule
T1 & Ground truth & 0.000 & 0.641 & 0.876 & 0.718 & 28.7 & 17.0 & 1.00 \\
 & w/o $\mathcal{L}_{\mathrm{rs}}$ & 0.012 & 0.636 & 0.865 & 0.709 & 240.1 & 226.1 & 1.17 \\
 & with $\mathcal{L}_{\mathrm{rs}}$  & 0.015 & 0.634 & 0.863 & 0.708 & 192.4 & 178.4 & 1.07 \\
\midrule
T2 & Ground truth & 0.000 & 0.506 & 0.701 & 0.824 & 59.6 & 34.9 & 1.00 \\
 & w/o $\mathcal{L}_{\mathrm{rs}}$ & 0.606 & 0.253 & 0.414 & 1.289 & 385.5 & 356.9 & 1.48 \\
 & with $\mathcal{L}_{\mathrm{rs}}$  & 0.617 & 0.264 & 0.432 & 1.279 & 271.8 & 247.1 & 1.31 \\
\bottomrule
\end{tabular}%
}
\caption{\textbf{Ablation on root-smoothness fine-tuning ($\mathcal{L}_{\mathrm{rs}}$).}
Evaluated on HumanML3D-G1 test (T1) and BABEL-G1 val (T2). Jerk and root jerk are reported in m/s$^3$; Seam ratio denotes the ratio of token-boundary jerk to within-token jerk (1.00 = seamless).}
\label{tab:abl_rs}
\end{table}

\begin{figure*}[t]
\centering
\begin{minipage}[b]{0.325\linewidth}\centering
\includegraphics[width=\linewidth]{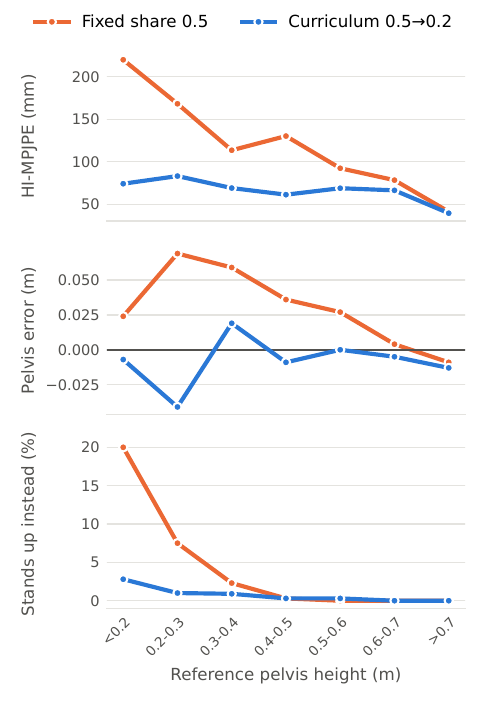}\\
{\small (a) By reference pelvis height}
\end{minipage}\hfill
\begin{minipage}[b]{0.655\linewidth}\centering
\includegraphics[width=\linewidth]{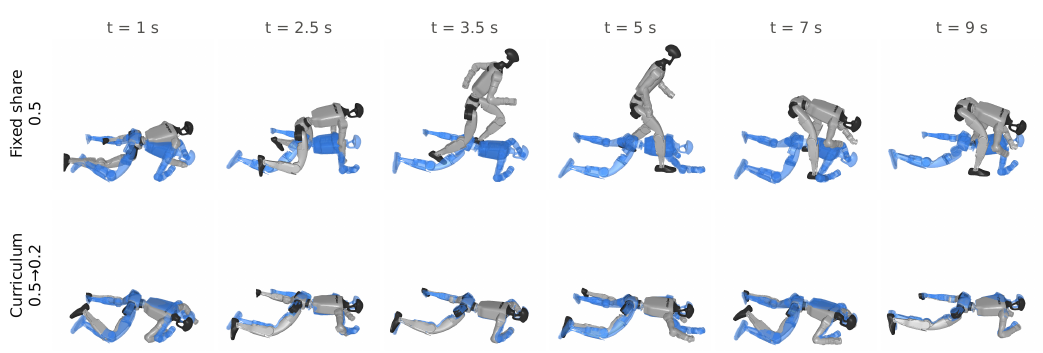}\\
{\small (b) Crawling}\\[4pt]
\includegraphics[width=\linewidth]{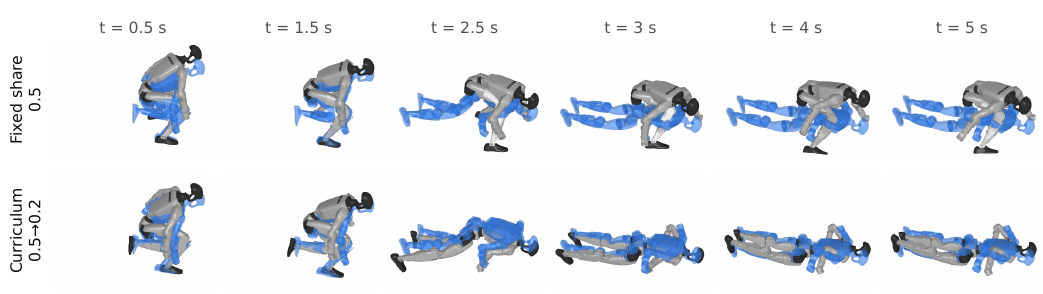}\\
{\small (c) Lying down}
\end{minipage}
\caption{\textbf{Effect of the fall-state curriculum on low-root motions.}
(a)~Tracking error, signed pelvis-height error, and fraction of low-root tracking episodes in which the robot erroneously stands up, binned by reference pelvis height.
(b, c)~Executed rollouts (gray) overlaid with target references (blue): under a fixed $p_{\mathrm{rec}}=0.5$, the policy defaults to standing up or hovering in a crouch, whereas annealing $p_{\mathrm{rec}}$ to $0.2$ enables accurate floor-level tracking.}
\label{fig:abl_fall}
\end{figure*}

\noindent\textbf{Root-smoothness loss.}
\Cref{tab:abl_rs} isolates the effect of fine-tuning with $\mathcal{L}_{\mathrm{rs}}$ (\cref{eq:total}) against an identical generator trained from scratch with $\lambda_{\mathrm{rs}}=0$.
Adding $\mathcal{L}_{\mathrm{rs}}$ substantially reduces reference jitter on both splits: total jerk drops by 19.9\% on T1 (240.1 to 192.4\,m/s$^3$) and by 29.5\% on T2 (385.5 to 271.8\,m/s$^3$), driven primarily by a 21.1\%--30.8\% reduction in root jerk.
Correspondingly, the seam ratio---the ratio of jerk at 4-frame token boundaries to within-token jerk, where 1.00 indicates seamless ground-truth motion---falls from 1.17 to 1.07 on T1 and from 1.48 to 1.31 on T2.
These smoothness gains preserve semantic alignment on T1 (R@3 of 0.863 vs.\ 0.865; MM-Dist of 0.708 vs.\ 0.709, with a negligible 0.003 FID shift) and even improve retrieval accuracy on the out-of-distribution T2 split (R@3 rising from 0.414 to 0.432).

\begin{table}[t]
\centering
\footnotesize
\setlength{\tabcolsep}{3.0pt}
\resizebox{\linewidth}{!}{%
\begin{tabular}{@{}lccrccc@{}}
\toprule
Actor & Experts & Gate & Params & MPJPE & Get-up & Push recovery \\
 & & & & (mm)\,$\downarrow$ & (\%)\,$\uparrow$ & (\%)\,$\uparrow$ \\
\midrule
Single network  & 1 & -- & 17.8M & 27.6 & 95 / 95 & 100 / 98 \\
MoE (StableMimic-style) & 2 & \checkmark & 27.1M & 26.1 & 95 / 93 & 100 / 100 \\
\bottomrule
\end{tabular}%
}
\caption{\textbf{Single unified policy vs.\ mixture of experts.}
Comparison against a StableMimic-style MoE trained with the same recipe. Get-up and push-recovery success rates are reported as HumanML3D-G1 test / BABEL-G1 val.}
\label{tab:abl_moe}
\end{table}

\noindent\textbf{Single network vs.\ mixture of experts.}
StableMimic~\cite{wu2026stablemimic} decouples tracking and recovery using a mixture-of-experts (MoE) policy in which a learned gate blends separate tracking and recovery experts.
\Cref{tab:abl_moe} compares our single unified network against a StableMimic-style MoE trained under the exact same recipe, using our network as its tracking expert.
Our single policy eliminates 34.3\% of parameters (17.8M vs.\ 27.1M) and removes both the second expert and gating module, yet matches or exceeds MoE get-up reliability (95\%/95\% vs.\ 95\%/93\% across T1/T2) and push recovery (100\%/98\% vs.\ 100\%/100\%) while incurring only a 1.5\,mm difference in tracking MPJPE (27.6 vs.\ 26.1\,mm).
Given this favorable simplicity--performance trade-off, we adopt the unified single-network policy throughout.

\begin{table}[t]
\centering
\footnotesize
\setlength{\tabcolsep}{3.0pt}
\resizebox{\linewidth}{!}{%
\begin{tabular}{@{}lccccccc@{}}
\toprule
$p_{\mathrm{rec}}$ & Lr-MPJPE & Up & Hands / knees & Test MPJPE & Get-up & Push & Stand \\
 & (mm)\,$\downarrow$ & (\%)\,$\downarrow$ & (\%)\,$\uparrow$ & (mm)\,$\downarrow$ & (\%)\,$\uparrow$ & (\%)\,$\uparrow$ & (s)\,$\downarrow$ \\
\midrule
Fixed  & 127 & 14.8 & 27 / 26 & 28.1 & 95 / 95 & 100 / 98 & 3.2 \\
Curriculum  & 67 & 2.1 & 83 / 95 & 26.6 & 98 / 95 & 100 / 99 & 1.7 \\
\bottomrule
\end{tabular}%
}
\caption{\textbf{Ablation on the fall-state curriculum ($p_{\mathrm{rec}}$).}
Evaluated in MuJoCo comparing fixed $p_{\mathrm{rec}}=0.5$ against annealing $p_{\mathrm{rec}}: 0.5 \to 0.2$. Lr-MPJPE: low-root tracking MPJPE; Up: erroneous stand-up rate during low-root tracking; Hands / knees: floor-level pose tracking accuracy; Get-up and Push: recovery rates on HumanML3D-G1 test / BABEL-G1 val; Stand: mean stand-up time.}
\label{tab:abl_fall}
\end{table}

\begin{figure*}[t]
\centering
\includegraphics[width=\linewidth]{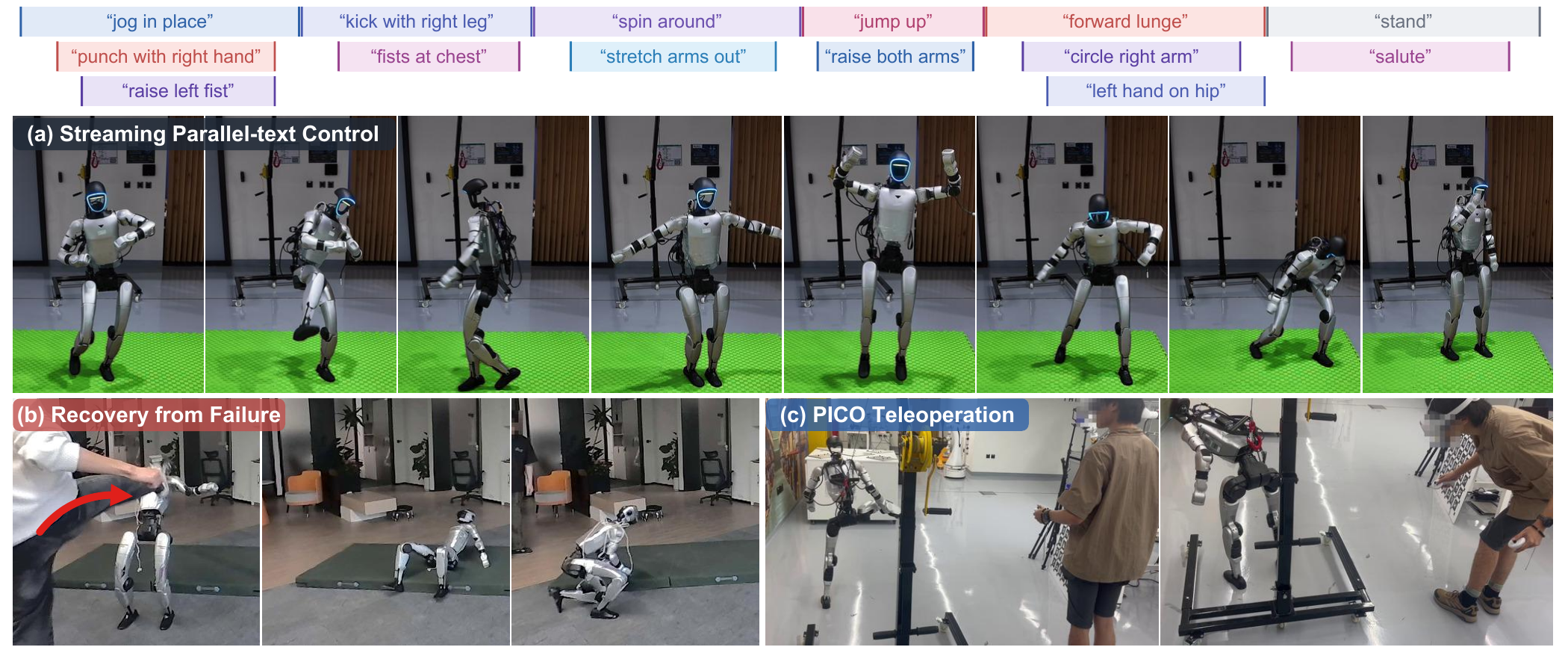}
\caption{
\textbf{Zero-shot real-world deployment on a physical Unitree G1 humanoid.}
(a)~Online streaming execution of overlapping whole-body and body-part instructions (up to three concurrent tracks), with the active text timeline shown above.
(b)~Autonomous proprioceptive fall recovery and seamless tracking resumption after an external kick.
(c)~Real-time whole-body tracking of a live PICO VR teleoperator using the same unified policy.
}
\label{fig:real}
\end{figure*}

\noindent\textbf{Fall-state curriculum.}
Initializing half of all training episodes from fallen states ($p_{\mathrm{rec}}=0.5$) teaches reliable get-up skills, but biases the policy to interpret any low pelvis height as a fall---causing it to stand up prematurely during intentional floor-level motions such as crawling, kneeling, or lying down.
Annealing $p_{\mathrm{rec}}$ from 0.5 to 0.2 later in training (\cref{sec:controller}) effectively resolves this trade-off, as quantified in \cref{tab:abl_fall} and visualized in \cref{fig:abl_fall}.
On low-root motions, the curriculum nearly halves tracking error (Lr-MPJPE dropping from 127 to 67\,mm), reduces erroneous stand-ups by $7\times$ (from 14.8\% to 2.1\%), and boosts hands-and-knees pose fidelity more than threefold (from 27\%/26\% to 83\%/95\%).
\Cref{fig:abl_fall}(a) confirms that these gains concentrate precisely where the reference pelvis approaches the ground, eliminating the severe positive height bias seen under fixed $p_{\mathrm{rec}}=0.5$, while \cref{fig:abl_fall}(b, c) illustrates faithful crawling and lying trajectories that previously collapsed into standing or crouching.
Notably, this specialization does not come at the expense of general tracking or recovery: held-out test MPJPE improves from 28.1 to 26.6\,mm, get-up and push-recovery rates remain at or above the fixed baseline (98\%/95\% and 100\%/99\%), and the mean stand-up time drops nearly in half, from 3.2\,s to 1.7\,s.

\subsection{Real-world deployment}
\label{sec:exp_real}

We deploy \shortname zero-shot on a physical Unitree G1 using a single unified policy---with no separate get-up controller and no external motion-capture system for recovery---and validate three real-world operating regimes in \cref{fig:real} (additional real-robot clips, including autonomous get-up from a prone start to a standing T-pose, and multi-track push-recovery stress tests in simulation are documented in \cref{sec:supp_video} and the supplementary video).

\noindent\textbf{Online streaming parallel-text control.}
In \cref{fig:real}(a), the Unitree G1 executes the 17\,s multi-track timeline from \cref{fig:teaser}(a) end to end.
Our generator synthesizes G1 motion online and streams reference frames ahead of the controller's 50\,Hz playhead as up to three tracks (whole body, left arm, and right arm) overlap simultaneously.
The robot smoothly composes every commanded action in sequence and in parallel, including a front kick, a spin, a dynamic jump with ${\sim}0.2$\,s of flight time, and a forward lunge performed concurrently with right-arm circling and left-hand-on-hip stabilization.

\noindent\textbf{Autonomous fall recovery and resumption.}
In \cref{fig:real}(b), a human kicks the robot hard enough to knock it onto the floor while it is actively tracking a reference motion.
Detecting the fall purely from onboard proprioception, the same policy autonomously executes a get-up maneuver and rejoins the reference trajectory without resets or human intervention.

\noindent\textbf{Generalization to live whole-body teleoperation.}
To verify that our controller generalizes beyond text-generated motions to arbitrary human references in the real world, \cref{fig:real}(c) drives the robot with a live operator wearing a PICO VR headset and handheld controllers whose motion is streamed in real time.
The robot accurately mirrors agile, unbalanced whole-body postures---spreading its arms wide, lifting one leg sideways, raising a high knee, and bending forward toward the floor---while maintaining balance throughout.

\section{Conclusion}
\label{sec:conclusion}

We introduced \shortname, a unified framework that translates online, overlapping, body-part-specific language timelines directly into physically executable whole-body motion on a humanoid robot.
By generating directly in robot space with part-aware causal latents, interval-aware rectified flow, and root-smoothness fine-tuning, our generator eliminates online retargeting distortions and achieves near-ground-truth semantic alignment (R@3 of 0.866 vs.\ 0.876; FID of 0.015).
By augmenting the controller's training library with frozen-generator streams and training a single world-model-based policy with hidden-reference fall recovery and a fall-state curriculum, \shortname closes the streaming distribution gap without multi-expert complexity---surpassing 95\% execution success on both HumanML3D-G1 (97.1\%) and BABEL-G1 (95.2\%) with the lowest root-relative MPJPE across all pipelines.
Zero-shot deployment on a physical Unitree G1 demonstrates live multi-track text control, autonomous proprioceptive fall recovery, seamless motion resumption, and generalization to real-time whole-body teleoperation.

\noindent\textbf{Limitations and future work.}
Our current framework assumes flat ground and does not incorporate exteroceptive terrain perception (e.g., elevation maps or vision) for rough-terrain locomotion or object interaction.
In addition, automatic generation benchmarks rely on learned robot-space retrieval evaluators (G1-TMR), which remain an approximation to human judgment, and some raw generated references for training our controller still exhibit higher kinematic jerk than captured human motion prior to physical execution.
Extending \shortname to perceptive terrain-aware whole-body control and incorporating closed-loop physics feedback during generator post-training are promising directions for future work.

\section*{Use of Large Language Models}
\label{sec:llm_statement}

Large language models (LLMs) were used as assistive tools during manuscript preparation and offline data preprocessing, specifically for extracting body-part training labels from text prompts, polishing English prose, improving readability and conciseness, checking notation consistency, and formatting \LaTeX{} tables and figures. The research ideas, mathematical formulations, experimental design, quantitative results, and scientific conclusions are the work of the authors, who reviewed and edited all assisted text and take full responsibility for the contents of this paper.

{
    \small
    \bibliographystyle{ieeenat_fullname}
    \bibliography{refs}
}

\hyphenation{
  em-bed-ding em-bed-dings
  pro-jec-ted pro-jec-tion
  at-ten-tion in-ter-vals
  se-quence se-quences
  con-di-tion-ing
}

\clearpage
\twocolumn[\centering\Large\textbf{Appendix}\vspace{1.0em}]
\appendix

This appendix provides complete architectural, algorithmic, and experimental details supporting the main paper.
\Cref{sec:supp_method} specifies the Unitree G1 motion representation (\cref{sec:supp_features}), the part-aware causal autoencoder (\cref{sec:supp_ae}), the interval-aware rectified-flow denoiser and training objectives (\cref{sec:supp_flow}), the world-model-trained whole-body controller and generator-augmented motion library (\cref{sec:supp_ctrl}), and the end-to-end streaming deployment loop (\cref{sec:supp_algorithm}).
\Cref{sec:supp_exp} details the physical executability protocol (\cref{sec:supp_exec}), multi-track timeline and 1000\,N push-recovery benchmarks in simulation (\cref{sec:supp_sim}), and physical Unitree G1 experiments (\cref{sec:supp_real}) featured in the supplementary video.

\section{Details of the Method}
\label{sec:supp_method}

\subsection{Unitree G1 motion features}
\label{sec:supp_features}

We model the 29-DoF Unitree G1 using 31 rigid bodies: the root pelvis, the child link of each of its 29 actuated joints, and a virtual head landmark fixed rigidly to the upper torso.
Because the Unitree G1 lacks an actuated neck joint, this virtual landmark preserves spatial grounding for head-oriented language instructions in the generated kinematic space.
All motion features are computed via forward kinematics in MuJoCo, expressed in a heading-canonical, $y$-up coordinate frame, and sampled at 30\,fps.
\Cref{tab:supp_features} summarizes the 378-dimensional per-frame state $\mathbf{x}_f = [\mathbf{x}^{\mathrm{root}}_f; \mathbf{x}^{\mathrm{body}}_f]$.
Rather than predicting scalar joint angles directly---which can accumulate kinematic chain drift---our decoder recovers each 1-DoF hinge angle in closed form from the relative 6D rotations of its parent and child links, guaranteeing that every decoded frame constitutes a kinematically valid Unitree G1 configuration.

\begin{table}[h]
\centering
\small
\setlength{\tabcolsep}{4pt}
\resizebox{\linewidth}{!}{%
\begin{tabular}{@{}llr@{}}
\toprule
Block & Content & Dim. \\
\midrule
$\mathbf{x}^{\mathrm{root}}_f$ & root position, cosine and sine of the heading & 5 \\
\midrule
\multirow{4}{*}{$\mathbf{x}^{\mathrm{body}}_f$} & positions of the 30 non-root bodies relative to the root & 90 \\
 & global 6D rotations of the 31 bodies & 186 \\
 & linear velocities of the 31 bodies & 93 \\
 & sole-contact labels (two per foot) & 4 \\
\midrule
$\mathbf{x}_f$ & total & 378 \\
\bottomrule
\end{tabular}%
}
\caption{\textbf{Per-frame Unitree G1 motion representation} ($\mathbf{x}_f \in \mathbb{R}^{378}$), partitioned into explicit root kinematics and 31-body features at 30\,fps.}
\label{tab:supp_features}
\end{table}

As detailed in \cref{tab:supp_parts}, the 373-dimensional body representation $\mathbf{x}^{\mathrm{body}}_f$ is partitioned along the robot's kinematic tree into six disjoint part vectors $\mathbf{x}^{p}_f \in \mathbb{R}^{d_p}$ ($p \in \Parts$), with each non-root body contributing its root-relative position, global 6D rotation, and linear velocity to exactly one part.

\begin{table}[h]
\centering
\small
\setlength{\tabcolsep}{4pt}
\resizebox{\linewidth}{!}{%
\begin{tabular}{@{}llr@{}}
\toprule
Part & Bodies & $d_p$ \\
\midrule
torso & pelvis and the three waist links & 45 \\
head & virtual head point & 12 \\
left / right arm & seven links from shoulder to wrist & 84 / 84 \\
left / right leg & six links from hip to ankle, two sole contacts & 74 / 74 \\
\midrule
total & 31 bodies, 4 contacts & 373 \\
\bottomrule
\end{tabular}%
}
\caption{\textbf{Kinematic body-part decomposition} of $\mathbf{x}^{\mathrm{body}}_f \in \mathbb{R}^{373}$ across the six disjoint body parts $p \in \Parts$ and their per-frame dimensions $d_p$.}
\label{tab:supp_parts}
\end{table}

\subsection{Autoencoder architecture}
\label{sec:supp_ae}

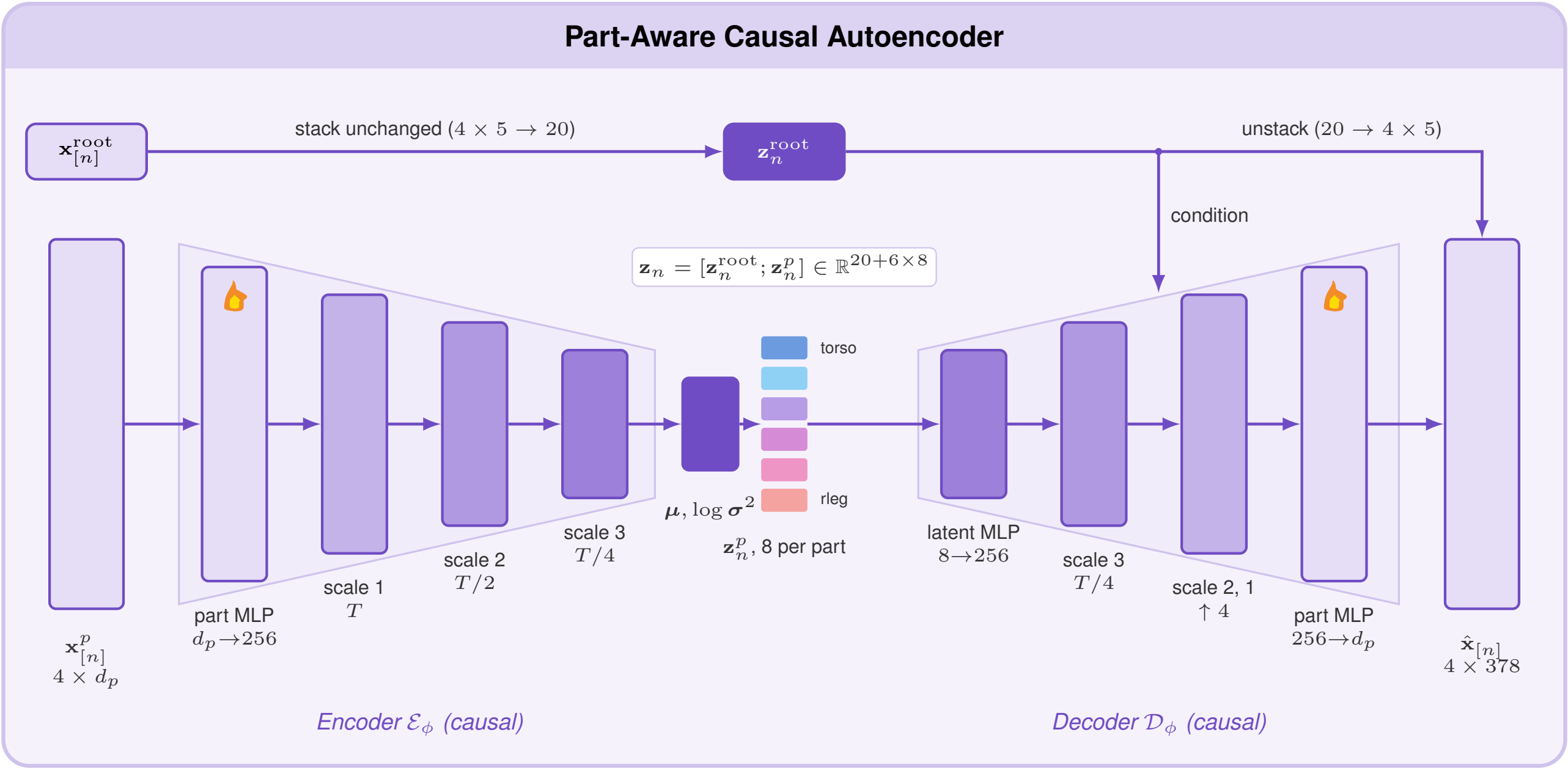
\begin{figure*}[t]
\centering
\definecolor{pnlfill}{HTML}{F6F2FC}
\definecolor{pnlband}{HTML}{DCD2F2}
\definecolor{pnledge}{HTML}{CFC3EC}
\definecolor{ppl}{HTML}{6F4CC3}
\definecolor{pplmid}{HTML}{9C80DA}
\definecolor{ppllt}{HTML}{E6DDF7}
\definecolor{pplxlt}{HTML}{F1ECFA}
\definecolor{lat1}{HTML}{6C9BE0}\definecolor{lat2}{HTML}{8FD0F5}\definecolor{lat3}{HTML}{B79CE6}
\definecolor{lat4}{HTML}{D68BD6}\definecolor{lat5}{HTML}{EE95C5}\definecolor{lat6}{HTML}{F4A3A0}
\definecolor{flame}{HTML}{F28C28}
\begin{tikzpicture}[
  font=\sffamily\fontsize{6}{7}\selectfont, >=latex,
  box/.style={draw=ppl, line width=0.8pt, rounded corners=3pt, align=center, inner sep=3pt, fill=#1},
  box/.default=white,
  nbox/.style={box=ppl, text=white, draw=ppl},
  lay/.style={draw=ppl, line width=0.8pt, rounded corners=2pt, minimum width=7mm, inner sep=0pt, fill=#1},
  lbl/.style={font=\sffamily\fontsize{6}{7}\selectfont, align=center, text=black!80},
  hdr/.style={font=\sffamily\fontsize{7}{8.5}\selectfont\itshape, text=ppl, anchor=west},
  arr/.style={->, line width=0.9pt, ppl},
]
\newcommand{\flameicon}[1]{\fill[flame] (#1) ++(0,-0.13) .. controls +(-0.13,0.02) and +(-0.02,-0.12) .. ++(-0.1,0.13)
  .. controls +(0.02,0.08) and +(-0.04,-0.08) .. ++(0.08,0.17) .. controls +(0.0,0.08) and +(0.0,0.06) .. ++(0.04,-0.06)
  .. controls +(0.1,-0.06) and +(0.08,0.05) .. ++(0.08,-0.12) .. controls +(0.0,-0.08) and +(0.12,0.0) .. cycle;
  \fill[yellow!80!orange] (#1) ++(0,-0.1) .. controls +(-0.06,0.01) and +(0,-0.06) .. ++(-0.05,0.07) .. controls +(0,0.05) and +(-0.02,-0.04) .. ++(0.05,0.08)
  .. controls +(0.03,-0.04) and +(0.03,0.03) .. ++(0.05,-0.08) .. controls +(0,-0.05) and +(0.06,0) .. cycle;}
\fill[pnlfill, rounded corners=8pt] (-0.9,-3.7) rectangle (16.0,4.55);
\begin{scope}
\clip[rounded corners=8pt] (-0.9,-3.7) rectangle (16.0,4.55);
\fill[pnlband] (-0.9,3.85) rectangle (16.0,4.55);
\end{scope}
\draw[pnledge, line width=1.2pt, rounded corners=8pt] (-0.9,-3.7) rectangle (16.0,4.55);
\node[font=\sffamily\fontsize{8.9}{10.5}\selectfont\bfseries] at (7.55,4.2) {Part-Aware Causal Autoencoder};
\node[hdr, anchor=center] at (3.6,-3.25) {Encoder $\mathcal{E}_\phi$ (causal)};
\node[hdr, anchor=center] at (11.6,-3.25) {Decoder $\mathcal{D}_\phi$ (causal)};
\fill[pplxlt] (1.0,1.95) -- (6.15,0.8) -- (6.15,-0.8) -- (1.0,-1.95) -- cycle;
\draw[pnledge, line width=0.6pt] (1.0,1.95) -- (6.15,0.8) -- (6.15,-0.8) -- (1.0,-1.95) -- cycle;
\node[lay=ppllt, minimum height=40mm, minimum width=8mm] (in) at (0,0) {};
\node[lbl, below=1.5mm of in] {$\mathbf{x}^{p}_{[n]}$\\$4\times d_p$};
\node[lay=ppllt, minimum height=34mm] (e1) at (1.6,0) {};
\node[lbl, below=1.5mm of e1] {part MLP\\$d_p{\to}256$};
\node[lay=pplmid!60, minimum height=28mm] (e2) at (2.9,0) {};
\node[lbl, below=1.5mm of e2] {scale 1\\$T$};
\node[lay=pplmid!80, minimum height=22mm] (e3) at (4.2,0) {};
\node[lbl, below=1.5mm of e3] {scale 2\\$T/2$};
\node[lay=pplmid, minimum height=16mm] (e4) at (5.5,0) {};
\node[lbl, below=1.5mm of e4] {scale 3\\$T/4$};
\flameicon{1.6,1.35}
\node[lay=ppl, minimum height=10mm, minimum width=6mm] (mu) at (6.75,0) {};
\node[lbl, below=1.5mm of mu] {$\boldsymbol{\mu},\log\boldsymbol{\sigma}^2$};
\foreach \c [count=\k] in {lat1,lat2,lat3,lat4,lat5,lat6}{
  \fill[\c, rounded corners=1pt] (7.3,1.28-0.33*\k) rectangle (7.8,1.03-0.33*\k);
}
\node[lbl, anchor=west] at (7.82,0.825) {\fontsize{5}{6}\selectfont torso};
\node[lbl, anchor=west] at (7.82,-0.825) {\fontsize{5}{6}\selectfont rleg};
\node[lbl] at (7.55,-1.35) {$\mathbf{z}^{p}_n$, 8 per part};
\coordinate (zin) at (7.3,0);
\coordinate (zout) at (7.8,0);
\fill[pplxlt] (9.0,0.8) -- (14.2,1.95) -- (14.2,-1.95) -- (9.0,-0.8) -- cycle;
\draw[pnledge, line width=0.6pt] (9.0,0.8) -- (14.2,1.95) -- (14.2,-1.95) -- (9.0,-0.8) -- cycle;
\node[lay=pplmid, minimum height=16mm] (d1) at (9.6,0) {};
\node[lbl, below=1.5mm of d1] {latent MLP\\$8{\to}256$};
\node[lay=pplmid!80, minimum height=22mm] (d2) at (10.9,0) {};
\node[lbl, below=1.5mm of d2] {scale 3\\$T/4$};
\node[lay=pplmid!60, minimum height=28mm] (d3) at (12.2,0) {};
\node[lbl, below=1.5mm of d3] {scale 2, 1\\$\uparrow4$};
\node[lay=ppllt, minimum height=34mm] (d4) at (13.5,0) {};
\node[lbl, below=1.5mm of d4] {part MLP\\$256{\to}d_p$};
\node[lay=ppllt, minimum height=40mm, minimum width=8mm] (out) at (15.1,0) {};
\node[lbl, below=1.5mm of out] {$\hat{\mathbf{x}}_{[n]}$\\$4\times378$};
\flameicon{13.5,1.35}
\foreach \a/\b in {in/e1,e1/e2,e2/e3,e3/e4,e4/mu,d1/d2,d2/d3,d3/d4,d4/out} \draw[arr] (\a) -- (\b);
\draw[arr] (mu) -- (zin);
\draw[arr] (zout) -- (d1);
\node[box=ppllt, minimum height=6mm, minimum width=13mm] (xr) at (0,2.95) {$\mathbf{x}^{\mathrm{root}}_{[n]}$};
\node[nbox, minimum height=6mm, minimum width=13mm] (zr) at (7.55,2.95) {$\mathbf{z}^{\mathrm{root}}_n$};
\draw[arr] (xr) -- node[lbl, above] {stack unchanged ($4\times5\to20$)} (zr);
\draw[arr] (zr) -- (15.1,2.95) node[lbl, above, pos=0.78] {unstack ($20\to4\times5$)} -- (out.north);
\fill[ppl] (11.6,2.95) circle (1.1pt);
\draw[arr] (11.6,2.95) -- node[lbl, right, pos=0.45] {condition} (11.6,1.42);
\node[lbl, fill=white, draw=pnledge, rounded corners=2pt, inner sep=2pt] at (7.55,1.7) {$\mathbf{z}_n=[\mathbf{z}^{\mathrm{root}}_n;\mathbf{z}^{p}_n]\in\mathbb{R}^{20+6\times8}$};
\end{tikzpicture}
\caption{\textbf{Part-aware causal autoencoder $(\mathcal{E}_\phi, \mathcal{D}_\phi)$.} Each body part's per-frame features ($d_p = 45, 12, 84, 84, 74, 74$ for torso, head, arms, and legs) are lifted to 256 channels and compressed across three causal temporal scales ($4\times$ downsampling to 7.5\,Hz) with inter-part graph message passing into an 8-D Gaussian latent $\mathbf{z}^{p}_n$. Explicit root features bypass compression into $\mathbf{z}^{\mathrm{root}}_n \in \mathbb{R}^{20}$ and condition the mirrored causal decoder.}
\label{fig:ae}
\end{figure*}

\Cref{fig:ae} illustrates the part-aware causal autoencoder $(\mathcal{E}_\phi, \mathcal{D}_\phi)$ and its intermediate tensor dimensions.
For each body part $p \in \Parts$, a two-layer MLP first lifts $\mathbf{x}^{p}_f$ to 64 channels, followed by a part-specific linear projection with a learned part embedding that maps features to 256 channels.
The encoder then processes the 6-part feature sequence across three temporal scales: each scale applies two causal dilated temporal convolutions per part (with a dilation growth factor of 3) interleaved with spatial message passing across the kinematic part graph, followed by causal stride-2 downsampling between scales for an overall $4\times$ temporal compression (from 30\,fps frames to 7.5\,Hz tokens).
A part-wise linear head predicts the mean and log-variance of an 8-dimensional Gaussian latent $\z^{p}_n \in \mathbb{R}^{8}$ per part.

The causal decoder mirrors this hierarchy via causal temporal upsampling, conditioned at intermediate layers on the explicit root trajectory (yaw rate, horizontal velocity, and height), and projects each part stream back to its native dimension $d_p$.
Strict temporal causality across both $\mathcal{E}_\phi$ and $\mathcal{D}_\phi$ ensures that tokens can be decoded online immediately upon emission without future lookahead.
Following MotionStreamer~\cite{xiao2025motionstreamer}, we optimize the autoencoder using full-body reconstruction, KL-divergence, and acceleration losses augmented with explicit per-part position and velocity supervision, and freeze $(\mathcal{E}_\phi, \mathcal{D}_\phi)$ prior to denoiser training.

\subsection{Denoiser and streaming}
\label{sec:supp_flow}

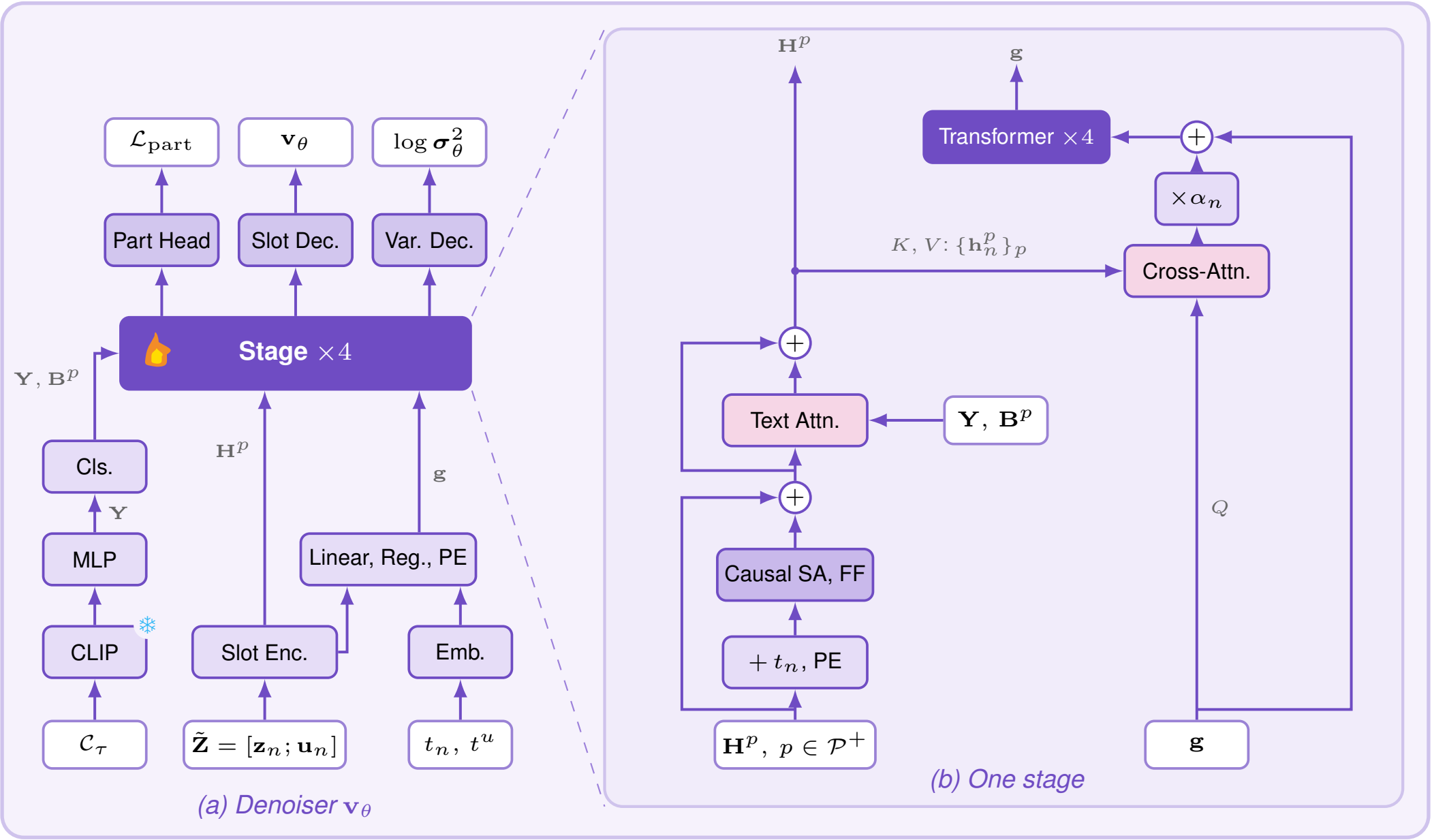
\begin{figure*}[t]
\centering
\definecolor{pnlfill}{HTML}{F6F2FC}
\definecolor{pnlband}{HTML}{DCD2F2}
\definecolor{pnledge}{HTML}{CFC3EC}
\definecolor{ppl}{HTML}{6F4CC3}
\definecolor{pplmid}{HTML}{9C80DA}
\definecolor{ppllt}{HTML}{E6DDF7}
\definecolor{pplxlt}{HTML}{F1ECFA}
\definecolor{pnk}{HTML}{F6D6E6}
\definecolor{flame}{HTML}{F28C28}
\definecolor{frost}{HTML}{29B6F6}
\begin{tikzpicture}[
  font=\sffamily\fontsize{6}{7}\selectfont, >=latex,
  blk/.style={draw=ppl, line width=0.7pt, rounded corners=2.5pt, align=center, inner sep=2pt, minimum height=5mm, fill=#1},
  blk/.default=white,
  nblk/.style={blk=ppl, text=white},
  io/.style={blk=white, draw=ppl!70, minimum height=4.6mm},
  arr/.style={->, line width=0.75pt, ppl},
  dim/.style={font=\sffamily\fontsize{5}{6}\selectfont, text=black!60},
  sum/.style={circle, draw=ppl, line width=0.7pt, fill=white, inner sep=0pt, minimum size=3mm},
  hdr/.style={font=\sffamily\fontsize{7}{8.5}\selectfont\itshape, text=ppl},
  frz/.style={text=frost, font=\fontsize{7}{7}\selectfont, inner sep=0.3pt, circle, fill=pnlfill},
]
\newcommand{\flameicon}[1]{\fill[flame] (#1) ++(0,-0.13) .. controls +(-0.13,0.02) and +(-0.02,-0.12) .. ++(-0.1,0.13)
  .. controls +(0.02,0.08) and +(-0.04,-0.08) .. ++(0.08,0.17) .. controls +(0.0,0.08) and +(0.0,0.06) .. ++(0.04,-0.06)
  .. controls +(0.1,-0.06) and +(0.08,0.05) .. ++(0.08,-0.12) .. controls +(0.0,-0.08) and +(0.12,0.0) .. cycle;
  \fill[yellow!80!orange] (#1) ++(0,-0.1) .. controls +(-0.06,0.01) and +(0,-0.06) .. ++(-0.05,0.07) .. controls +(0,0.05) and +(-0.02,-0.04) .. ++(0.05,0.08)
  .. controls +(0.03,-0.04) and +(0.03,0.03) .. ++(0.05,-0.08) .. controls +(0,-0.05) and +(0.06,0) .. cycle;}
\fill[pnlfill, rounded corners=6pt] (-0.3,-0.75) rectangle (13.55,7.35);
\draw[pnledge, line width=1pt, rounded corners=6pt] (-0.3,-0.75) rectangle (13.55,7.35);
\fill[pplxlt, rounded corners=5pt] (5.55,-0.45) rectangle (13.3,7.1);
\draw[pnledge, line width=0.8pt, rounded corners=5pt] (5.55,-0.45) rectangle (13.3,7.1);
\node[hdr] at (2.45,-0.45) {(a) Denoiser $\mathbf{v}_\theta$};
\node[hdr] at (9.45,-0.2) {(b) One stage};
\node[io, minimum width=10mm] (pr) at (0.6,0.15) {$\mathcal{C}_\tau$};
\node[io, minimum width=14mm] (zt) at (2.25,0.15) {$\tilde{\Z}=[\z_n;\mathbf{u}_n]$};
\node[io, minimum width=10mm] (tt) at (4.15,0.15) {$t_n,\,t^{u}$};
\node[blk=ppllt, minimum width=10mm] (clip) at (0.6,1.05) {CLIP};
\node[frz] at (clip.north east) {\ding{100}};
\node[blk=ppllt, minimum width=14mm] (senc) at (2.25,1.05) {Slot Enc.};
\node[blk=ppllt, minimum width=10mm] (temb) at (4.15,1.05) {Emb.};
\node[blk=ppllt, minimum width=10mm] (tmlp) at (0.6,1.95) {MLP};
\node[blk=ppllt, minimum width=17mm] (fuse) at (3.45,1.95) {Linear, Reg., PE};
\node[blk=ppllt, minimum width=10mm] (cls) at (0.6,2.85) {Cls.};
\draw[arr] (pr) -- (clip);
\draw[arr] (clip) -- (tmlp);
\draw[arr] (tmlp) -- node[dim, right] {$\mathbf{Y}$} (cls);
\draw[arr] (zt) -- (senc);
\draw[arr] (tt) -- (temb);
\draw[arr] (senc.east) -| ([xshift=-4mm]fuse.south);
\draw[arr] (temb.north) -- (temb.north |- fuse.south);
\node[nblk, minimum width=34mm, minimum height=7mm, font=\sffamily\fontsize{7}{8.5}\selectfont\bfseries] (stage) at (2.55,3.95) {Stage $\times4$};
\flameicon{1.2,3.95}
\draw[arr] (senc.north) -- node[dim, left, pos=0.75] {$\mathbf{H}^{p}$} (senc.north |- stage.south);
\draw[arr] ([xshift=3mm]fuse.north) -- node[dim, right, pos=0.4] {$\mathbf{g}$} ([xshift=3mm]fuse.north |- stage.south);
\draw[arr] (cls.north) |- node[dim, left, pos=0.35] {$\mathbf{Y},\mathbf{B}^{p}$} (stage.west);
\node[blk=pplmid!45, minimum width=11mm] (ph) at (1.25,5.05) {Part Head};
\node[blk=pplmid!45, minimum width=11mm] (vh) at (2.55,5.05) {Slot Dec.};
\node[blk=pplmid!45, minimum width=11mm] (lh) at (3.85,5.05) {Var. Dec.};
\foreach \h in {ph,vh,lh} \draw[arr] (\h.south |- stage.north) -- (\h);
\node[io, minimum width=11mm] (op) at (1.25,6.0) {$\mathcal{L}_{\mathrm{part}}$};
\node[io, minimum width=11mm] (ov) at (2.55,6.0) {$\mathbf{v}_\theta$};
\node[io, minimum width=11mm] (ol) at (3.85,6.0) {$\log\boldsymbol{\sigma}^{2}_\theta$};
\draw[arr] (ph) -- (op);
\draw[arr] (vh) -- (ov);
\draw[arr] (lh) -- (ol);
\draw[dashed, pplmid] (stage.north east) -- (5.55,7.1);
\draw[dashed, pplmid] (stage.south east) -- (5.55,-0.45);
\node[io, minimum width=14mm] (hin) at (7.4,0.15) {$\mathbf{H}^{p},\ p\in\Parts^{+}$};
\node[blk=ppllt, minimum width=14mm] (tpe) at (7.4,0.95) {$+\,t_n$, PE};
\node[blk=pplmid!55, minimum width=14mm] (sa) at (7.4,1.8) {Causal SA, FF};
\node[sum] (s1) at (7.4,2.55) {$+$};
\node[blk=pnk, minimum width=14mm] (ca) at (7.4,3.3) {Text Attn.};
\node[sum] (s2) at (7.4,4.05) {$+$};
\node[io, minimum width=10mm] (cond) at (9.35,3.3) {$\mathbf{Y},\,\mathbf{B}^{p}$};
\draw[arr] (hin) -- (tpe);
\draw[arr] (tpe) -- (sa);
\draw[arr] (sa) -- (s1);
\draw[arr] (s1) -- (ca);
\draw[arr] (ca) -- (s2);
\draw[arr] (cond) -- (ca);
\draw[arr] ([yshift=1mm]hin.north) -- ++(-1.1,0) |- (s1.west);
\draw[arr] ([yshift=1mm]s1.north) -- ++(-1.1,0) |- (s2.west);
\coordinate (kv) at (7.4,4.75);
\fill[ppl] (kv) circle (1.1pt);
\draw[arr] (s2) -- (7.4,6.75) node[dim, above] {$\mathbf{H}^{p}$};
\node[io, minimum width=10mm] (gin) at (11.3,0.15) {$\mathbf{g}$};
\node[blk=pnk, minimum width=14mm] (gca) at (11.3,4.75) {Cross-Attn.};
\node[blk=ppllt, minimum width=8mm] (gate) at (11.3,5.45) {$\times\alpha_n$};
\node[sum] (s3) at (11.3,6.05) {$+$};
\node[nblk, minimum width=18mm] (trf) at (9.55,6.05) {Transformer $\times4$};
\draw[arr] (gin) -- node[dim, right, pos=0.5] {$Q$} (gca);
\draw[arr] (kv) -- node[dim, above] {$K,V$: $\{\mathbf{h}^{p}_n\}_{p}$} (gca.west);
\draw[arr] (gca) -- (gate);
\draw[arr] (gate) -- (s3);
\draw[arr] ([yshift=1mm]gin.north) -- ++(1.5,0) |- (s3.east);
\draw[arr] (s3) -- (trf);
\draw[arr] (trf.north) -- ++(0,0.45) node[dim, above, inner sep=0.5pt] {$\mathbf{g}$};
\end{tikzpicture}
\caption{\textbf{Interval- and part-aware streaming denoiser $\mathbf{v}_\theta$.}
\textbf{(a)}~Active prompts $\mathcal{C}_\tau$ are encoded via frozen CLIP into embeddings $\mathbf{Y}$ and predicted part biases $\mathbf{B}^{p}$, while noisy tokens $\tilde{\Z}$ split into seven part streams $\mathbf{H}^{p}$ and a unified whole-body stream $\mathbf{g}$ across four denoising stages.
\textbf{(b)}~Within each stage, part streams undergo block-causal temporal self-attention and part-biased masked-sigmoid text attention (\cref{eq:multitrack}) before fusing into $\mathbf{g}$ via $\alpha_n$-gated cross-attention (\cref{eq:fusion}) and four whole-body Transformer layers.}
\label{fig:denoiser}
\end{figure*}

\paragraph{Action-plan latents.}
Each token incorporates an action-plan latent $\mathbf{u}_n \in \mathbb{R}^{16}$~\cite{nazarenus2026actionplan}---a compressed CLIP~\cite{radford2021clip} representation of the action active at token $n$, distilled from frame-level descriptions in BABEL~\cite{punnakkal2021babel}.
Because the action-plan flow time $t^{u}$ is decoupled from the per-token motion flow times $t_n$, the semantic continuation plan is denoised ahead of the motion latents and subsequently conditions motion synthesis.
Providing explicit semantic lookahead at the token level enables smooth anticipatory transitions across upcoming instruction boundaries.

\paragraph{Interval-aware non-competitive attention.}
Token queries $\mathbf{Q}$ attend to text keys $\mathbf{K}$ and values $\mathbf{V}$ projected from CLIP embeddings of the active instructions $l_k \in \mathcal{C}_\tau$, modulated by rotary positional encodings on token timestamps (RoPE~\cite{su2021roformer}) and rotary interval encodings on prompt spans (RoTE).
Standard softmax normalization forces concurrent instructions to compete for probability mass; to allow overlapping whole-body and part-level instructions to contribute simultaneously, we replace softmax with interval-masked, count-normalized sigmoid attention:
\begin{equation}
\begin{aligned}
w_{nk} &= \big[\mathrm{RoPE}(\mathbf{Q})\,\mathrm{RoTE}(\mathbf{K})^{\top}\big]_{nk} / \sqrt{d_{\mathrm{h}}},\\
A_{nk} &= \frac{M_{nk}\,\mathrm{sigmoid}(w_{nk})}{\sqrt{\max(1, m_n)}},
\end{aligned}
\label{eq:multitrack}
\end{equation}
yielding attention output $\mathbf{A}\mathbf{V}$, where $d_{\mathrm{h}}$ is the per-head dimension, $M_{nk} = \mathbf{1}[s_k \le n < e_k]$ restricts prompt $k$ strictly to its active interval, and $m_n = \sum_k M_{nk}$ counts concurrent prompts at token $n$ so that variance remains bounded regardless of track concurrency.

\paragraph{Part-aware dual-stream denoising.}
The denoiser maintains seven parallel part streams $\mathbf{H}^{p}$ for $p \in \Parts^{+} = \{\mathrm{root}\} \cup \Parts$ alongside a unified whole-body stream $\mathbf{g}_n$.
Within each denoising stage, the part streams undergo block-causal temporal self-attention followed by part-biased text cross-attention (\cref{eq:multitrack} with additive logit bias $B^{p}_{nk}$), after which a time- and context-gated cross-attention module fuses part updates back into the whole-body stream:
\begin{equation}
\mathbf{g}_n \leftarrow \mathbf{g}_n + \alpha_n\,\mathrm{Attn}\big(\mathbf{g}_n, \{\mathbf{h}^{p}_n\}_{p\in\Parts^{+}}\big),
\label{eq:fusion}
\end{equation}
where $\mathbf{h}^{p}_n$ denotes the feature of part $p$ at token $n$ and $\alpha_n \in (0, 1)$ is a scalar gate predicted from $\mathbf{g}_n$, mean-pooled part features, and the flow-time embedding.
To steer each part stream toward instructions targeting that body part without hard-masking potential whole-body couplings, we define the zero-mean part bias as $B^{p}_{nk} = \lambda_{\mathrm{bias}}\big(\Pi_{kp} - \frac{1}{|\Parts|}\sum_{p'\in\Parts}\Pi_{kp'}\big)$ for $p \in \Parts$ and $B^{\mathrm{root}}_{nk} = 0$, where $\Pi_{kp} \in (0, 1)$ is the predicted probability that prompt $k$ involves part $p$.
Four whole-body Transformer blocks conclude each stage before final velocity projection.

\paragraph{Network architecture.}
\Cref{fig:denoiser} details the complete denoiser $\mathbf{v}_\theta$.
At the input, a slot encoder decomposes each noisy token $[\z_n; \mathbf{u}_n]$ into eight semantic slots (root, six body parts, and action plan), projects each slot to 128 channels via a dedicated linear layer, adds learned slot embeddings, and exchanges intra-token information through a 4-head self-attention layer.
The seven motion slots initialize the part streams $\mathbf{H}^{p}$ ($p \in \Parts^{+}$); in parallel, all eight slots are flattened and projected into a 1024-channel whole-body stream $\mathbf{g}$, enriched with embeddings of $(t_n, t^{u})$, two prepended register tokens, and sinusoidal positional encodings.
For language conditioning, each active prompt is encoded by a frozen CLIP ViT-B/32 text encoder into a 512-D embedding and mapped to 1024 channels by an MLP to form $\mathbf{Y} \in \mathbb{R}^{K \times 1024}$ ($K = |\mathcal{C}_\tau|$), while a lightweight linear classifier on detached embeddings predicts the part-involvement matrix $\boldsymbol{\Pi}$.

The backbone stacks four identical stages (\cref{fig:denoiser}(b)), each executing four operations in sequence:
(i)~a weight-shared 4-head temporal Transformer layer across all part streams injects $t_n$ and positional encodings before applying block-causal self-attention and a feed-forward network (FFN), allowing tokens generated jointly between consecutive instruction arrivals to attend bidirectionally within the block and causally to all preceding history;
(ii)~each part stream attends to $\mathbf{Y}$ via \cref{eq:multitrack} with part bias $\mathbf{B}^{p}$ using per-stage 128-D key/value projections, with both temporal and cross-attention updates scaled by learned residual gates initialized to $0.05$;
(iii)~each whole-body token $\mathbf{g}_n$ queries its seven synchronous part features $\{\mathbf{h}^{p}_n\}_{p\in\Parts^{+}}$ via gated cross-attention (\cref{eq:fusion}); and
(iv)~four whole-body Transformer layers (16 heads, FFN width 4096) refine $\mathbf{g}$ through block-causal self-attention, unbiased masked-sigmoid text cross-attention, and FFNs.
Across all text-attention modules, RoPE rotates token queries by their timestamp while RoTE rotates prompt keys by their interval midpoint and half-width.

At the output, a mirrored slot decoder expands each refined whole-body token back into eight slots, mixes them via self-attention, and projects each slot to its native latent dimension to predict $\mathbf{v}_\theta$.
During training only, an auxiliary zero-initialized slot decoder predicts per-dimension log-variances trained via Gaussian negative log-likelihood on detached velocity errors (weight $0.1$), while a dedicated part head maps final part-stream features to part-latent velocities for $\mathcal{L}_{\mathrm{part}}$.
Supervision labels for $\mathcal{L}_{\mathrm{cls}}$ are extracted offline from text prompts using an LLM.

\paragraph{Rectified-flow sampling and streaming inference.}
Assigning an independent flow time $t_n$ to each motion token in \cref{eq:rf} enables clean history tokens ($t_n = 0$, masked out of $\mathcal{L}_{\mathrm{flow}}$) to condition noisy continuation tokens seamlessly.
The action-plan stream shares a single scalar flow time $t^{u}$: at inference, $\mathbf{u}_n$ is denoised alongside the first continuation token and held fixed thereafter to guide subsequent motion tokens.
Continuation tokens are initialized from $\mathcal{N}(\mathbf{0}, \mathbf{I})$ and integrated toward $t = 0$ via Euler steps of $\mathbf{v}_\theta$ while attending across the full window $\mathcal{W}_\tau$.
Prompt intervals are converted from seconds to token indices and shifted as the sliding window advances; open-ended prompts without an explicit end timestamp default to a $5\,\mathrm{s}$ span.
Once a token reaches $t_n = 0$, it is causally decoded into four 30\,fps robot frames, streamed to the controller buffer, and appended to clean history.
During training, windows are anchored with equal probability either at uniformly sampled token indices or directly at instruction onsets.
To mitigate exposure bias between ground-truth history in training and model-generated history at deployment, we employ self-conditioned training~\cite{xiao2025motionstreamer}, running a stop-gradient forward pass to populate history slots with predicted clean tokens, and independently drop text and history conditioning ($p=0.1$) to enable classifier-free guidance~\cite{ho2022cfg}.

\paragraph{Training objectives and hyperparameters.}
Pretraining optimizes $\mathcal{L}_{\mathrm{gen}}$ (\cref{eq:gen}): $\mathcal{L}_{\mathrm{part}}$ supervises per-part velocity predictions from the part streams ($\lambda_{\mathrm{part}} = 0.2$); $\mathcal{L}_{\mathrm{cls}}$ applies binary cross-entropy to $\boldsymbol{\Pi}$ against offline part labels ($\lambda_{\mathrm{cls}} = 0.02$), with $\boldsymbol{\Pi}$ detached when forming $\mathbf{B}^{p}$ ($\lambda_{\mathrm{bias}} = 0.25$); and $\mathcal{L}_{\mathrm{root}}$ applies a smooth-$\ell_1$ penalty on frame-to-frame planar and yaw root velocities ($\lambda_{\mathrm{root}} = 1$).
Pretraining with $\mathcal{L}_{\mathrm{gen}}$ alone leaves subtle velocity stalls at 4-frame token boundaries, inflating horizontal root jerk to $28\times$ that of ground-truth capture.
We therefore fine-tune for 60 epochs under $\mathcal{L}_{\mathrm{total}}$ (\cref{eq:total}) by introducing the root-smoothness objective $\mathcal{L}_{\mathrm{rs}}$.
Because $\z^{\mathrm{root}}_n$ stores root kinematics explicitly without autoencoder compression, the clean root trajectory $\hat{\mathbf{x}}^{\mathrm{root}}$ is recovered analytically from the one-step clean estimate $\hat{\Z} = \tilde{\Z} - \mathbf{t} \odot \mathbf{v}_\theta(\tilde{\Z}, \mathbf{t}, \mathcal{C}_\tau)$:
\begin{equation}
\begin{aligned}
\mathcal{L}_{\mathrm{rs}} &= \sum_{f,\ell}(1 - t_{n(f)})^2\Big(
\frac{\|\Delta\hat{x}^{\mathrm{root}}_{f,\ell} - \Delta x^{\mathrm{root}}_{f,\ell}\|_1}{\sigma^{v}_{\ell}} \\
&\qquad\quad + \frac{\|\Delta^{2}\hat{x}^{\mathrm{root}}_{f,\ell} - \Delta^{2}x^{\mathrm{root}}_{f,\ell}\|_1}{\sigma^{a}_{\ell}}\Big),
\end{aligned}
\label{eq:root_smooth}
\end{equation}
where $\Delta$ and $\Delta^{2}$ denote first- and second-order temporal finite differences across consecutive frames (spanning token seams), $\ell$ indexes planar coordinates, pelvis height, and unwrapped heading angle, and $n(f)$ maps frame $f$ to its parent token.
Component scales $(\sigma^{v}_\ell, \sigma^{a}_\ell)$ are calibrated to the empirical mean absolute velocity and acceleration across 600 training clips so all root DoFs contribute equally, and $\lambda_{\mathrm{rs}} = 0.0064$ balances $\mathcal{L}_{\mathrm{rs}}$ to roughly $25\%$ of the remaining loss magnitude at the start of fine-tuning.
\Cref{tab:supp_gen_recipe} summarizes all generator hyperparameters.

\begin{table}[h]
\centering
\small
\resizebox{\linewidth}{!}{%
\begin{tabular}{@{}ll@{}}
\toprule
Setting & Value \\
\midrule
Stream widths & part $7\times128$, whole body $1024$ \\
Stages & 4, each with 4 whole-body layers (16 layers) \\
Heads, feed-forward width & 16, 4096 (part streams: 4 heads) \\
Text encoder & CLIP ViT-B/32 (frozen), 512-D \\
Window & 156 tokens (20.8\,s); training crops of 78 tokens \\
Loss weights & $\lambda_{\mathrm{part}}=0.2$, $\lambda_{\mathrm{cls}}=0.02$, $\lambda_{\mathrm{bias}}=0.25$, $\lambda_{\mathrm{rs}}=0.0064$ \\
Optimization & lr $10^{-4}$, weight decay 0.01, gradient clip 1.0 \\
EMA decay & 0.9999 \\
Condition dropout & 0.1 \\
Epochs & 300 pretraining, 60 fine-tuning with $\mathcal{L}_{\mathrm{total}}$ \\
Sampling & 10 Euler steps, guidance weight 5.5 \\
Hardware & 2 GPUs, FP32 \\
\bottomrule
\end{tabular}%
}
\caption{\textbf{Architecture and training hyperparameters of the streaming multi-track generator.}}
\label{tab:supp_gen_recipe}
\end{table}

\subsection{Controller}
\label{sec:supp_ctrl}

\Cref{tab:supp_policy,tab:supp_ctrl_recipe,tab:supp_recovery,tab:dr,tab:supp_data} detail the policy network, world-model training recipe, hidden-reference recovery parameters, domain-randomization distributions, and motion-library composition.

\paragraph{Policy and differentiable world model.}
At each 50\,Hz control step $i$, the actor $\pi_\psi$ observes ten future reference frames strided by five control steps ($0.92\,\mathrm{s}$ lookahead) alongside a ten-step history of noisy proprioception:
\begin{equation}
\begin{aligned}
\bar{\mathbf{S}}_i &= \big(\bar{\mathbf{s}}_{i+1}, \bar{\mathbf{s}}_{i+6}, \dots, \bar{\mathbf{s}}_{i+46}\big),\\
\mathbf{O}_i &= \big(\mathbf{o}_{i-9}, \dots, \mathbf{o}_{i}\big),
\end{aligned}
\label{eq:policy_input}
\end{equation}
where each reference frame $\bar{\mathbf{s}}_i$ (denoted $\mathbf{s}^{\mathrm{ref}}$ in \cref{eq:mode}) specifies target root pose and velocities together with all 29 joint positions and velocities.
Incoming 30\,fps generator streams are upsampled online to $50\,\mathrm{Hz}$ using spherical linear interpolation (slerp) for rotations and forward kinematics for link states, with root poses canonicalized in the current reference heading frame and root velocities expressed in each future frame's local root frame.
An MLP encoder compresses $\bar{\mathbf{S}}_i$ into a 32-D $\tanh$-bounded latent, which an MLP decoder combines with $\mathbf{O}_i$ to output residual PD joint position targets $\mathbf{q}^{\mathrm{def}} + \boldsymbol{\beta} \odot \mathbf{a}_i$ around the nominal standing pose $\mathbf{q}^{\mathrm{def}}$ using the per-joint action scales $\boldsymbol{\beta}$ of BeyondMimic~\cite{liao2025beyondmimic}.

The deterministic world model $\mathcal{F}_\omega$ (\cref{eq:wm_step}) is trained on replay-buffer segments of horizon $L_{\mathrm{fit}} = 8$ by rolling out autoregressively from logged simulator states under logged actions:
\begin{equation}
\mathcal{L}_{\mathrm{WM}}(\omega) = \mathbb{E}\Big[\sum_{j=1}^{L_{\mathrm{fit}}}\big\|\hat{\mathbf{s}}_j - \mathbf{s}_j\big\|_2^2\Big].
\label{eq:wm_fit}
\end{equation}
Because rewards, proprioceptive observations, and soft termination probabilities on imagined states are evaluated analytically through differentiable Unitree G1 forward kinematics, only the dynamics transition $\mathcal{F}_\omega$ needs to be learned.
The tracking reward $\mathcal{R}$ adopts the exponential body- and root-tracking kernels of BeyondMimic~\cite{liao2025beyondmimic} (omitting its self-collision term), paired with smoothness and joint-limit regularizers $r_{\mathrm{reg}}$.
The value critic $V_\nu$ fits generalized advantage estimation (GAE) targets over $L=32$-step imagined rollouts; both $\mathcal{F}_\omega$ and $V_\nu$ receive privileged simulation parameters $\boldsymbol{\xi}$, whereas $\pi_\psi$ relies strictly on deployable proprioception.
Because a deterministic dynamics model cannot predict stochastic external push impulses, transitions coinciding with active push perturbations are masked out of $\mathcal{L}_{\mathrm{WM}}$ while still serving as valid post-impact initial states for imagined rollouts.

\begin{table}[h]
\centering
\small
\resizebox{\linewidth}{!}{%
\begin{tabular}{@{}ll@{}}
\toprule
Component & Setting \\
\midrule
Control rate & 50\,Hz \\
Reference window $\bar{\mathbf{S}}_i$ & 10 frames, every 5 steps (0.92\,s), $10\times73$ \\
\quad per frame & root displacement, 6D orientation, linear and angular velocity; \\
 & 29 joint angles and velocities \\
Observation history $\mathbf{O}_i$ & 10 steps, $10\times99$ \\
\quad per step & joint positions and velocities, base angular velocity, \\
 & projected gravity, previous action, root orientation to reference \\
Latent & 32-D, $\tanh$-bounded \\
Encoder / decoder & MLPs, hidden widths $(3072,1536,768,384)$ \\
Parameters & 17.8\,M \\
Action & PD setpoints $\mathbf{q}^{\mathrm{def}}+\boldsymbol{\beta}\odot\mathbf{a}_i$, low gains \\
\bottomrule
\end{tabular}%
}
\caption{\textbf{Observation space, network architecture, and actuation interface of the unified whole-body policy $\pi_\psi$.}}
\label{tab:supp_policy}
\end{table}

\begin{table}[h]
\centering
\small
\resizebox{\linewidth}{!}{%
\begin{tabular}{@{}ll@{}}
\toprule
Setting & Value \\
\midrule
Simulator & MuJoCo Warp, 4,096 environments \\
Exploration & action noise $\mathcal{N}(\mathbf{0},0.1^2\mathbf{I})$ \\
Replay buffer & 1,000 steps per environment \\
World-model window $L_{\mathrm{fit}}$ & 8 transitions \\
Imagination horizon $L$ & 32 steps (0.64\,s) \\
Discount $\gamma$ & 0.99 \\
Termination & root height error $>0.25$\,m or tilt error $>0.8$ \\
Optimizer & Adam, learning rate $2\times10^{-4}$ \\
Iterations & 30k \\
\bottomrule
\end{tabular}%
}
\caption{\textbf{World-model simulation and optimization hyperparameters of the whole-body controller.}}
\label{tab:supp_ctrl_recipe}
\end{table}

\paragraph{Hidden-reference fall recovery.}
During recovery ($\chi = \mathrm{rec}$) and blending ($\chi = \mathrm{blend}$), $\mathcal{R}_{\mathrm{up}}$ in \cref{eq:mode} modifies $\mathcal{R}$ to be heading-invariant and tracks pelvis height rather than horizontal root translation (holding $\mathbf{s}^{\mathrm{up}}$ at the final standing frame throughout $\mathrm{blend}$).
Across all three modes, the composite step reward is $r = r_{\chi} + r_{\mathrm{reg}} + \mathbf{1}[\chi \neq \mathrm{track}]\,r_{\mathrm{pow}}$, where the electrical-power regularizer
\begin{equation}
\begin{aligned}
r_{\mathrm{pow}} &= -\lambda_{P}\,P - \lambda_{E}\big(\max(0, P - P_0) / P_0\big)^{2},\\
P &= \big\|\boldsymbol{\Gamma}_i \odot \dot{\mathbf{q}}^{\mathrm{jnt}}_i\big\|_1,
\end{aligned}
\label{eq:power}
\end{equation}
penalizes excessive mechanical power $P$ (computed from joint torques $\boldsymbol{\Gamma}_i$ and velocities $\dot{\mathbf{q}}^{\mathrm{jnt}}_i$) above budget $P_0 = 1\,\mathrm{kW}$.
Crucially, $r_{\mathrm{pow}}$ is active only in $\mathrm{rec}$ and $\mathrm{blend}$---preventing violent, high-torque thrashing when getting up off the floor while leaving full peak actuation unrestricted for explosive jumps and kicks during normal tracking.
Recovery episodes suppress early tracking-divergence termination, add randomized reset perturbations with a slight vertical clearance lift to prevent initial ground penetration, and supply privileged mode/progress features exclusively to the critic $V_\nu$ so it can accurately evaluate multi-second stand-up maneuvers beyond the $0.64\,\mathrm{s}$ imagination horizon.

\begin{table}[h]
\centering
\small
\resizebox{\linewidth}{!}{%
\begin{tabular}{@{}ll@{}}
\toprule
Setting & Value \\
\midrule
Fall-state probability $p_{\mathrm{rec}}$ & 0.5, reduced to 0.2 later in training \\
Blend duration $D_{\mathrm{blend}}$ & 1.5\,s (75 steps) \\
Get-up reward weight $\lambda_{\mathrm{up}}$ & 2.5 \\
Power budget $P_0$, weights $\lambda_P$, $\lambda_E$ & 1\,kW, 0.002, 2 \\
Failure patience in $\mathrm{rec}$ and $\mathrm{blend}$ & 100 steps (2\,s) \\
Imagination starts in $\mathrm{track}$ / $\mathrm{rec}$ / $\mathrm{blend}$ & 0.5 / 0.35 / 0.15 \\
Extra critic inputs & state relative to the get-up frame, 10 future get-up frames, \\
 & mode $\chi$, $\kappa$, time spent failing, remaining get-up frames \\
\bottomrule
\end{tabular}%
}
\caption{\textbf{Hyperparameters and privileged critic inputs for hidden-reference fall recovery and the fall-state curriculum.}}
\label{tab:supp_recovery}
\end{table}

\paragraph{Domain randomization.}
To enable reliable zero-shot sim-to-real transfer, we randomize friction, joint zero-offsets, torso center-of-mass, and link masses ($\boldsymbol{\xi}$), apply periodic impulsive velocity perturbations, and inject sensor and reset noise across the uniform ranges in \cref{tab:dr}.
Following SONIC~\cite{luo2026sonic}, we additionally freeze frames in $10\%$ of training clips (for up to $5\,\mathrm{s}$) so the policy maintains quiet, drift-free balance whenever live reference streaming pauses.

\begin{table}[h]
\centering
\small
\setlength{\tabcolsep}{4pt}
\begin{tabular}{@{}ll@{}}
\toprule
Parameter & Range \\
\midrule
\multicolumn{2}{@{}l}{\emph{Simulation context $\boldsymbol{\xi}$}} \\
Friction coefficient & $[0.3,\,1.6]$ \\
Joint calibration offset & $\pm0.01$\,rad \\
Torso CoM offset ($x,y,z$) & $\pm0.025,\ \pm0.05,\ \pm0.05$\,m \\
Torso and wrist mass scale & $[0.8,\,1.5]$ \\
\midrule
\multicolumn{2}{@{}l}{\emph{Pushes}} \\
Interval & $[1,\,3]$\,s \\
Linear velocity ($x,y,z$) & $\pm0.5,\ \pm0.5,\ \pm0.2$\,m/s \\
Angular velocity (roll, pitch, yaw) & $\pm0.52,\ \pm0.52,\ \pm0.78$\,rad/s \\
\midrule
\multicolumn{2}{@{}l}{\emph{Observation noise}} \\
Joint position & $\pm0.01$\,rad \\
Joint velocity & $\pm0.5$\,rad/s \\
Base angular velocity & $\pm0.2$\,rad/s \\
Projected gravity, root orientation & $\pm0.05$ \\
\midrule
\multicolumn{2}{@{}l}{\emph{Reset noise}} \\
Root position ($x,y,z$) & $\pm0.05,\ \pm0.05,\ \pm0.01$\,m \\
Root orientation (roll, pitch, yaw) & $\pm0.1,\ \pm0.1,\ \pm0.2$\,rad \\
Root velocity ($x,y,z$) & $\pm0.5,\ \pm0.5,\ \pm0.2$\,m/s \\
\midrule
\multicolumn{2}{@{}l}{\emph{Reference}} \\
Frozen-frame clips & 10\,\%, held up to 5\,s \\
\bottomrule
\end{tabular}
\caption{\textbf{Domain-randomization and perturbation ranges for zero-shot sim-to-real transfer.} All parameters are sampled uniformly per episode or push event; $\pm x$ denotes $[-x, x]$.}
\label{tab:dr}
\end{table}

\paragraph{Generator-augmented motion library.}
The generator and controller training corpora are defined as
\begin{equation}
\begin{aligned}
\mathcal{M}_{\mathrm{generator}} &= \mathcal{M}_{\mathrm{HumanML3D}},\\
\mathcal{M}_{\mathrm{data}} &{}= \mathcal{M}_{\mathrm{HumanML3D}} \cup \mathcal{M}_{\mathrm{LAFAN1}},\\
\mathcal{M}_{\mathrm{tracker}} &= \mathcal{M}_{\mathrm{data}} \cup \mathcal{M}_{\mathrm{gen}},\\
\mathcal{M}_{\mathrm{gen}} &= \big\{G(\mathcal{T})\;\big|\;\mathcal{T} \in \mathbb{T}_{\mathrm{timeline}} \cup \mathbb{T}_{\mathrm{script}}\big\},
\end{aligned}
\label{eq:library}
\end{equation}
where $\mathcal{M}_{\mathrm{HumanML3D}}$ (23,182 training clips) and $\mathcal{M}_{\mathrm{LAFAN1}}$ are retargeted to the 29-DoF Unitree G1 via UMR~\cite{cao2026umr}, projected onto flat ground, and low-pass filtered at $6\,\mathrm{Hz}$; because UMR preserves frame-by-frame temporal alignment, all text captions, temporal intervals, part labels, and action-plan targets transfer directly.
To expose the tracker to realistic multi-track compositions and online transitions, we freeze the trained generator $G$ and synthesize $\mathcal{M}_{\mathrm{gen}}$ at 30\,fps under exact deployment streaming settings from two complementary prompt sources:
\begin{itemize}
    \item \emph{Timeline streams ($\mathbb{T}_{\mathrm{timeline}}$):} Replay multi-track prompt schedules from the TimelineMotion~\cite{zhang2026timelinecontrol} training split, stratified uniformly across four behavioral categories (high-dynamic, locomotion-only, stance-changing, and general) with each instruction revealed online at its scheduled onset.
    \item \emph{Command streams ($\mathbb{T}_{\mathrm{script}}$):} Execute randomized $40\,\mathrm{s}$ interactive scripts composed of sequential whole-body commands ($3\text{--}8\,\mathrm{s}$ each, including $15\%$ standing-idle and $2\%$ half-squat-idle intervals), overlaid in $30\%$ of slots with a $3\,\mathrm{s}$ head, torso, or arm instruction arriving mid-execution on a simulated $50\,\mathrm{Hz}$ deployment clock with a $1.3\,\mathrm{s}$ lookahead buffer.
\end{itemize}
All HumanML3D/BABEL validation and test prompts, evaluation subsets (T1, T2), and real/simulated showcase scripts are strictly excluded from $\mathcal{M}_{\mathrm{gen}}$.
We deduplicate streams and discard the ${\sim}2\%$ of generated clips containing unphysical kinematic discontinuities (inter-frame joint steps exceeding $1.5\,\mathrm{rad}$ or root jumps exceeding $0.5\,\mathrm{m}$, such as shoulder limit flips).
For hidden-reference recovery, we extract 89 get-up segments ($1.8\text{--}12.9\,\mathrm{s}$ each, totaling $8\,\mathrm{min}$) from LAFAN1 fall-and-recovery captures, spanning from the first frame where the pelvis drops below $0.35\,\mathrm{m}$ until $0.5\,\mathrm{s}$ after upright standing is restored.

\begin{table}[h]
\centering
\small
\resizebox{\linewidth}{!}{%
\begin{tabular}{@{}lllr@{}}
\toprule
Source & Content & Used by & Size \\
\midrule
HumanML3D~\cite{guo2022humanml3d} & text-annotated clips & gen., ctrl. & 23,182 clips \\
TimelineMotion~\cite{zhang2026timelinecontrol} & timeline texts and intervals & $\mathcal{M}_{\mathrm{gen}}$ scripts & 1,870 timelines \\
LAFAN1~\cite{harvey2020lafan1} & long, dynamic motion & ctrl. & 2.5\,h (40 clips) \\
$\mathcal{M}_{\mathrm{gen}}$: timeline streams & replayed training timelines & ctrl. & 8.1\,h (2,039 streams) \\
$\mathcal{M}_{\mathrm{gen}}$: command streams & random command scripts & ctrl. & 5.2\,h (472 streams) \\
Get-up segments & falls and get-ups (LAFAN1) & ctrl.\ (recovery) & 8\,min (89 segments) \\
\midrule
$\mathcal{M}_{\mathrm{tracker}}$ & controller library & ctrl. & ${\sim}170$\,h \\
\bottomrule
\end{tabular}%
}
\caption{\textbf{Composition of the generator and controller training corpora (\cref{eq:library}).} HumanML3D contributes its retargeted training split ($\mathcal{M}_{\mathrm{HumanML3D}}$) to both stages; TimelineMotion supplies multi-track prompt schedules rather than motion clips; all validation, test, and showcase prompts and sequences are strictly excluded.}
\label{tab:supp_data}
\end{table}

\subsection{Training and deployment}
\label{sec:supp_algorithm}

\Cref{alg:method} summarizes the complete training and asynchronous streaming deployment pipeline.
The causal autoencoder $(\mathcal{E}_\phi, \mathcal{D}_\phi)$ and rectified-flow denoiser $\mathbf{v}_\theta$ are trained first and frozen to populate $\mathcal{M}_{\mathrm{gen}}$; the unified controller $\pi_\psi$ is then optimized on $\mathcal{M}_{\mathrm{tracker}}$ via world-model imagination while annealing $p_{\mathrm{rec}}: 0.5 \to 0.2$.
During live deployment, the generator streams decoded G1 frames asynchronously while maintaining a $1.3\,\mathrm{s}$ lookahead buffer ahead of the controller's $50\,\mathrm{Hz}$ playhead $\rho$---comfortably covering the policy's $0.92\,\mathrm{s}$ reference window $\bar{\mathbf{S}}_i$.
Whenever a new user instruction arrives, $\mathcal{C}_\tau$ updates immediately and regenerates all tokens beyond the edit horizon $\tau = \rho + 1.1\,\mathrm{s}$, preserving seamless physical continuity across the committed prefix while the controller tracks uninterrupted at $50\,\mathrm{Hz}$.

\begin{algorithm}[t]
\caption{Training and deployment of \shortname.}
\label{alg:method}
\small
\begin{algorithmic}[1]
\Statex \textbf{Stage 1 \& 2: Offline training}
\State Train $(\mathcal{E}_\phi,\mathcal{D}_\phi)$; optimize $\theta$ on $\mathcal{L}_{\mathrm{gen}}$, then fine-tune on $\mathcal{L}_{\mathrm{total}}$
\State $\mathcal{M}_{\mathrm{gen}} \gets \{G(\mathcal{T})\mid\mathcal{T}\in\mathbb{T}_{\mathrm{timeline}}\cup\mathbb{T}_{\mathrm{script}}\}$
\State $\mathcal{M}_{\mathrm{tracker}} \gets \mathcal{M}_{\mathrm{LAFAN1}}\cup\mathcal{M}_{\mathrm{HumanML3D}}\cup\mathcal{M}_{\mathrm{gen}}$ \Comment{\cref{eq:library}}
\For{each training iteration}
  \State Anneal $p_{\mathrm{rec}}: 0.5\to0.2$ \Comment{fall-state curriculum}
  \State Reset env: $\bar{\mathbf{s}}\sim\mathcal{M}_{\mathrm{tracker}}$; $\chi\gets\mathrm{rec}$ w.p.\ $p_{\mathrm{rec}}$, else $\mathrm{track}$
  \State Collect $\mathcal{B}\gets\mathcal{B}\cup\{(\mathbf{s}_i,\mathbf{a}_i,\mathbf{s}_{i+1},\boldsymbol{\xi})\}$ with $\pi_\psi$
  \State Update world model $\omega\gets\arg\min\mathcal{L}_{\mathrm{WM}}$ on $\mathcal{B}$ \Comment{\cref{eq:wm_fit}}
  \State Update $\psi$ via $\nabla_\psi\hat{J}(\psi)$ through $\mathcal{F}_\omega$; fit critic $V_\nu$ \Comment{\cref{eq:wm}}
\EndFor
\Statex \textbf{Asynchronous streaming deployment}
\State Initialize $\tau\gets0$, $\mathcal{C}_\tau\gets\{l_{\mathrm{idle}}\}$
\Loop \Comment{concurrently execute $\pi_\psi$ at $50\,\mathrm{Hz}$ (playhead $\rho$)}
  \If{new instruction $(l_k,e_k)$ arrives}
    \State $\tau\gets\rho+1.1\,\mathrm{s}$, $s_k\gets\tau$, update $\mathcal{C}_\tau$ \Comment{\cref{eq:cond_set}}
    \State Regenerate $\Z_{\ge\tau}$ via $\mathbf{v}_\theta(\cdot,\mathbf{t},\mathcal{C}_\tau)$ conditioned on $\Z_{<\tau}$
  \ElsIf{buffered reference ahead of $\rho < 1.3\,\mathrm{s}$}
    \State Advance sliding window $\mathcal{W}_\tau$ and denoise next token
  \EndIf
  \State Decode $\mathcal{D}_\phi(\z_n)$, upsample, and append to $50\,\mathrm{Hz}$ buffer
\EndLoop
\end{algorithmic}
\end{algorithm}

\section{Details of the Experiments}
\label{sec:supp_exp}

\subsection{Physical executability}
\label{sec:supp_exec}

\noindent\textbf{Evaluation protocol.}
Each evaluated generator synthesizes motions conditioned solely on held-out test captions, while ground-truth rows execute the corresponding UMR-retargeted motion-capture sequences.
Benchmark T1 comprises 173 randomly sampled test items from HumanML3D-G1, and T2 comprises 331 validation chunks (each up to $4\,\mathrm{s}$) from BABEL-G1, together spanning approximately $20\,\mathrm{min}$ of continuous motion.
Both subsets are sampled once, fixed across all methods, and preserve their original dataset indices.
Every rollout initializes at the first reference frame, runs for the exact reference duration in CPU MuJoCo under nominal dynamics without external pushes, and uses each baseline's native validation scene configuration.
Executed robot states are logged at $50\,\mathrm{Hz}$ and resampled to $30\,\mathrm{fps}$ for uniform scoring.
Before computing tracking errors, references are ground-aligned as in \cref{tab:gen} and executed trajectories are aligned to the initial reference frame via a rigid horizontal translation and yaw rotation.
For closed-loop ADAPT generation scoring (\cref{tab:gen}), rollouts are considered fallen if pelvis height drops below $0.35\,\mathrm{m}$ (occurring in $21.4\%$ of rollouts, which are scored up to the fall), whereas end-to-end execution success in \cref{tab:exec} applies the standard $0.5\,\mathrm{m}$ mean global body-position threshold~\cite{luo2023phc}.

\noindent\textbf{Controller configurations.}
Our unified controller executes both native Unitree G1 references and GMR-retargeted outputs from human-space generators.
Online retargeting via GMR~\cite{araujo2025gmr} solves warm-started frame-by-frame inverse kinematics from SMPL to the Unitree G1 without future lookahead or temporal filtering.
SONIC~\cite{luo2026sonic} is evaluated using its official default checkpoint in SMPL tracking mode, consuming 24 root-relative SMPL joints over a 10-frame lookahead at $50\,\mathrm{Hz}$ under a neutral SMPL-X body shape that matches its released reference format identically.
TextOp is paired with its official released tracker ported directly to CPU MuJoCo, while ADAPT maps text directly to joint targets in closed loop without an external tracker.

\begin{table}[t]
  \centering
  \footnotesize
  \setlength{\tabcolsep}{4pt}
  \begin{tabular}{@{}l >{\raggedright\arraybackslash}p{0.42\columnwidth} >{\raggedright\arraybackslash}p{0.42\columnwidth}@{}}
    \toprule
    Start & Segment content & On-screen title \\
    \midrule
    0:00 & Narrated walkthrough of \cref{fig:teaser,fig:overview} & -- \\
    2:31 & Physical G1: online timeline from \cref{fig:teaser}(a) & ``Online streaming multi-track control'' \\
    2:52 & Simulation: 20\,s martial-arts timeline & ``Performance in simulation'' \\
    3:12 & Simulation: 20\,s dance timeline & -- \\
    3:32 & Simulation: daily-errands timeline under 1000\,N pushes & ``Recovery from pushes'' \\
    3:52 & Simulation: workout timeline under 1000\,N pushes & -- \\
    4:12 & Physical G1: autonomous get-up from prone to T-pose & ``T-pose tracking'' \\
    4:19 & Physical G1: kicked to the floor during active tracking & ``Recovery from falls'' \\
    \bottomrule
  \end{tabular}
  \caption{\textbf{Chapter index of the supplementary video.} On-screen section titles appear for approximately 4\,s at segment onset.}
  \label{tab:supp_video_chapters}
\end{table}

\begin{table*}[t]
  \centering
  \footnotesize
  \setlength{\tabcolsep}{4pt}
  \begin{tabular}{@{}l >{\raggedright\arraybackslash}p{0.25\textwidth} >{\raggedright\arraybackslash}p{0.31\textwidth} >{\raggedright\arraybackslash}p{0.31\textwidth}@{}}
    \toprule
    Time (s) & Whole body & Left arm & Right arm \\
    \midrule
    \multicolumn{4}{@{}l}{\textit{Martial arts}} \\
    0.4--3.7 & stands in a fighting stance & raises their left fist in front of their face~\mbox{[0.9--3.5]} & punches forward with their right hand~\mbox{[0.8--3.5]} \\
    3.7--6.5 & kicks forward with their left leg & \multicolumn{2}{>{\raggedright\arraybackslash}p{0.63\textwidth}}{holds both fists up to guard their face~\mbox{[4.0--6.1]}} \\
    6.5--9.3 & spins around in place & & raises their right arm straight up above their head~\mbox{[6.8--8.8]} \\
    9.3--12.4 & crouches down low & swings their left arm in a big circle~\mbox{[9.6--11.7]} & \\
    12.4--14.5 & jumps forward & \multicolumn{2}{>{\raggedright\arraybackslash}p{0.63\textwidth}}{swings both arms forward~\mbox{[12.5--14.1]}} \\
    14.5--17.3 & kicks to the side with their right leg & \multicolumn{2}{>{\raggedright\arraybackslash}p{0.63\textwidth}}{stretches both arms out to the sides~\mbox{[14.8--16.8]}} \\
    17.3--20.0 & stands in place & \multicolumn{2}{>{\raggedright\arraybackslash}p{0.63\textwidth}}{puts both hands together in front of their chest~\mbox{[17.6--19.6]}} \\
    \midrule
    \multicolumn{4}{@{}l}{\textit{Dance}} \\
    0.4--3.7 & dances by swaying from side to side & \multicolumn{2}{>{\raggedright\arraybackslash}p{0.63\textwidth}}{claps their hands~\mbox{[0.8--3.5]}} \\
    3.7--6.5 & jumps up and down on one leg & waves their left hand above their head~\mbox{[4.0--6.0]} & puts their right hand on their hip~\mbox{[4.1--6.1]} \\
    6.5--9.6 & shuffles to the left and then to the right & \multicolumn{2}{>{\raggedright\arraybackslash}p{0.63\textwidth}}{raises both arms in the air~\mbox{[6.8--9.2]}} \\
    9.6--12.5 & does jumping jacks & & \\
    12.5--15.3 & bounces up and down to music & & points to the sky with their right hand~\mbox{[12.8--14.9]} \\
    15.3--18.0 & spins around in a circle & \multicolumn{2}{>{\raggedright\arraybackslash}p{0.63\textwidth}}{stretches both arms out to the sides~\mbox{[15.6--17.6]}} \\
    18.0--20.0 & stands in place & & waves goodbye with their right hand~\mbox{[18.1--19.7]} \\
    \midrule
    \multicolumn{4}{@{}l}{\textit{Daily errands (pushed)}} \\
    0.4--3.3 & walks forward & & waves their right hand above their head~\mbox{[0.8--3.2]} \\
    3.3--6.9 & turns around and walks back & holds their left hand up to their ear~\mbox{[3.7--6.7]} & \\
    6.9--10.5 & walks backwards & \multicolumn{2}{>{\raggedright\arraybackslash}p{0.63\textwidth}}{carries a box in front of them with both hands~\mbox{[7.2--10.0]}} \\
    10.5--13.6 & steps sideways & & points forward with their right hand~\mbox{[10.8--12.8]} \\
    13.6--17.2 & walks forward slowly & puts their left hand on their hip~\mbox{[14.0--16.7]} & scratches their head with their right hand~\mbox{[13.9--16.5]} \\
    17.2--20.0 & stands in place & looks at the watch on their left wrist~\mbox{[17.3--19.3]} & \\
    \midrule
    \multicolumn{4}{@{}l}{\textit{Workout (pushed)}} \\
    0.4--3.6 & jogs in place & rests their left hand on their hip~\mbox{[0.9--3.2]} & waves their right hand above their head~\mbox{[0.8--3.2]} \\
    3.6--6.9 & does squats & \multicolumn{2}{>{\raggedright\arraybackslash}p{0.63\textwidth}}{holds both arms straight out in front of them~\mbox{[3.9--6.4]}} \\
    6.9--10.1 & does a side lunge to the left & & stretches their right arm out to the side~\mbox{[7.2--9.3]} \\
    10.1--13.3 & jumps up and down & \multicolumn{2}{>{\raggedright\arraybackslash}p{0.63\textwidth}}{swings both arms in big circles~\mbox{[10.4--12.8]}} \\
    13.3--16.4 & bends to the side to stretch & & \\
    16.4--18.4 & bends forward and touches their toes & & \\
    18.4--20.0 & stands in place & wipes their forehead with their left hand~\mbox{[18.5--20.0]} & \\
    \bottomrule
  \end{tabular}
  \caption{\textbf{Prompt schedules of the four 20\,s multi-track simulation clips.} Every prompt is prefixed by ``a person'' and terminated with a period. Bracketed intervals denote active spans (in seconds, rounded to 0.1\,s) for limb-specific tracks; prompts spanning both arm columns control both arms simultaneously. The initial 0--0.4\,s idle prefix is omitted for brevity.}
  \label{tab:supp_video_timelines}
\end{table*}

\noindent\textbf{Generator configurations.}
All human-space baselines are evaluated from official public checkpoints under recommended default hyperparameters.
STMC~\cite{petrovich2024stmc} is omitted from quantitative execution tables because its pretrained weights are no longer publicly hosted.
Because MotionStreamer releases weights only for its single-prompt text-to-motion model, we evaluate it under the streaming token schedule on T2.
The public streaming sampler of ActionPlan numerically diverges on 4 of the 331 T2 chunks; to ensure an unmodified evaluation, all outputs are retained as generated and scored under the same failure criterion.
Similarly, under its released default configuration, DartControl exhibits weaker semantic adherence to HumanML3D prompts and occasional upward root drift during jumping motions; all baseline trajectories are evaluated without post-processing.

\subsection{Simulation multi-track and push-recovery evaluation}
\label{sec:supp_sim}
\label{sec:supp_video}

The supplementary video (4\,min 58\,s, $1920\times1080$ at 30\,fps) opens with a narrated technical overview of \shortname (0:00--2:30) walking through \cref{fig:teaser,fig:overview}, followed by unedited simulation and physical-robot execution recordings indexed in \cref{tab:supp_video_chapters}.
This subsection documents the multi-track simulation and push-recovery experiments, while \cref{sec:supp_real} details the physical Unitree G1 deployments.
For privacy, all bystander and operator faces in real-world footage are pixelated.

\begin{figure*}[!p]
\centering
\includegraphics[height=4.6cm]{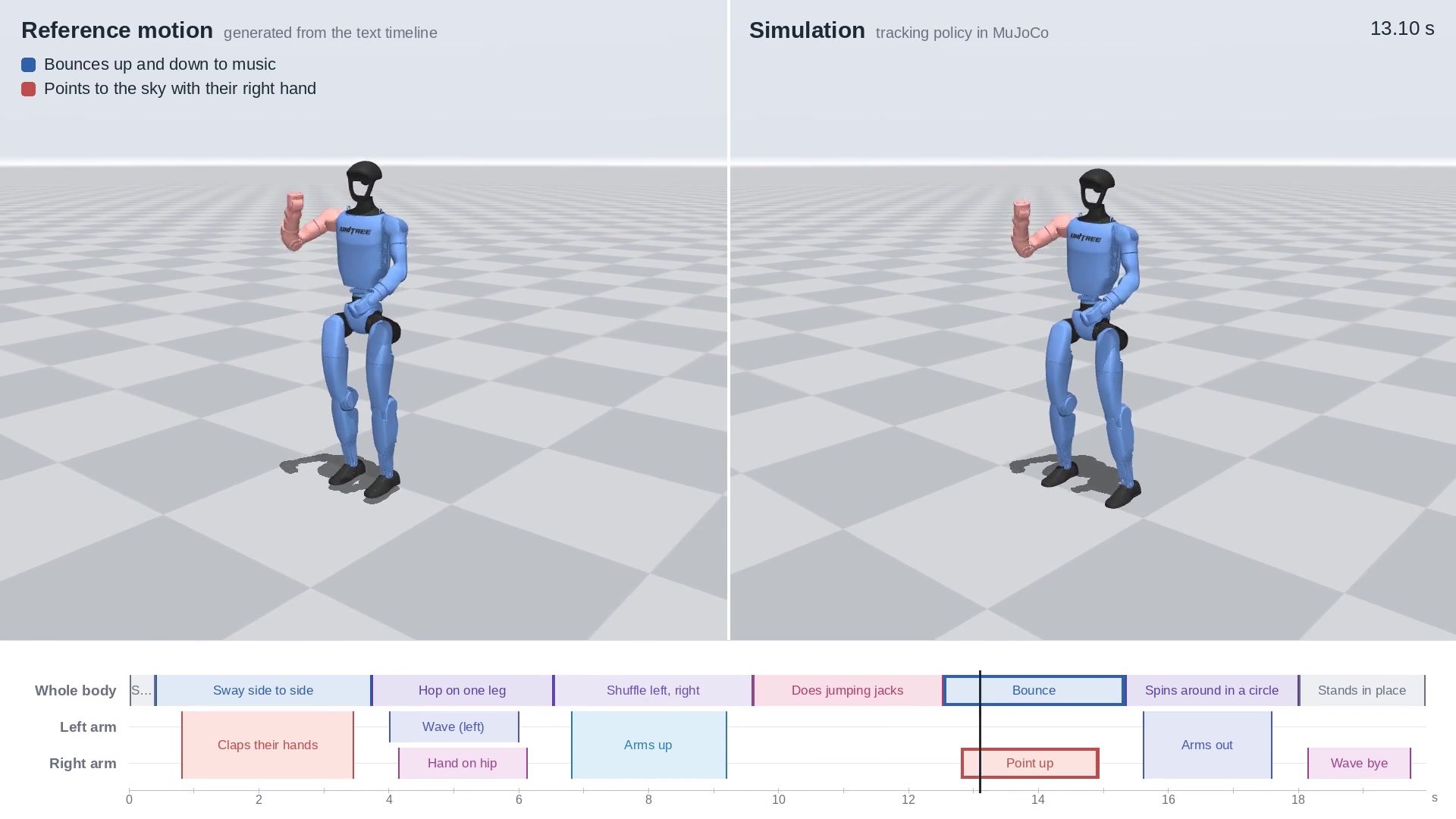}\\[2pt]
\setlength{\tabcolsep}{1pt}
\begin{tabular}{@{}ccc@{}}
\includegraphics[width=0.329\linewidth, trim=0 235 0 0, clip]{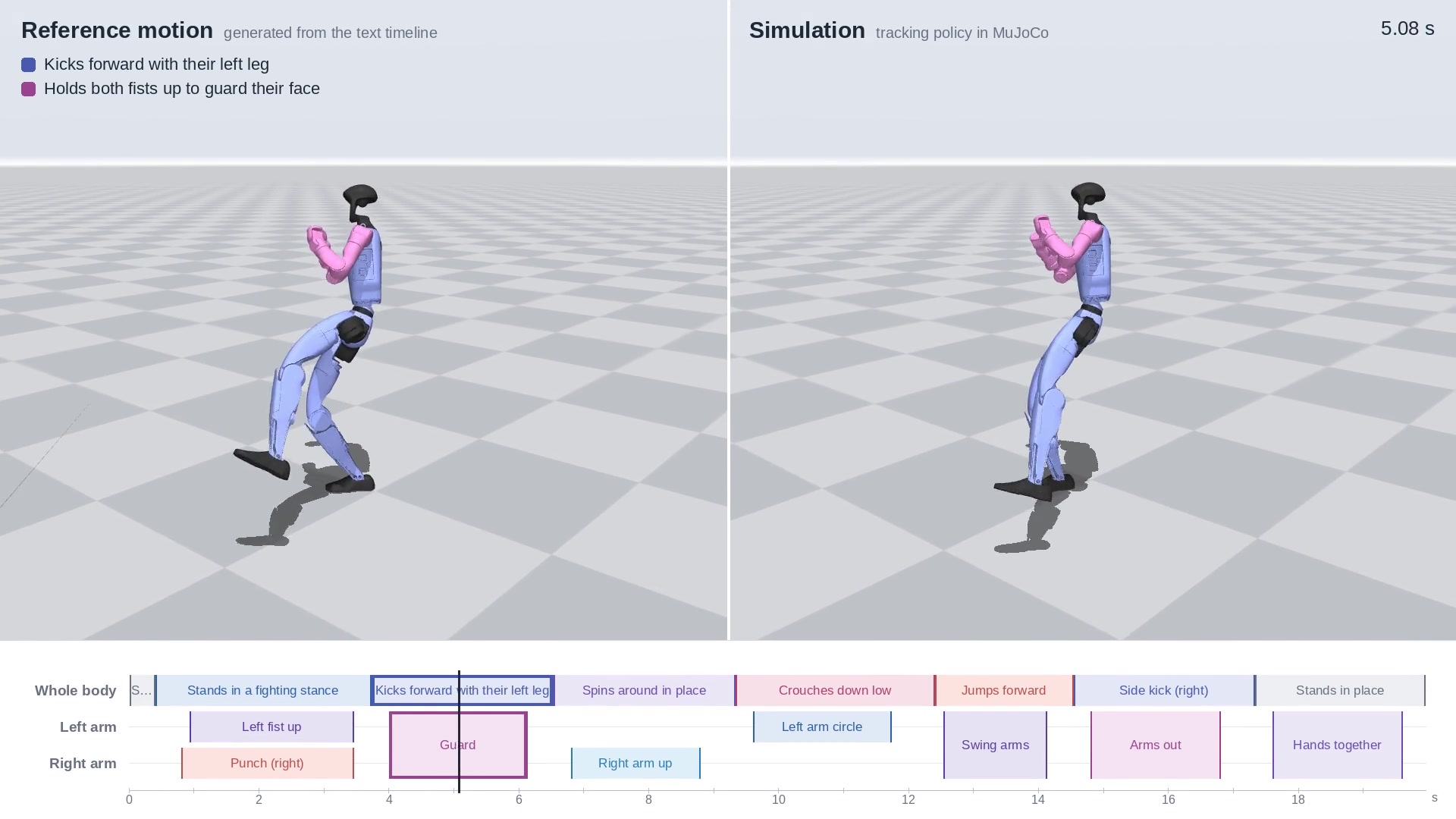} &
\includegraphics[width=0.329\linewidth, trim=0 235 0 0, clip]{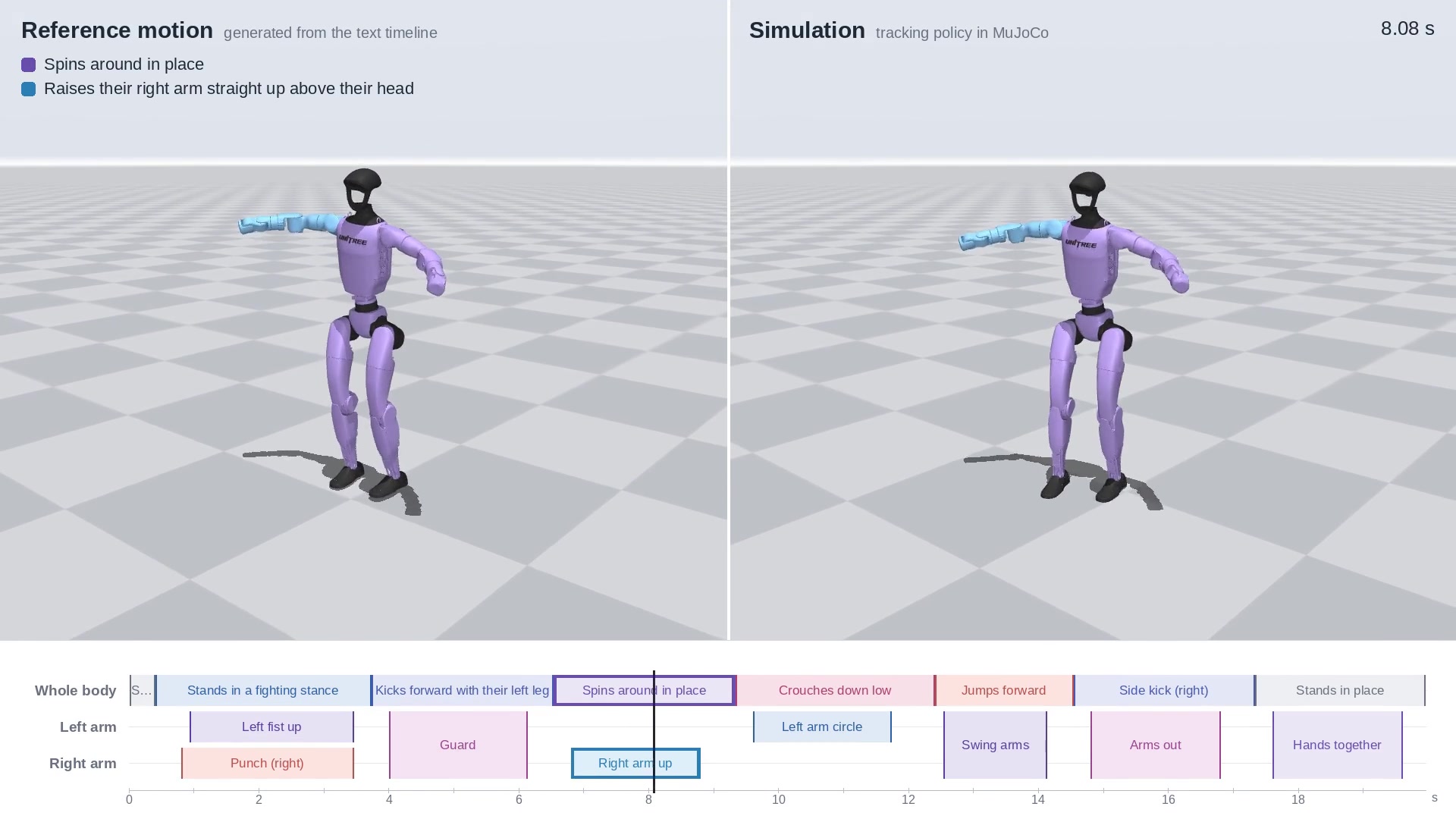} &
\includegraphics[width=0.329\linewidth, trim=0 235 0 0, clip]{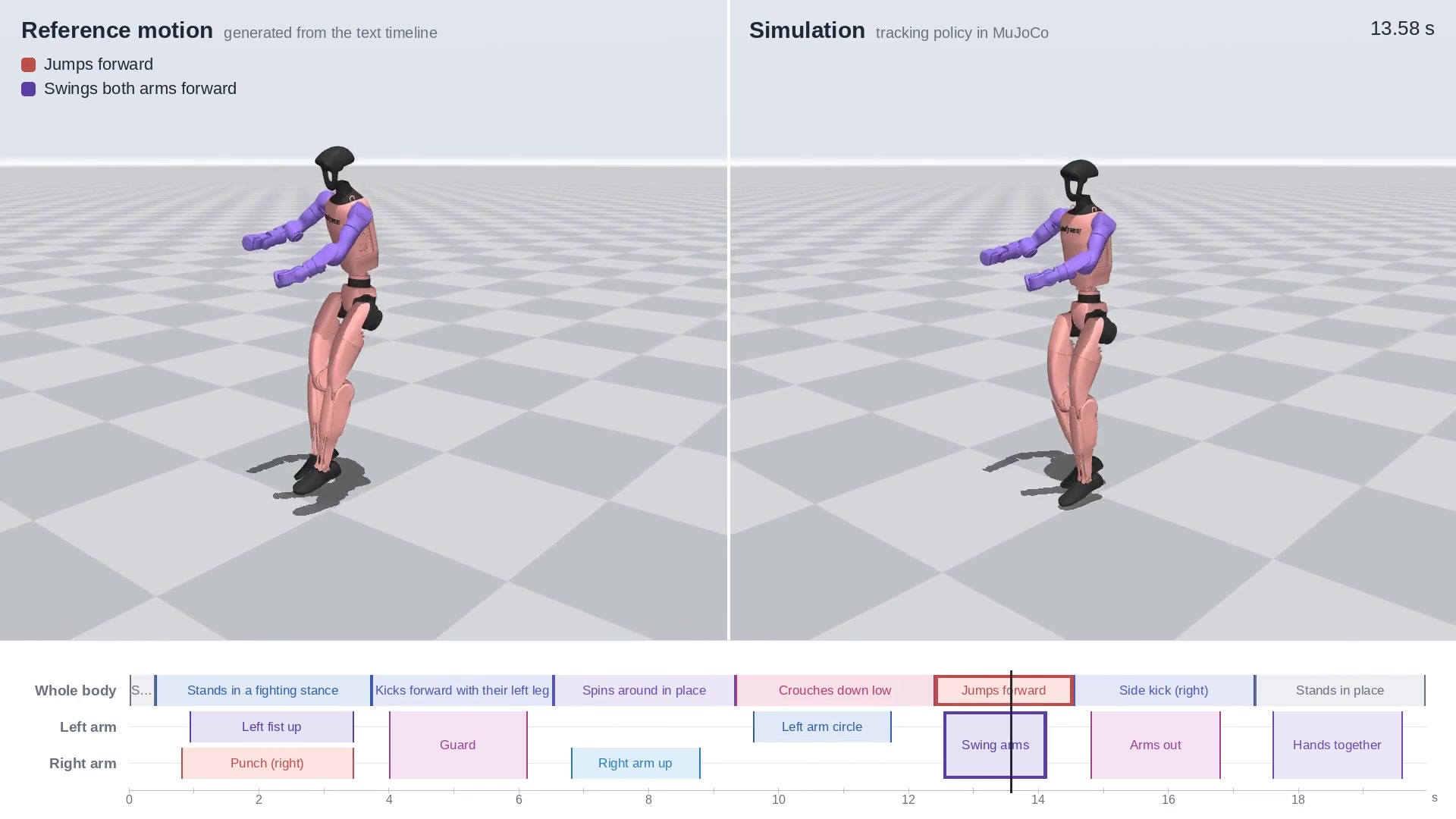} \\
\includegraphics[width=0.329\linewidth, trim=0 235 0 0, clip]{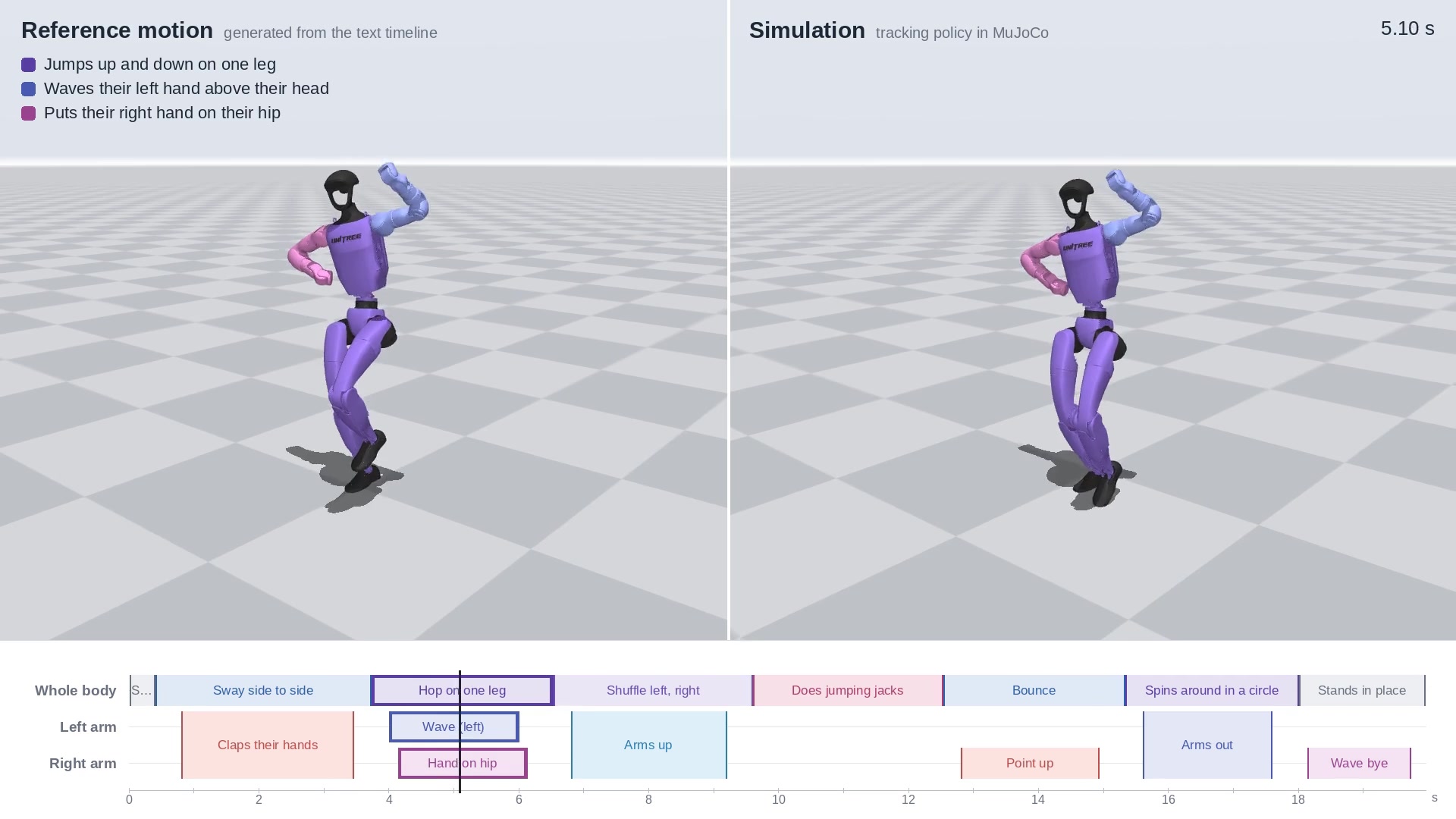} &
\includegraphics[width=0.329\linewidth, trim=0 235 0 0, clip]{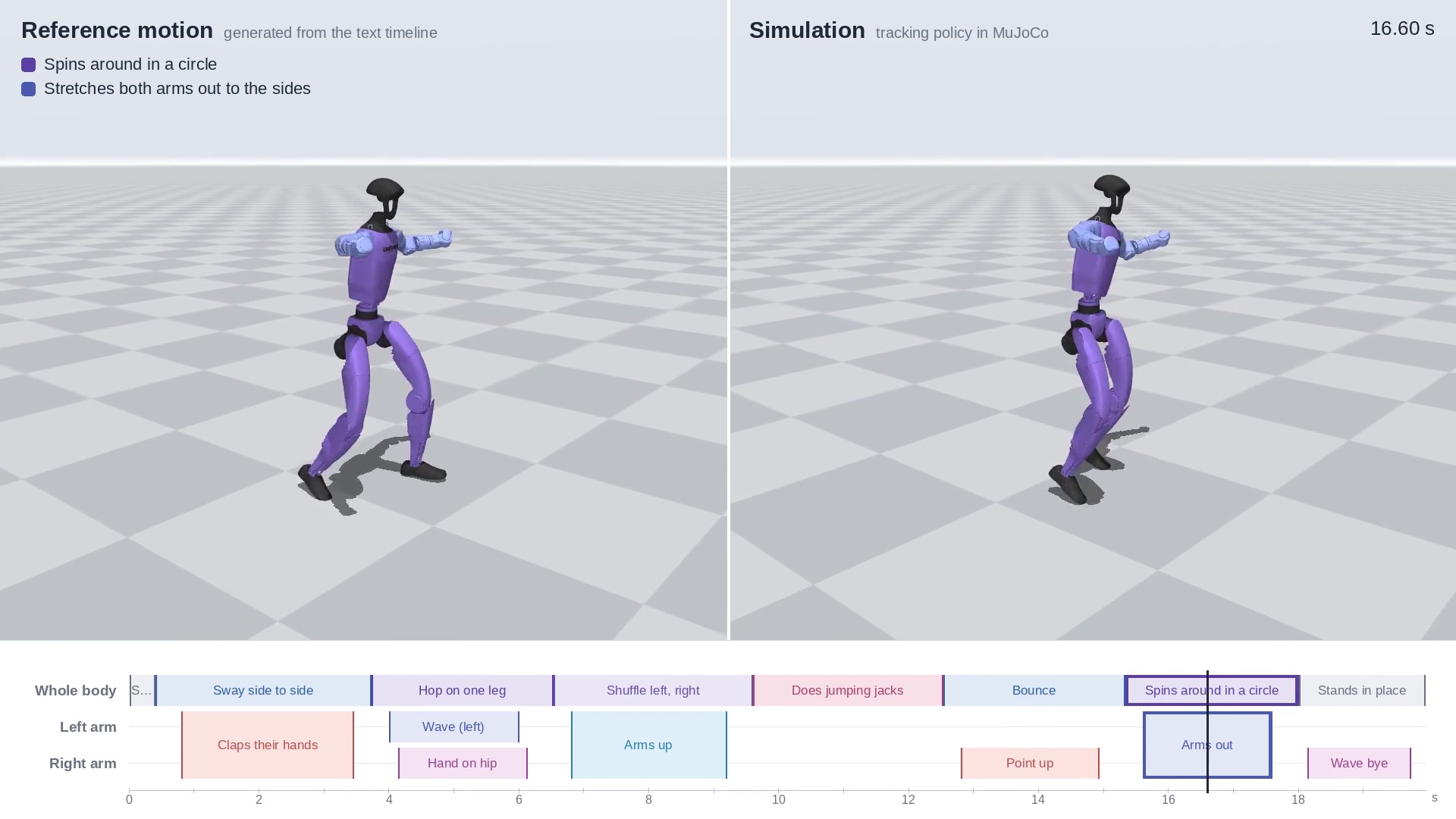} &
\includegraphics[width=0.329\linewidth, trim=0 235 0 0, clip]{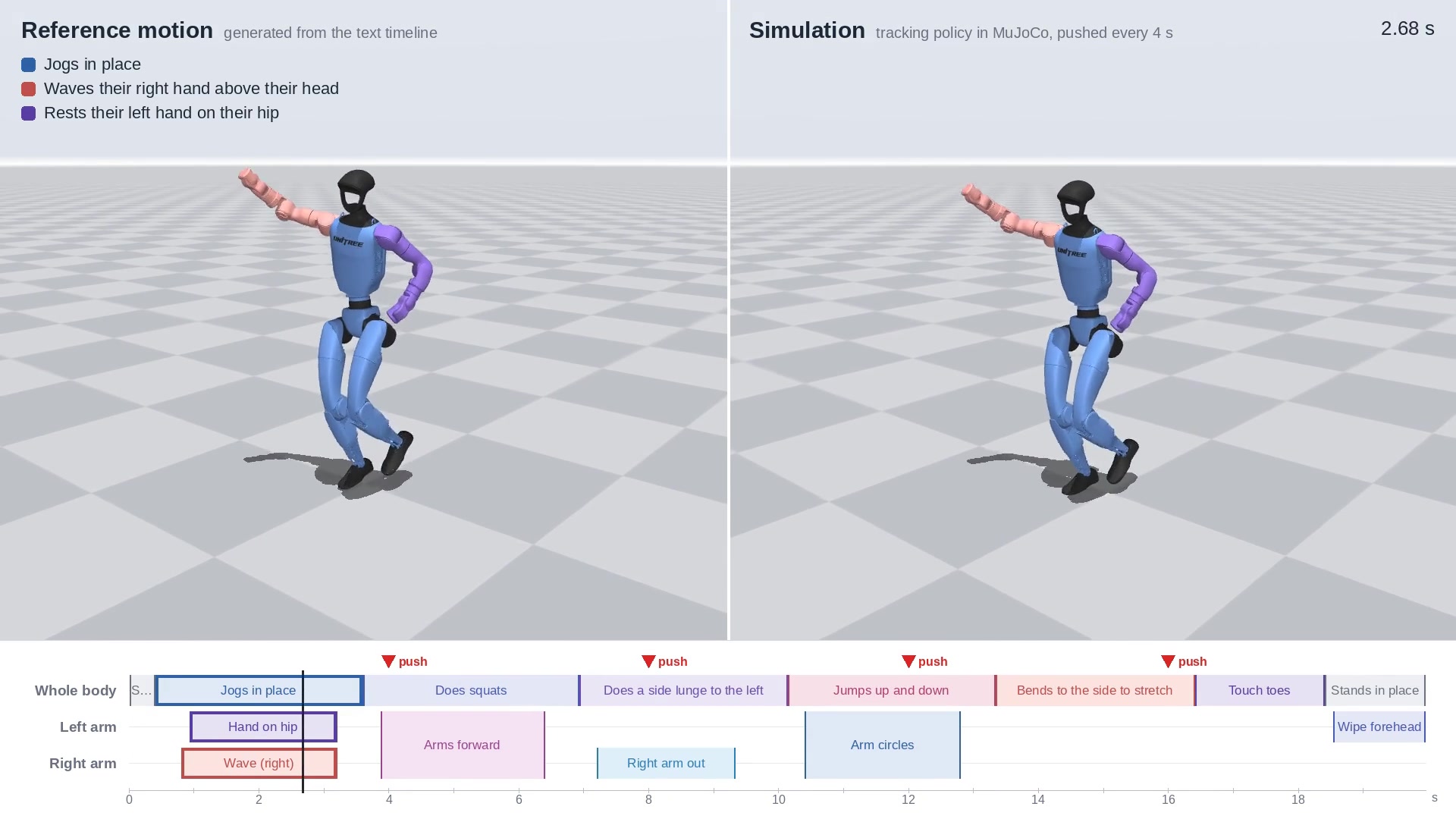} \\
\end{tabular}\\[-1pt]
{\small (a)}\\[4pt]
\begin{tabular}{@{}cccc@{}}
\includegraphics[width=0.246\linewidth, trim=960 235 0 0, clip]{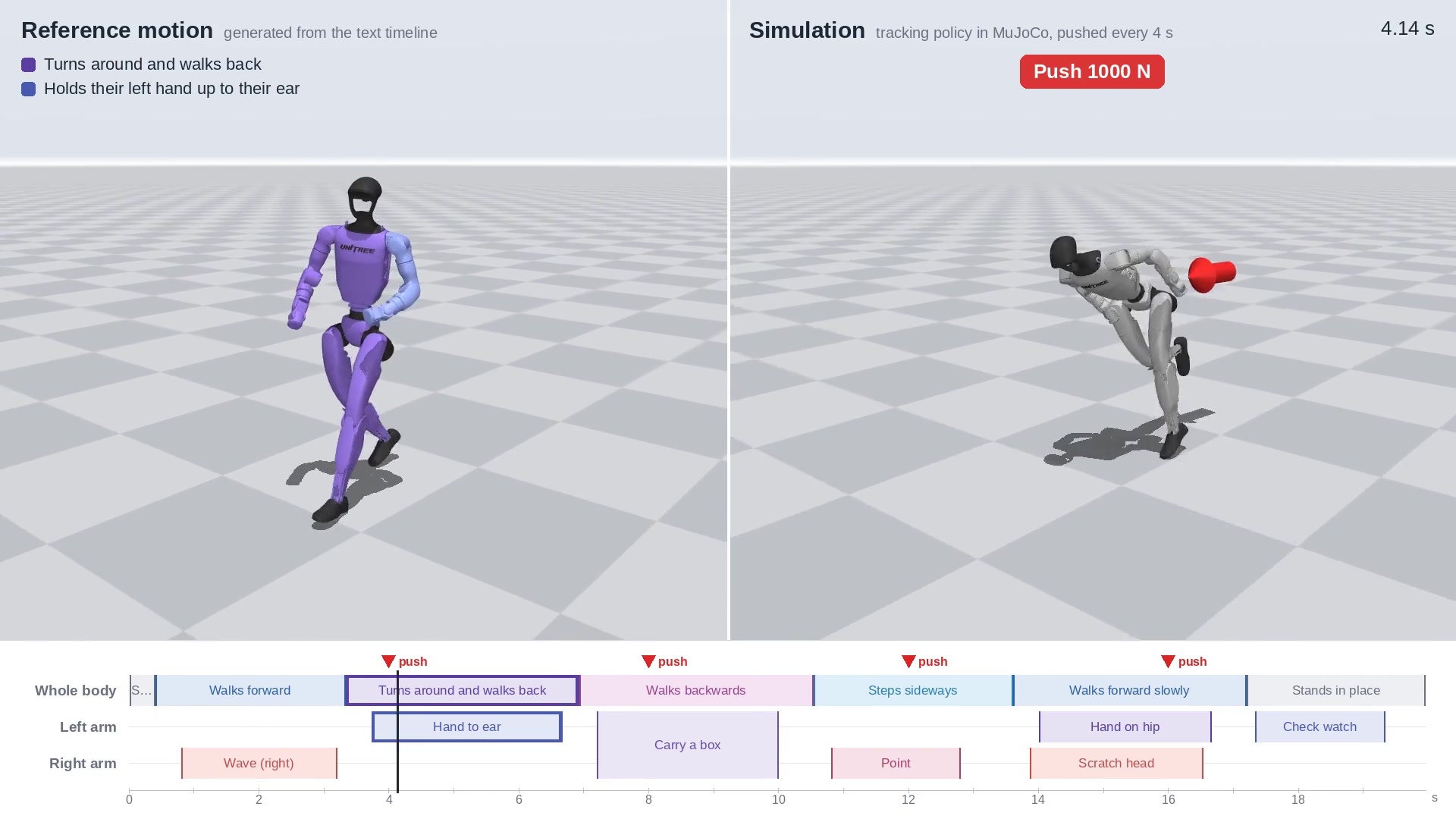} &
\includegraphics[width=0.246\linewidth, trim=960 235 0 0, clip]{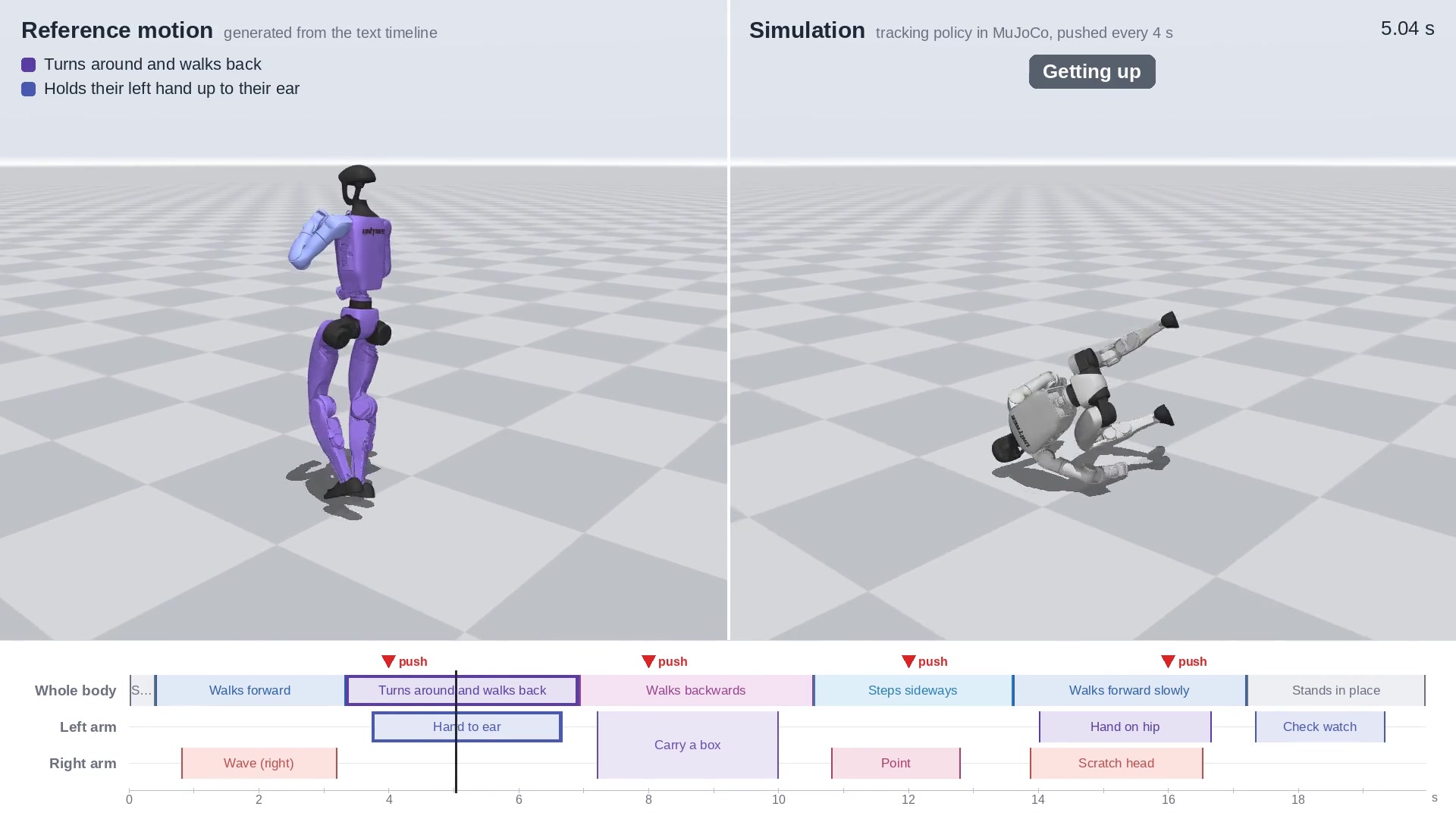} &
\includegraphics[width=0.246\linewidth, trim=960 235 0 0, clip]{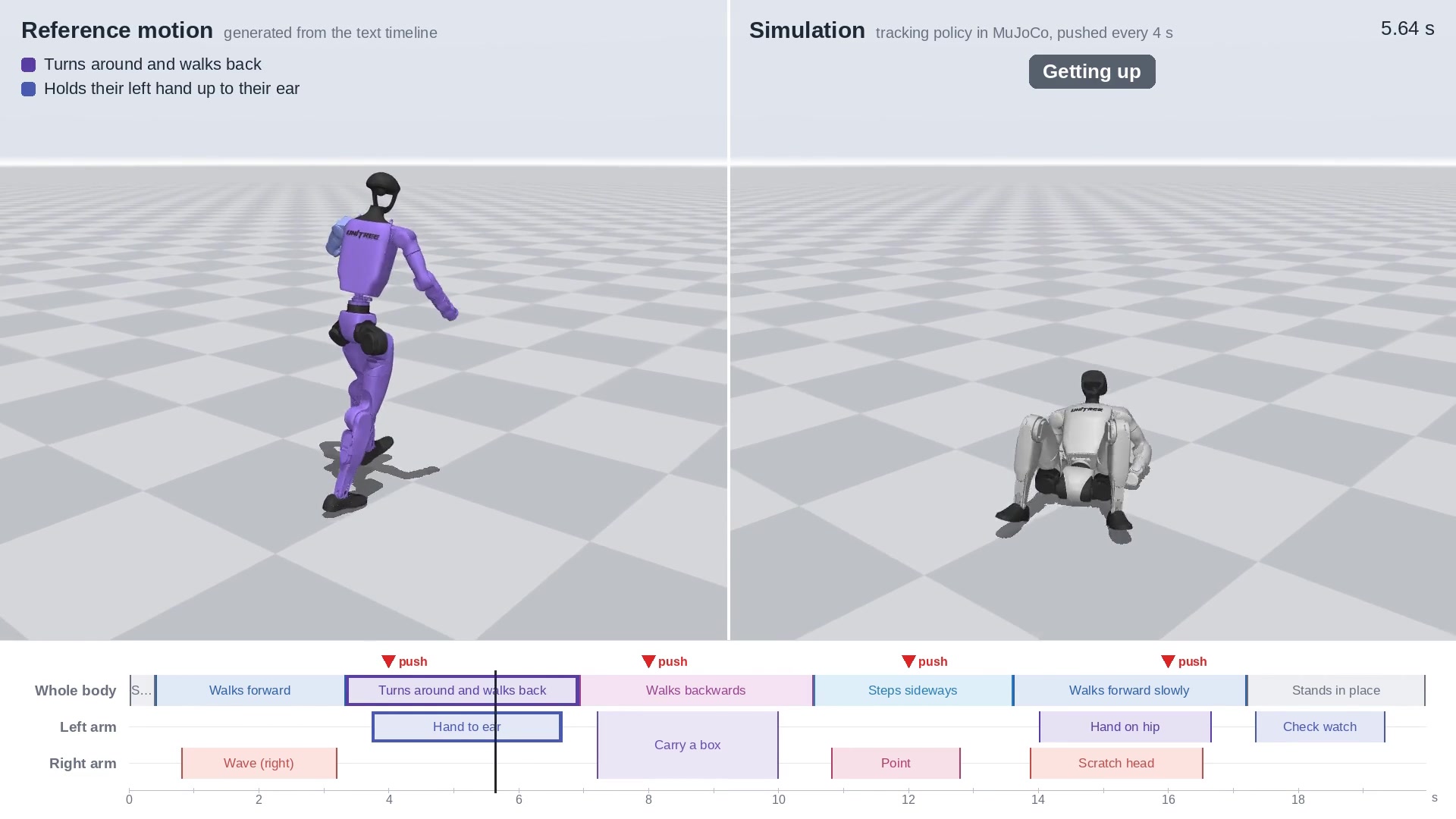} &
\includegraphics[width=0.246\linewidth, trim=960 235 0 0, clip]{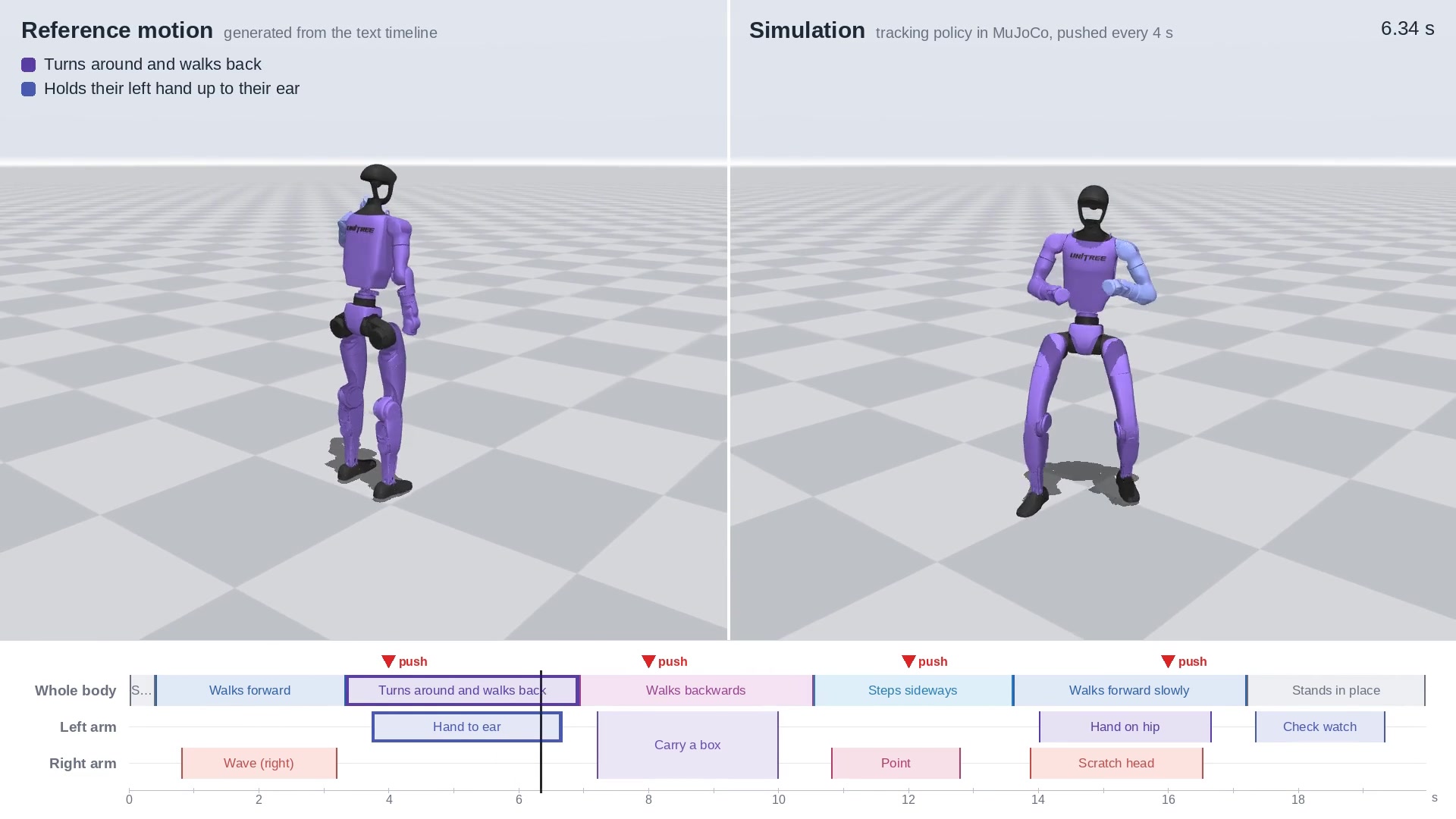} \\
\includegraphics[width=0.246\linewidth, trim=960 235 0 0, clip]{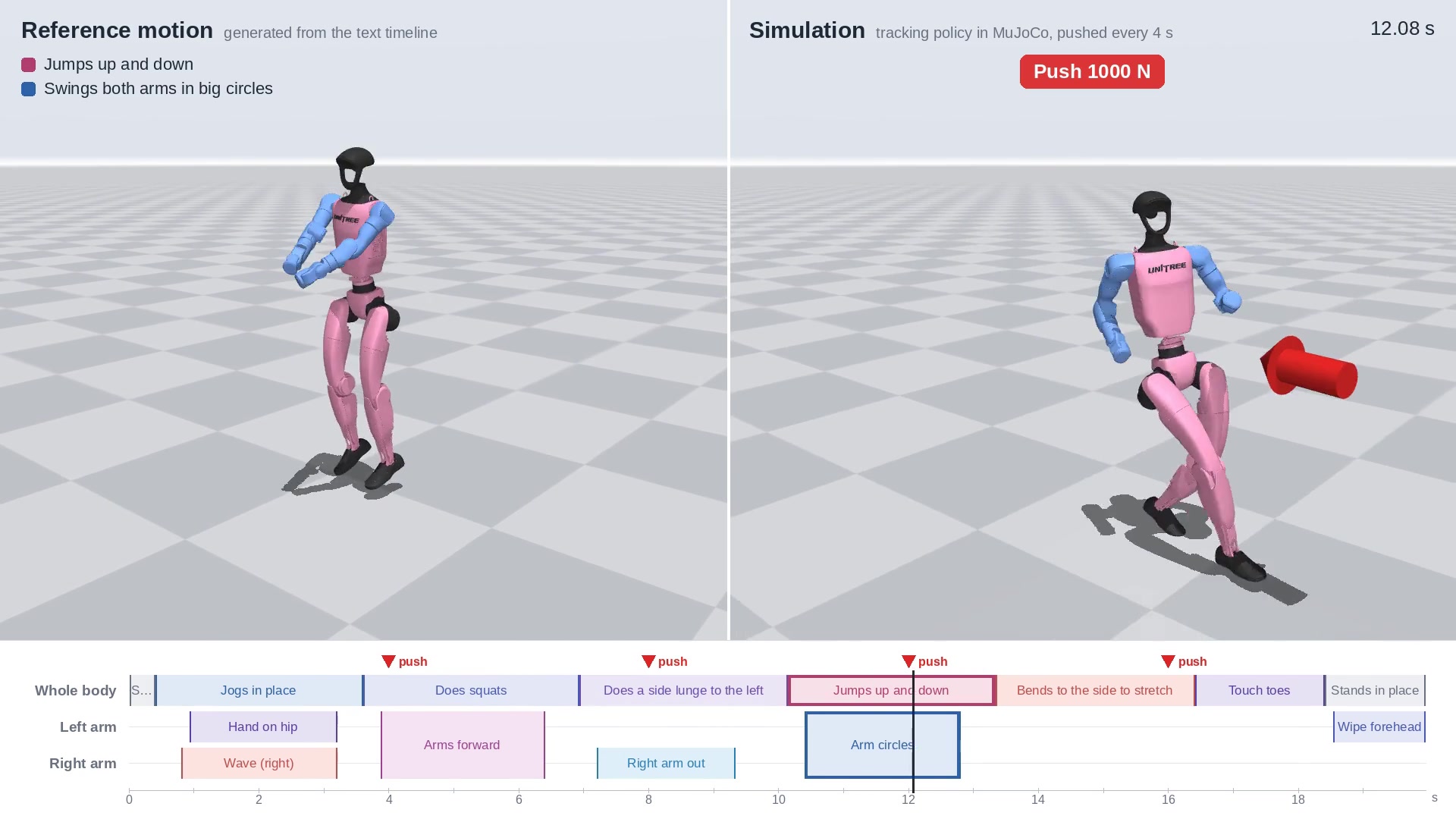} &
\includegraphics[width=0.246\linewidth, trim=960 235 0 0, clip]{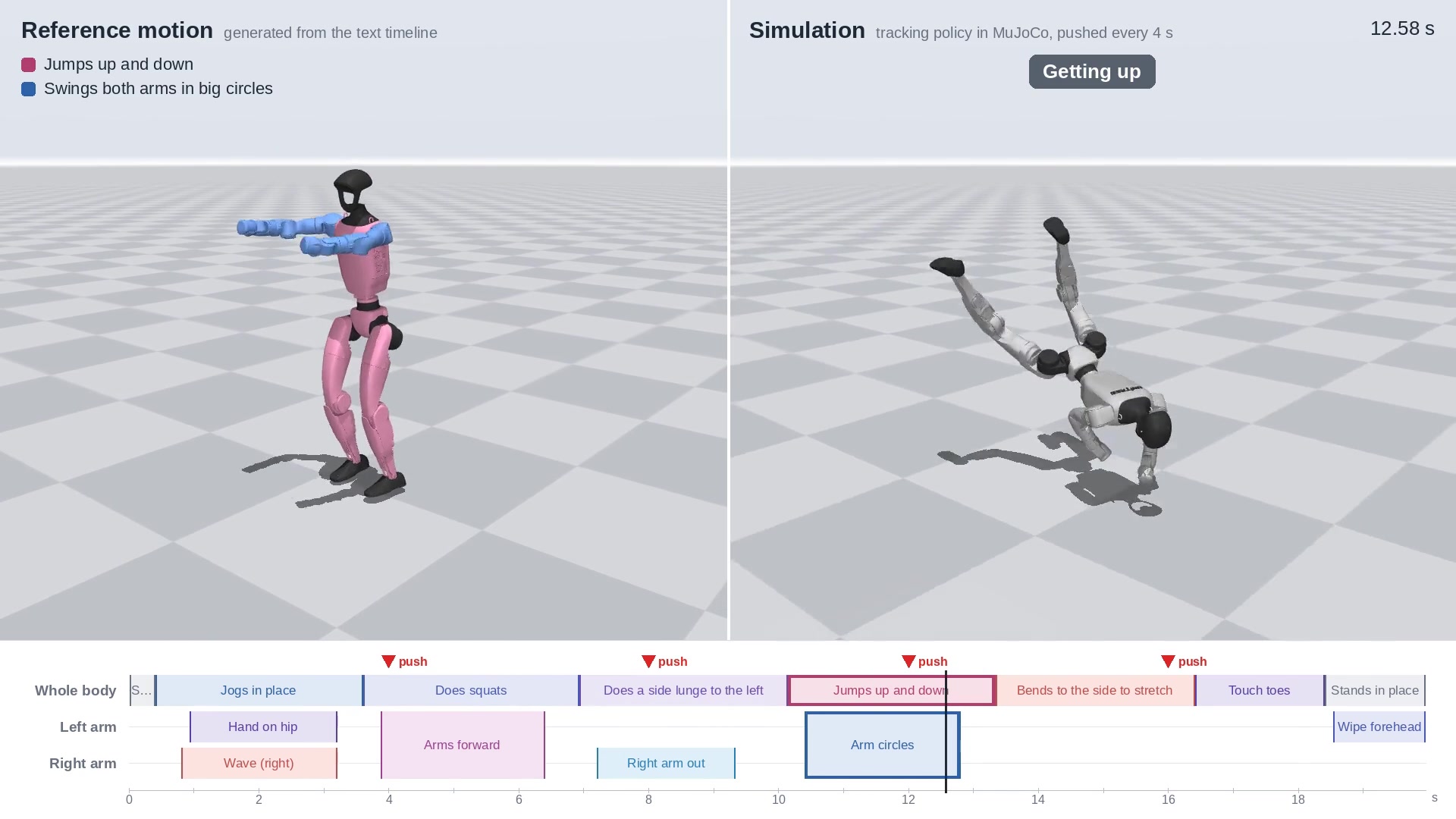} &
\includegraphics[width=0.246\linewidth, trim=960 235 0 0, clip]{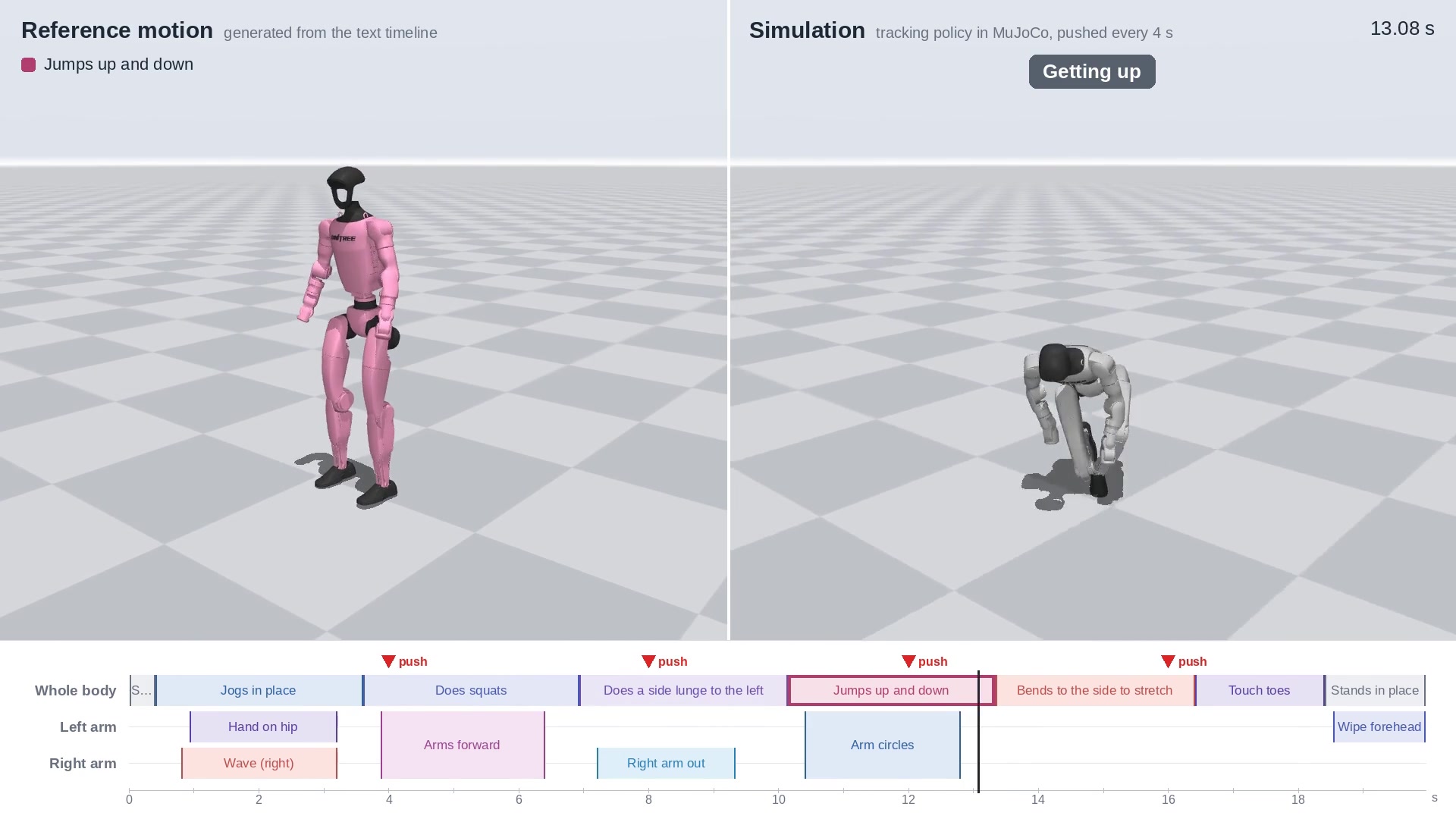} &
\includegraphics[width=0.246\linewidth, trim=960 235 0 0, clip]{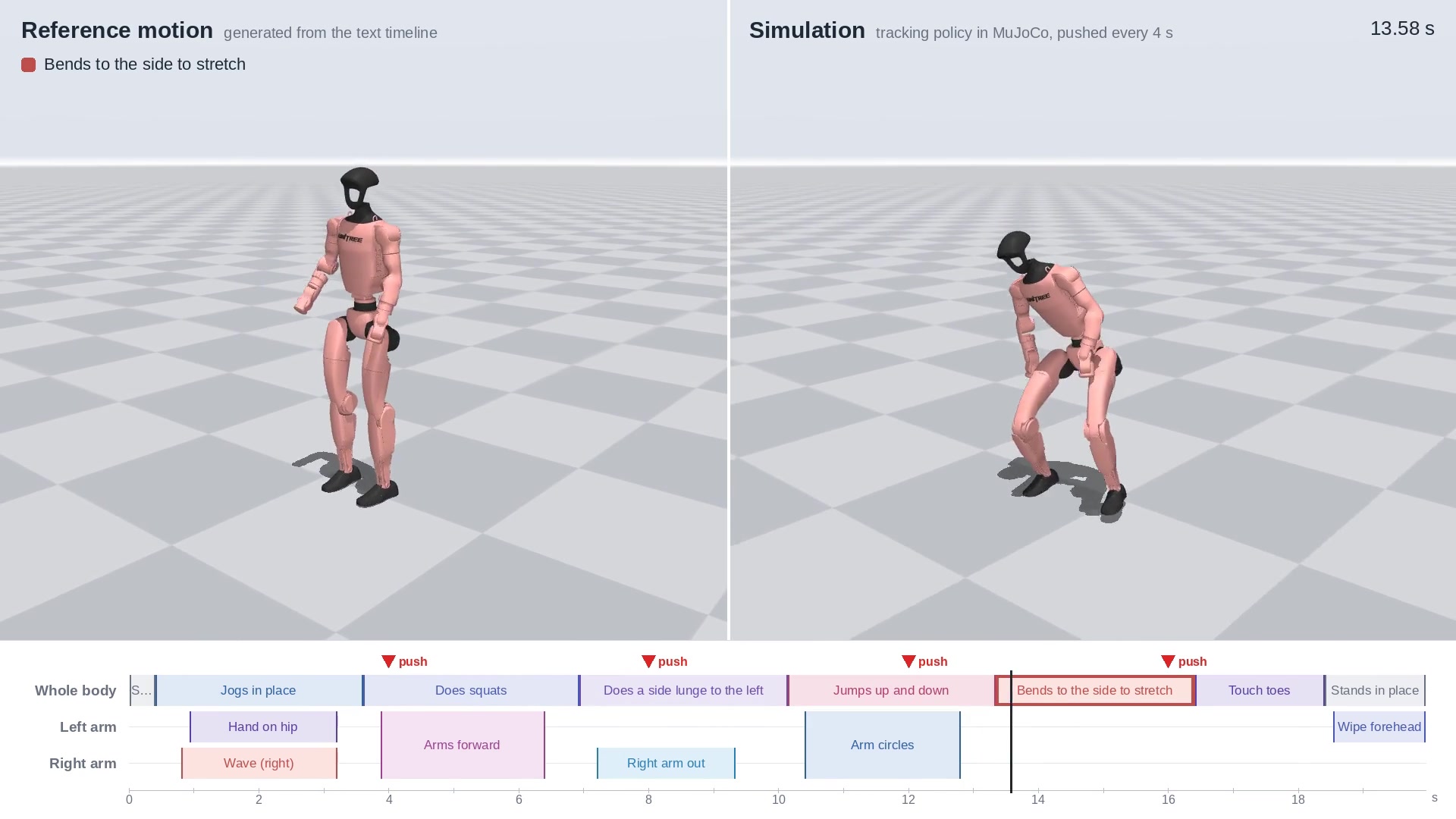} \\
\small push & \small fall & \small getting up & \small tracking again \\
\end{tabular}\\[-1pt]
{\small (b)}
\caption{\textbf{Multi-track composition and 1000\,N push recovery in simulation.}
(a)~20\,s multi-track timelines (\cref{sec:supp_video_sim}). Top: synchronized kinematic reference (left), closed-loop MuJoCo execution (right), and multi-row timeline playhead strip; bottom: keyframes from the martial-arts, dance, and workout sequences with color-coded active body-part commands.
(b)~Autonomous recovery from 0.2\,s, 1000\,N torso impulses (\cref{sec:supp_video_push}): a forward impulse during daily errands (top) and a backward impulse during workout (bottom). The robot mesh is shaded gray during the proprioceptive get-up phase before rejoining the live reference.}
\label{fig:supp_video_sim}
\end{figure*}

\subsubsection{Multi-track timelines}
\label{sec:supp_video_sim}

Four 20\,s simulation sequences evaluate rich multi-track compositions across martial arts, dance, daily errands, and workout scenarios (\cref{tab:supp_video_timelines}, \cref{fig:supp_video_sim}(a)).
Each timeline interleaves six to seven sequential whole-body instructions with six to eight limb-specific arm commands; because arm instructions launch mid-way through active whole-body actions, two to three tracks execute concurrently across the vast majority of each rollout.

\paragraph{Generation protocol.}
Each timeline is streamed using our deployment sampler (classifier-free guidance weight 5.5, 10 Euler steps, deterministic seed), with instruction onsets quantized to the 7.5\,Hz token grid and a 0.4\,s initial standing-idle prefix (``a person stands in place.'').
To ensure prompt phrasing matches the HumanML3D training vocabulary, candidate prompts were verified against basic kinematic indicators (yaw change, planar displacement, pelvis height, foot clearance, and wrist height) and standardized where needed (e.g., phrasing ``turns around in a circle'' as ``spins around in a circle'').

\paragraph{Physical execution and tracking accuracy.}
All generated streams are tracked continuously at 50\,Hz in CPU MuJoCo under nominal dynamics (\cref{sec:supp_exec}) from start to finish without resets.
Across all four showcase timelines---and across all 25 candidate 20\,s multi-track timelines generated during benchmark construction---\textbf{zero falls occur} under unperturbed execution (100\% completion).
To measure local pose fidelity over long multi-turn trajectories independent of cumulative planar yaw drift, we evaluate the heading-invariant MPJPE (HI-MPJPE) across the 14 primary tracked bodies by aligning the reference horizontally and in yaw to the robot's current pelvis frame at each step (preserving vertical height errors).
\shortname achieves an HI-MPJPE of \textbf{29.5\,mm} on martial arts, \textbf{33.2\,mm} on dance, \textbf{28.8\,mm} on daily errands, and \textbf{38.2\,mm} on workout.

\paragraph{Visual layout.}
In the video (\cref{fig:supp_video_sim}(a)), the left viewport renders the kinematic generated reference and the right viewport shows closed-loop MuJoCo physics execution from synchronized pelvis-tracking cameras.
Robot links are color-coded dynamically to match the instruction currently governing each body part, making multi-track spatial concurrency directly visible alongside the active prompt overlay (top left) and the synchronized multi-row timeline playhead strip (bottom).

\begin{figure*}[!t]
\centering
\setlength{\tabcolsep}{1pt}
\begin{tabular}{@{}ccccc@{}}
\includegraphics[height=4.3cm, trim=656 0 656 0, clip]{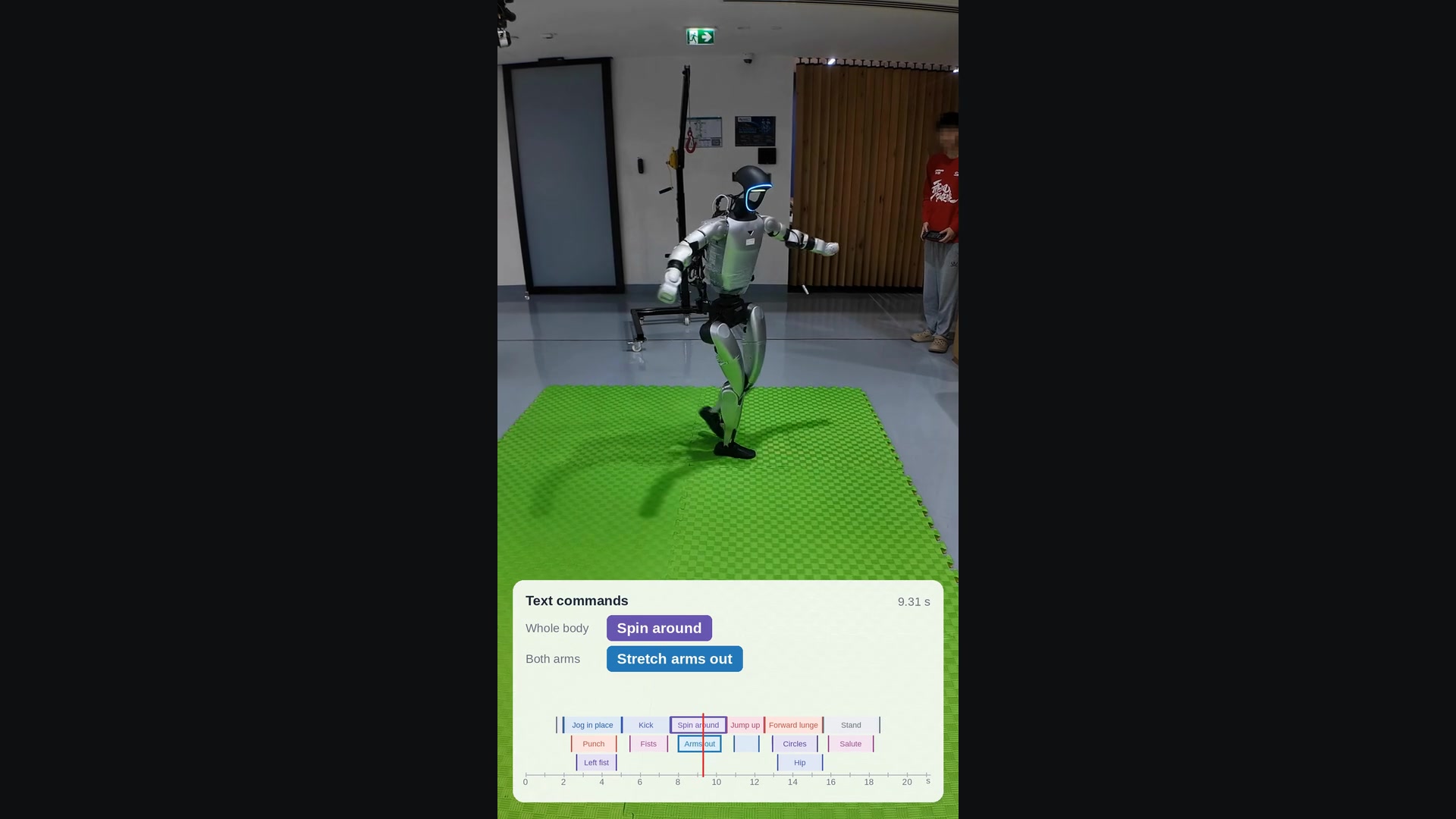} &
\hspace{6pt} &
\includegraphics[height=4.3cm, trim=656 0 656 0, clip]{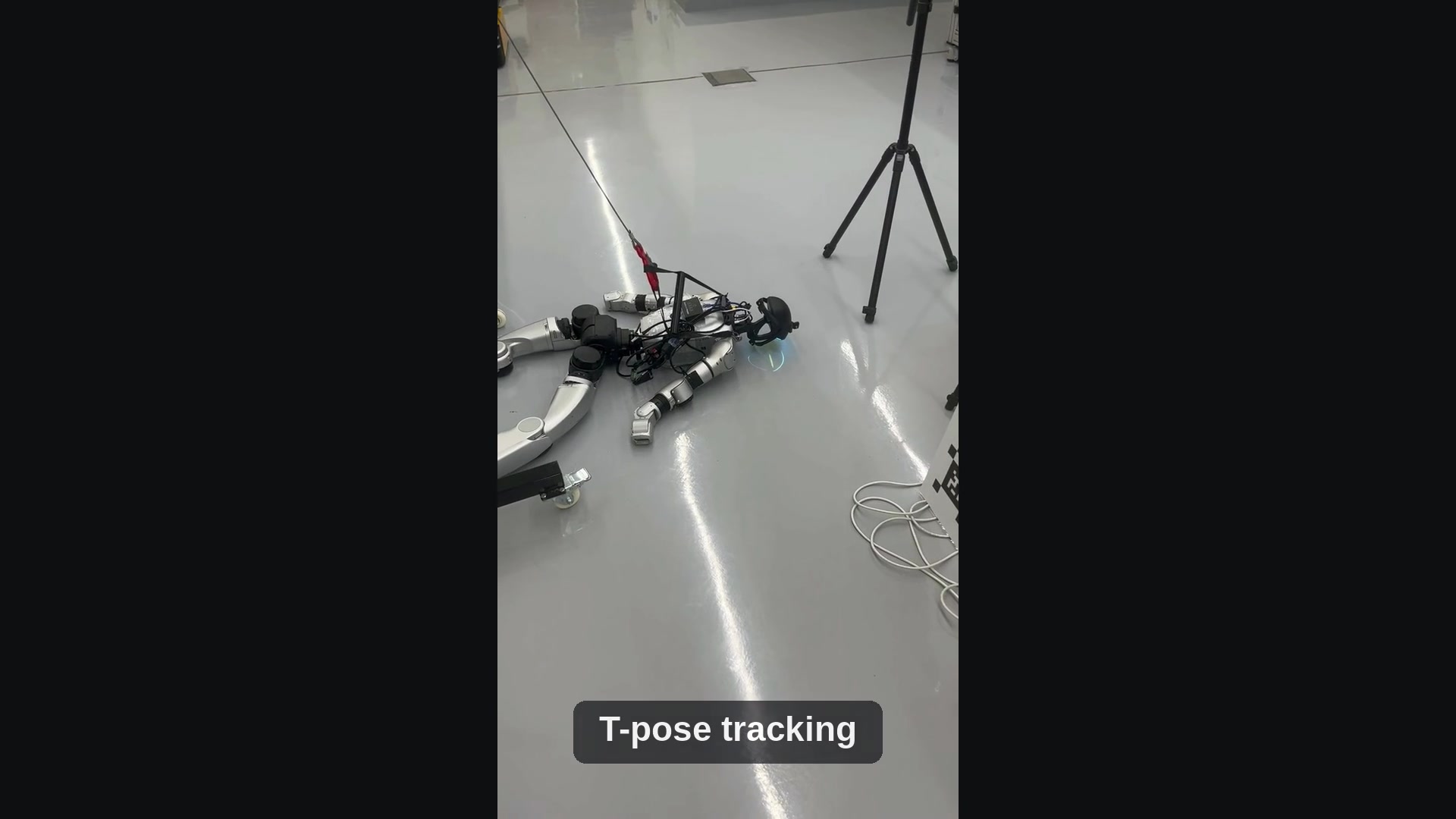} &
\includegraphics[height=4.3cm, trim=656 0 656 0, clip]{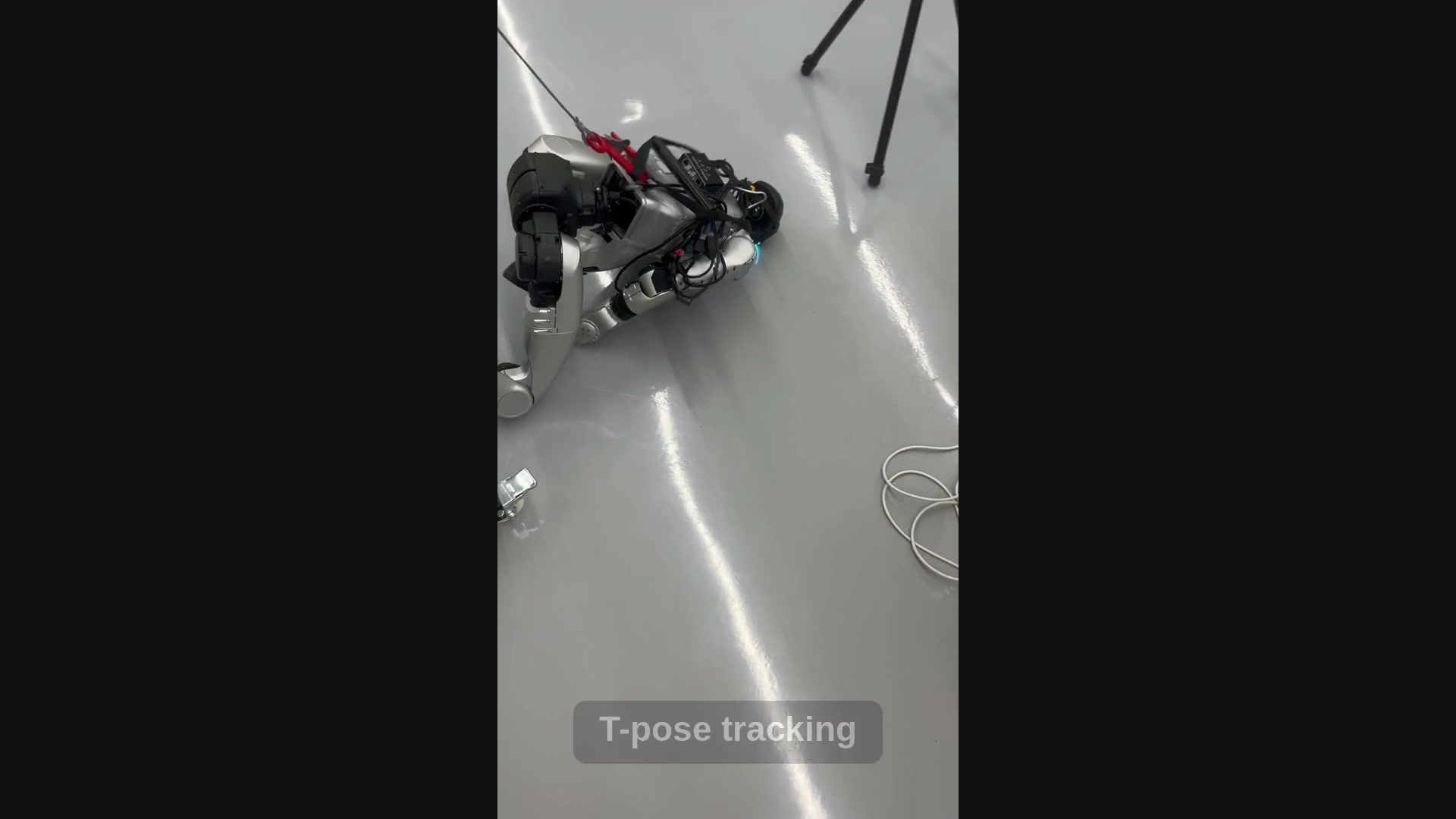} &
\includegraphics[height=4.3cm, trim=656 0 656 0, clip]{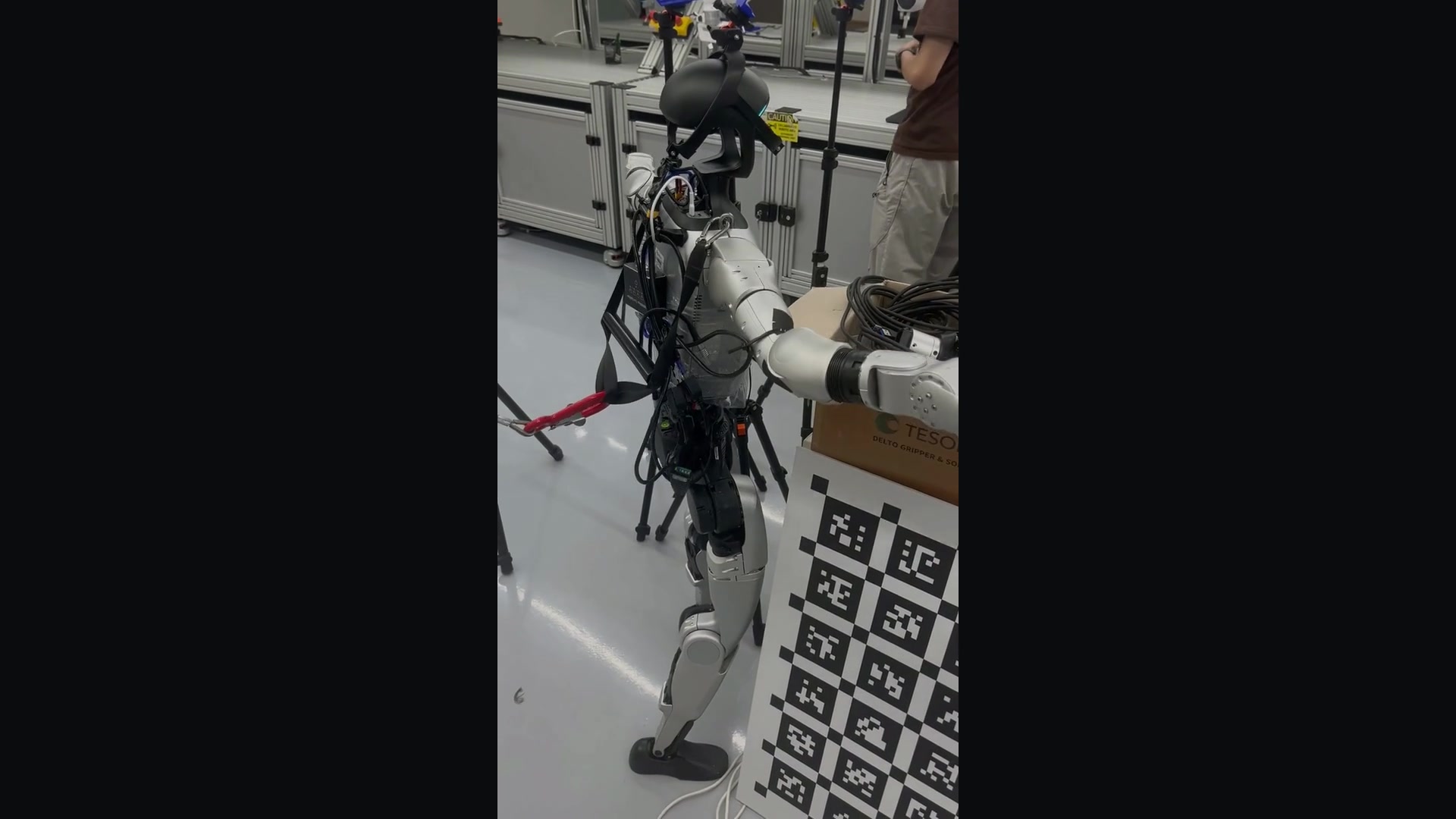} \\
\small (a) & & \multicolumn{3}{c}{\small (b)} \\
\end{tabular}\\[4pt]
\begin{tabular}{@{}ccc@{}}
\includegraphics[height=3.6cm, trim=250 80 870 300, clip]{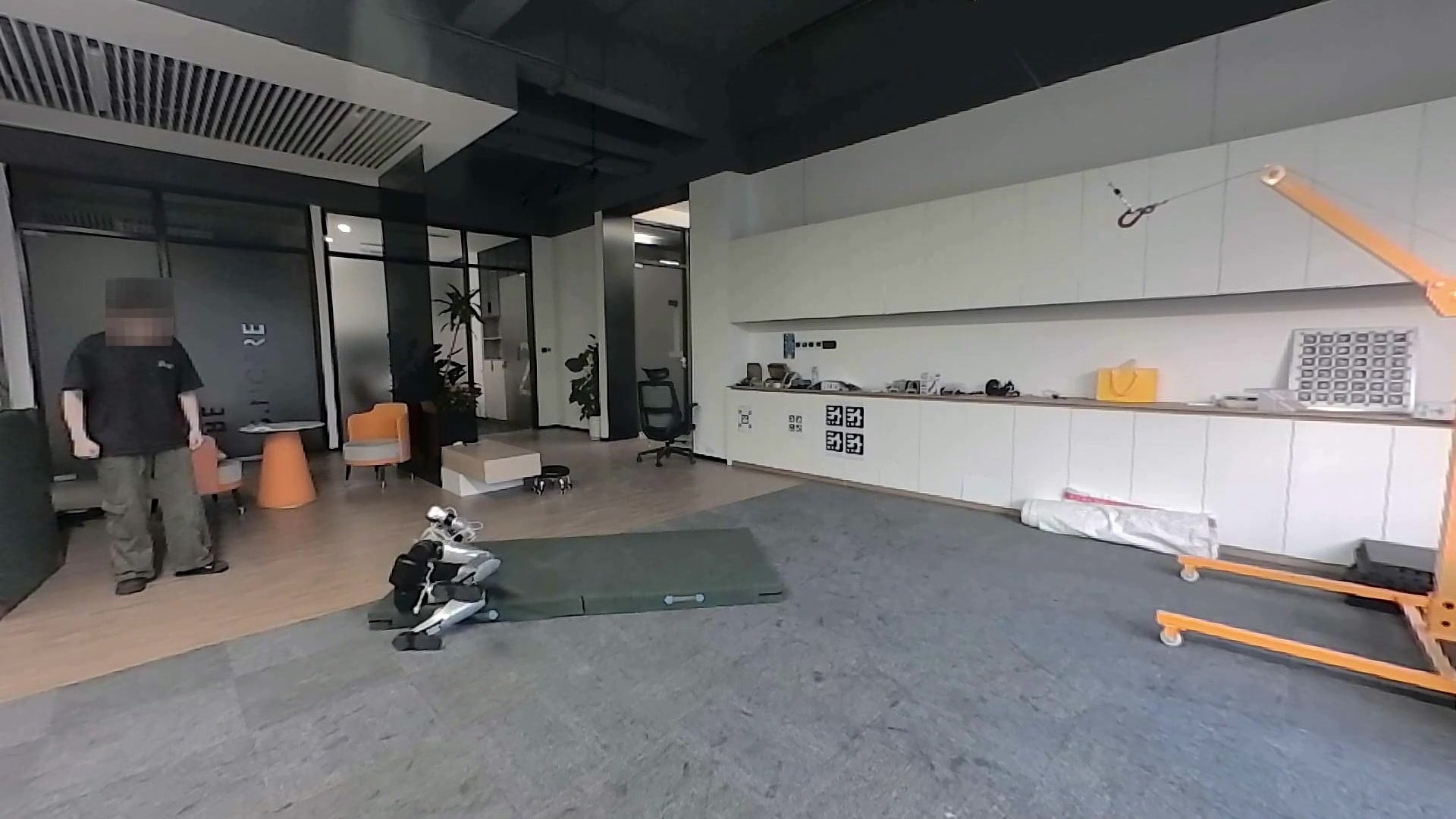} &
\includegraphics[height=3.6cm, trim=250 80 870 300, clip]{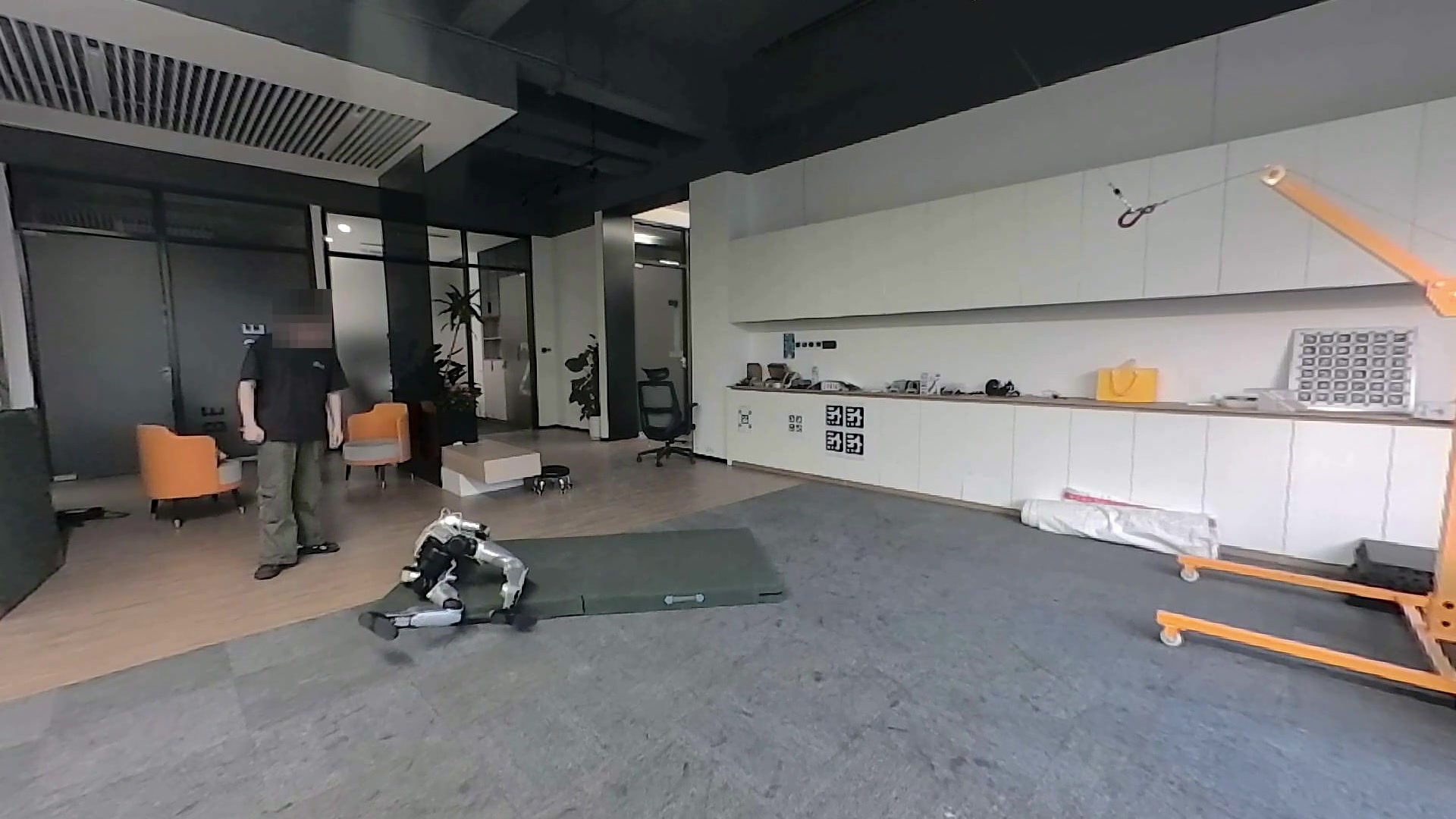} &
\includegraphics[height=3.6cm, trim=800 80 320 300, clip]{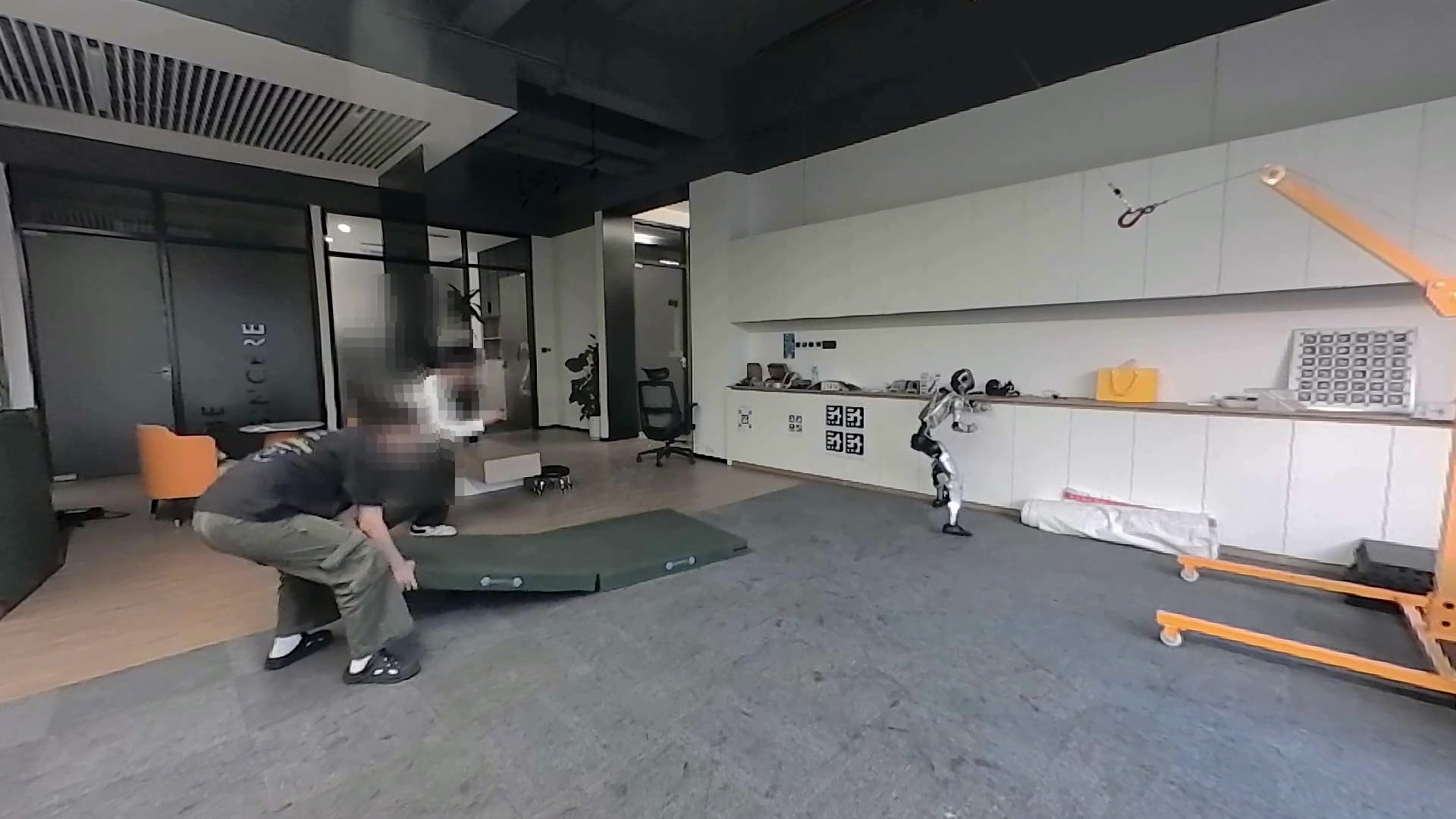} \\
\multicolumn{3}{c}{\small (c)} \\
\end{tabular}
\caption{\textbf{Zero-shot physical Unitree G1 demonstrations from the supplementary video.}
(a)~Live online streaming multi-track control with color-coded active prompts and timeline HUD (\cref{sec:supp_video_real_stream}).
(b)~Autonomous stand-up from a face-down prone posture into a commanded T-pose, and (c)~proprioceptive recovery and tracking resumption after an external kick to the floor (\cref{sec:supp_video_real_getup}). Bystander faces are pixelated.}
\label{fig:supp_video_real}
\end{figure*}

\subsubsection{Push recovery}
\label{sec:supp_video_push}

To evaluate resilience under extreme external disturbances during multi-track execution, the daily-errands and workout sequences apply four 1000\,N horizontal torso impulses (duration 0.2\,s) at $t = 4, 8, 12,$ and $16\,\mathrm{s}$ directed forward, leftward, backward, and rightward in the robot's heading frame (indicated by a red force vector for 0.5\,s; \cref{fig:supp_video_sim}(b)).
Crucially, the reference timeline continues advancing in real time while the robot is knocked down, requiring the policy to stand up autonomously and synchronize directly with the live playhead upon recovery.

We classify the robot as downed whenever its pelvis tilts beyond $40^\circ$ while the reference tilt is below $30^\circ$, or whenever its pelvis height drops below $0.55\,\mathrm{m}$ and trails the reference pelvis by more than $0.15\,\mathrm{m}$ (a stricter criterion than the $0.35\,\mathrm{m}$ fall threshold in \cref{sec:supp_exec}, as hands-and-knees postures still count as downed).
Recovery completes at the onset of the first continuous $0.5\,\mathrm{s}$ window outside the downed state; downed frames display a ``Getting up'' badge and render the robot mesh in gray.
Every 1000\,N impulse knocks the humanoid completely to the floor; \cref{tab:supp_video_push} reports the elapsed recovery time for each knockdown in the two showcase clips.

To quantify recovery reliability systematically across behaviors and force magnitudes, we subjected all 25 candidate multi-track timelines to the exact same four-direction impulse schedule at 600, 800, and 1000\,N (300 total impulses).
Every single impulse knocks the robot down.
Across all 300 knockdowns, our unified policy stands back up within 4\,s in \textbf{77\%} of trials (230/300, median stand-up time \textbf{2.0\,s}), achieving 71\% at 600\,N, 73\% at 800\,N, and \textbf{86\%} at 1000\,N (median \textbf{1.8\,s}).
Remaining failures concentrate primarily on highly dynamic dance and jumping intervals, where attempting to rejoin an airborne or rapidly spinning reference immediately upon standing triggers a secondary stumble.

\begin{table}[t]
  \centering
  \footnotesize
  \begin{tabular}{@{}lcccc@{}}
    \toprule
    Timeline & 4\,s (front) & 8\,s (left) & 12\,s (back) & 16\,s (right) \\
    \midrule
    Daily errands & 2.1 & 2.0 & 1.0 & 3.2 \\
    Workout & 0.7 & 2.9 & 1.3 & 0.9 \\
    \bottomrule
  \end{tabular}
  \caption{\textbf{Stand-up recovery times (s)} following each 0.2\,s, 1000\,N directional torso push in the two perturbed showcase timelines.}
  \label{tab:supp_video_push}
\end{table}

\subsection{Real Unitree G1 execution}
\label{sec:supp_real}

All hardware demonstrations were recorded zero-shot on a physical 29-DoF Unitree G1 (\cref{fig:supp_video_real}) running a single unified policy checkpoint.

\subsubsection{Online streaming multi-track control}
\label{sec:supp_video_real_stream}

The opening hardware sequence executes the 17\,s multi-track timeline from \cref{fig:teaser}(a) and \cref{fig:real}(a), with the generator synthesizing and streaming G1 reference frames online as the controller tracks at 50\,Hz.
The script combines six sequential whole-body commands (jogging in place, front kick, in-place spin, two-foot jump, forward lunge, and quiet stance) with eight overlapping arm commands, engaging up to three concurrent tracks (whole body, left arm, and right arm)---such as executing a deep forward lunge while simultaneously circling the right arm and resting the left hand on the hip.
An overlaid HUD visualizes the active color-coded instructions, target body-part tags, and live timeline playhead synchronized to the generator's schedule; before and after the active script, the robot maintains a stable default standing pose (``No text command'').

\subsubsection{Autonomous get-up and fall recovery}
\label{sec:supp_video_real_getup}

\paragraph{Tracking from an arbitrary prone state.}
Initialized lying face-down on the floor and commanded only a static standing T-pose reference (\cref{fig:supp_video_real}(b)), the robot pushes up onto its hands and knees, rises smoothly to upright stance, and extends both arms into the target T-pose within roughly 7\,s.

\paragraph{Recovery from an external kick during tracking.}
While actively tracking a reference motion (\cref{fig:supp_video_real}(c)), the robot is kicked forcefully to the ground by a human experimenter.
Without resets, mode switches, or human assistance, the policy detects the fall purely from onboard proprioception, executes an autonomous stand-up maneuver, and seamlessly resumes tracking.
Consistent with our hidden-reference training design (\cref{sec:controller}), no get-up trajectory is supplied at deployment; a slack overhead safety lanyard (providing zero weight support) is attached during fall tests solely for hardware protection.

\end{document}